\documentclass[letterpaper]{article} 
\usepackage{aaai2027}
\usepackage[hyphens]{url}  
\usepackage{graphicx} 
\usepackage{natbib}  
\usepackage{caption} 
\usepackage{algorithm}
\usepackage{algorithmic}

\usepackage{booktabs}

\usepackage{amsmath}

\usepackage{array} 
\usepackage{multirow} 
\usepackage{amssymb}

\usepackage{xcolor}

\newcolumntype{L}[1]{>{\raggedright\arraybackslash}m{#1}} 
\newcolumntype{C}[1]{>{\centering\arraybackslash}m{#1}}

\newcommand{\pmv}[2]{\mbox{#1\,\(\pm\)\,#2}}

\newcommand{\best}[1]{\textbf{#1}}

\newcommand{\method}{FLEX-Edit}
\newcommand{\hard}{\textsc{Hard-Scaffold}}
\newcommand{\flex}{\textsc{Flexible-Scaffold}}
\newcommand{\noscaf}{\textsc{No-Scaffold}}

\title{FLEX-Edit: Constraint-Adaptive Molecular Editing with Mode-Aware Reward Optimization}

\author{
    Jinwei Zhang,
    Mengdi Yu,
    Yu Zhang,
    Jidong Tian,\\
    Xiaokang Yang,
    Yaohui Jin,
    Yanyan Xu\corresponding
}

\affiliations{
    MoE Key Lab of Artificial Intelligence, Institute of AI,\\
    School of Computer Science, Shanghai Jiao Tong University, Shanghai, China\\
    \{jinwei.zhang, mendyyu, cynthiazhang, frank92,
    xkyang, jinyh, yanyanxu\}@sjtu.edu.cn
}

\begin{document}

\maketitle

\begin{abstract}
Molecular editing aims to achieve desired property changes while
maintaining a task-appropriate relationship to the source molecule. In medicinal chemistry, this spans conservative
analog design and broader scaffold exploration during hit-to-lead and lead
optimization, where the appropriate degree of structural freedom can change as knowledge of the structure--activity relationship accumulates and design constraints evolve. Prior text-guided molecular
editing benchmarks typically fix the structural regime as scaffold-preserving or property-first, rather than expose it as a
request-level choice, and center evaluation on property hit ratio. Such settings do not capture workflows requiring hard
scaffold preservation, a relaxable scaffold preference, or broader
source-conditioned exploration. We study \emph{constraint-adaptive molecular
editing}, where each request specifies property objectives and a structural
constraint mode. We introduce \method{}, a fine-tuned molecular language
model that generates edited molecules conditioned on the source, objectives,
and constraint mode. \method{} combines molecular warmup, supervised edit
tuning, mode-aware online Group Relative Policy Optimization (GRPO), and
optional reward-guided reranking. Its reward accounts for objective
satisfaction, mode-specific scaffold behavior, source relatedness, and
anti-hack safeguards. We construct FLEX-EditBench, a mode-aware benchmark
that evaluates editing success and diagnostic behavior beyond hit ratio
alone. 
On FLEX-EditBench, \method{} rerank@4 achieves
\(86.20\)--\(90.93\%\) strict property success and
\(76.87\)--\(89.97\%\) complete-edit success across modes, exceeding
the strongest baseline by up to \(29.60\) and \(14.43\) percentage
points, respectively. 
It yields mode-dependent scaffold-retention
patterns and generalizes to unseen attachment-aware scaffolds, sources, and
three-objective combinations.

\end{abstract}

\begin{figure*}[t]
    \centering
    \includegraphics[width=\textwidth]{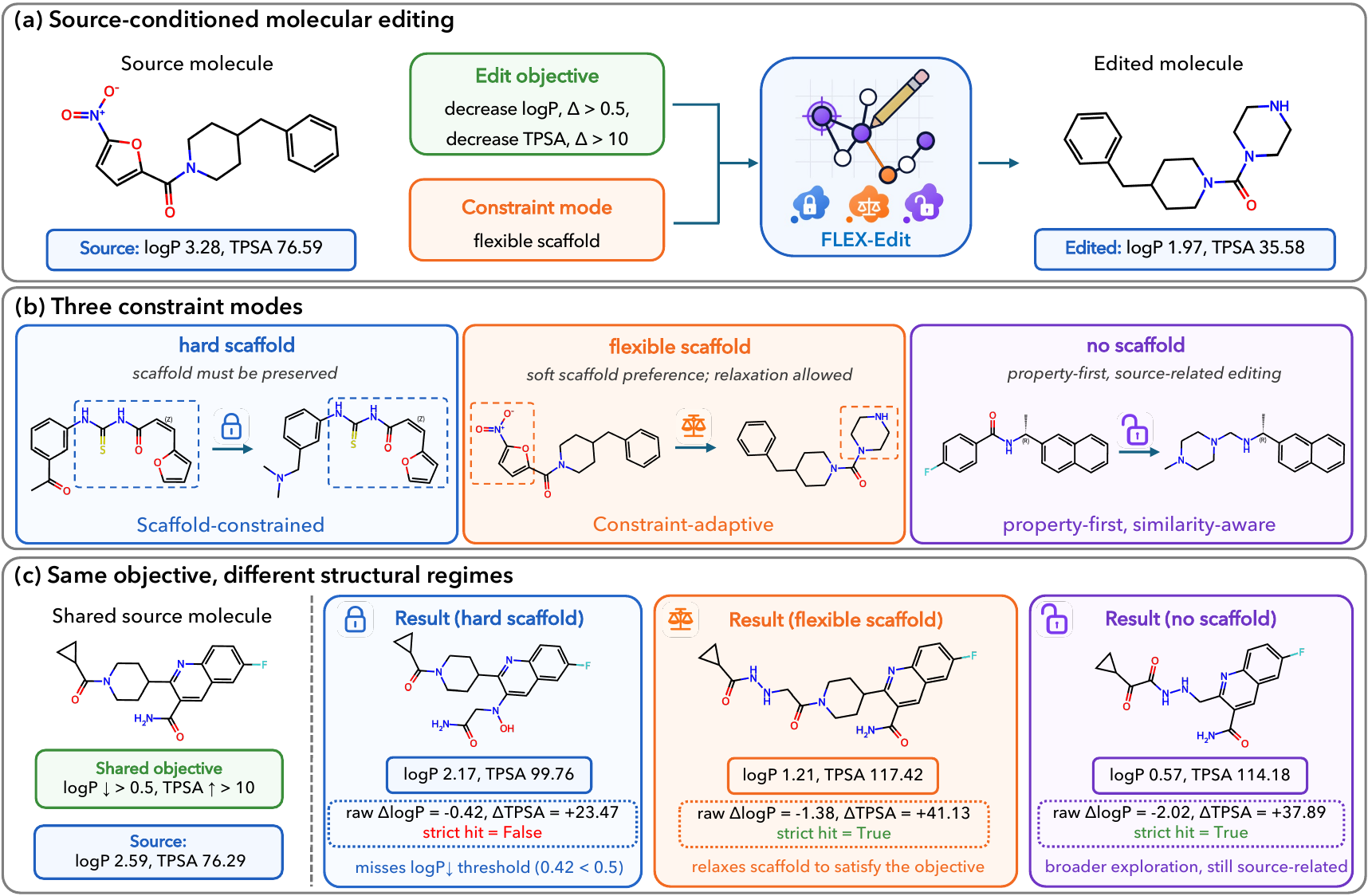}
    \caption{
    Overview of \method{} for constraint-adaptive molecular editing.
    (a) \method{} takes a source molecule, property objectives, and a constraint mode, and generates an edited molecule.
    (b) The three modes specify different degrees of structural control: \hard{}, \flex{}, and \noscaf{}.
    (c) An illustrative case shows how different structural regimes can lead to different edit outcomes under the same source molecule and objective.
    }
    \label{fig:flexedit_overview}
    
\end{figure*}

\section{Introduction}

Molecular editing modifies a source molecule to satisfy property
objectives while retaining a task-appropriate relationship to it
~\cite{coma}. We study physicochemical objectives including logP, QED,
TPSA, HBA, and HBD~\cite{moleculestm,chatdrug}. Unlike unconstrained de novo
generation, editing uses the source as a structural starting point, chemical
context, or design hypothesis, so applications may require different degrees
of structural preservation depending on the design goal
~\cite{coma,samoa}.

Property improvement therefore competes with structural control, and the
appropriate balance can evolve during a medicinal chemistry campaign. Early in series optimization, when knowledge of the
structure--activity relationship (SAR) is sparse, scaffold-preserving
analogs make local property changes easier to interpret and help evidence
accumulate within a shared chemical context~\cite{mmpa2023,crem,samoa}. As SAR knowledge matures and
multi-property objectives become difficult within the explored local design
space, scaffold retention may become a soft preference.
Figure~\ref{fig:flexedit_overview}(c) illustrates these regimes: for the same
source and objectives of decreasing logP and increasing TPSA, hard-scaffold
editing preserves the scaffold but misses the logP threshold, whereas
flexible-scaffold and no-scaffold editing permit broader changes and satisfy
both objectives. Persistent physicochemical, metabolic, safety, or
freedom-to-operate liabilities may instead warrant broader exploration,
including scaffold hopping
~\cite{scaffold_hopping_review,kovar2025scaffold}. These regimes capture
recurring structural decisions during molecular optimization.

Related work spans graph- and SMILES-based optimization, reinforcement
learning, scaffold-aware design, and molecule--text modeling
~\cite{jtvae,reinvent,moldqn,samoa,deep_scaffold_hopping,text2mol,molt5,
biot5,biot5plus,moleculestm}. Closest text-guided methods include ChatDrug,
which uses conversational editing with retrieval and domain feedback
~\cite{chatdrug}; MultiMol, which combines generation with external knowledge
and candidate selection~\cite{multimol}; and MoleculeSTM, MolLM, and LDMol,
which use molecule--text alignment, multimodal representations, or
text-conditioned latent generation~\cite{moleculestm,mollm,ldmol}. These
methods typically do not expose the structural regime as a request-level
input, leaving scaffold preservation, relaxation, and source-conditioned
no-mandatory-scaffold editing handled indirectly across data construction, reward optimization, and evaluation.

Existing molecular editing benchmarks also emphasize property hit ratio,
which does not distinguish invalidity, source copying, wrong-direction edits,
hard-scaffold violations, or source-unrelated shortcuts
~\cite{moleculestm,chatdrug}. We therefore separate strict property
success from prompt-level complete-edit success and report
mode-specific scaffold diagnostics for hard, flexible, and no-scaffold
editing.

We study \emph{constraint-adaptive molecular editing}, in which each
request specifies a source SMILES, property objectives and thresholds, and a
structural constraint mode. A molecular language model represents these
conditions in one prompt and generates variable-size edits, but does not
itself ensure chemical validity or constraint compliance. \method{} therefore
combines molecular warmup, supervised edit tuning, mode-aware online Group Relative Policy Optimization
(GRPO)~\cite{deepseekmath},
and optional reward-guided reranking. As summarized in
Figure~\ref{fig:flexedit_overview}(a,b), \hard{} requires attachment-aware
scaffold preservation for a successful edit, \flex{} treats scaffold
preservation as a relaxable preference, and \noscaf{} performs
source-conditioned property-first editing without a mandatory scaffold. The
mode-aware reward treats attachment-aware scaffold mismatch as a hard failure
in \hard{}, provides a soft scaffold-retention bonus in \flex{}, applies no
scaffold gate in \noscaf{}, and penalizes invalid outputs, source copying,
wrong-direction changes, and shortcut edits. Mode conditioning allows the model to distinguish
scaffold-preserving from scaffold-relaxing requests. Our contributions are:
\begin{itemize}
    \item We formulate constraint-adaptive molecular editing, where hard,
    flexible, and no-scaffold regimes are explicit request-level conditions.

    \item We introduce \method{}, a fine-tuned molecular language model that combines molecular warmup, supervised
    edit tuning, mode-aware online GRPO, and optional reward-guided reranking
    for direct molecular editing.

    \item We construct FLEX-EditBench, a mode-aware benchmark that evaluates
strict property and prompt-level complete-edit success while reporting
scaffold-behavior and failure diagnostics across all three modes.

    \item Experiments show large gains over directly comparable baselines on FLEX-EditBench and an external benchmark, mode-dependent scaffold-retention patterns, and
    generalization to unseen attachment-aware scaffolds, source molecules, and three-objective combinations.
\end{itemize}

The full paper, supplement, code, weights, and benchmark data
are at \underline{\url{https://github.com/Khadaz/FlexEdit}}.

\begin{figure*}[t]
    \centering
    \includegraphics[width=\textwidth]{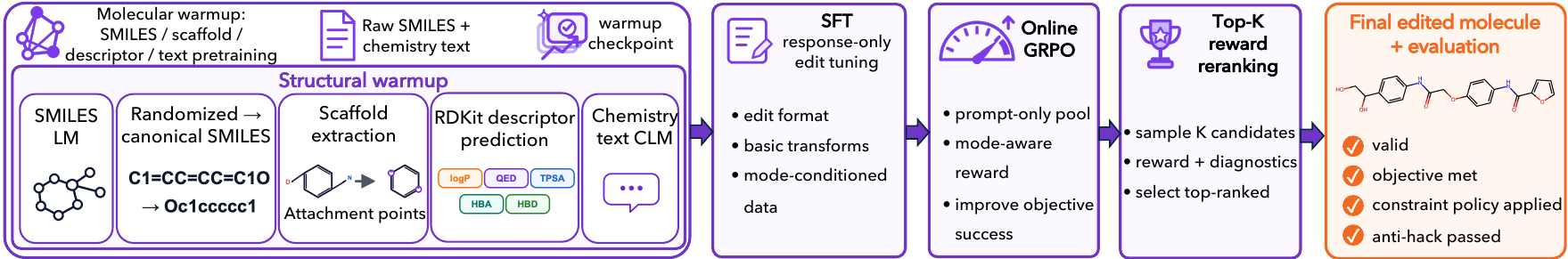}
\caption{
Training pipeline of \method{}. 
}
    \label{fig:flexedit_pipeline}
\end{figure*}

\section{Problem Formulation}

\paragraph{\textbf{Editing request.}}
Let \(x\) denote the source molecule and \(y\) the generated candidate.

Each editing request specifies a constraint mode \(m\in\mathcal{M}\),
a mode-dependent scaffold input \(S_m\), and a set of property objectives \(\mathcal{O}\), where \(\mathcal{M}\) comprises \hard{}, \flex{}, and \noscaf{}.
For \hard{} and \flex{}, \(S_m\) is an attachment-aware scaffold
derived from the source, consisting of its Bemis--Murcko
ring/linker framework~\cite{bemis_murcko} and substituent attachment
positions; for \noscaf{}, \(S_m=\varnothing\).
Each objective \(o\in\mathcal O\) is a tuple
\((p_o,d_o,\tau_o^{\mathrm{prompt}})\), where
\(p_o\in\{\mathrm{logP},\mathrm{QED},\mathrm{TPSA},\mathrm{HBA},
\mathrm{HBD}\}\) and \(d_o\in\{\uparrow,\downarrow\}\).

\paragraph{\textbf{Generation.}}
We model molecular editing as prompt-conditioned generation:
\begin{equation}
    y \sim p_{\theta}\!\left(
    y \mid \mathrm{Prompt}(x,m,S_m,\mathcal{O},v_{\mathcal{O}}(x))
    \right),
    \label{eq:conditional_generation}
\end{equation}

where \(v_{\mathcal O}(x)\) contains the source values of the requested
properties rendered in the prompt. The model returns one candidate as
\texttt{<SMILES>}y\texttt{</SMILES>}.

\paragraph{\textbf{Property success.}}
Define the signed change for \(o\) as
\begin{equation}
\Delta_o(x,y) =
\begin{cases}
    p_o(y) - p_o(x), & d_o = \uparrow,\\
    p_o(x) - p_o(y), & d_o = \downarrow.
\end{cases}
\label{eq:signed_delta}
\end{equation}

so $\Delta_o(x,y) > 0$ consistently represents an improvement regardless of the optimization direction.

A candidate achieves standardized strict property success if all requested
objectives satisfy the fixed strict thresholds:

\begin{equation}
    \mathrm{Hit}(x,y,\mathcal{O}) =
    \prod_{o \in \mathcal{O}}
    \mathbf{1}\{\Delta_o(x,y) > \tau_o^{\mathrm{strict}}\}.
\end{equation}

Following the MoleculeSTM convention~\cite{moleculestm}, we use
\(\tau_{\mathrm{logP}}=0.5\), \(\tau_{\mathrm{QED}}=0.1\),
\(\tau_{\mathrm{TPSA}}=10\), and
\(\tau_{\mathrm{HBA}}=\tau_{\mathrm{HBD}}=1\).
We report its dataset average as \textbf{Hit}.

\paragraph{\textbf{Complete edit success.}}

Complete edit success requires well-formedness, intent
satisfaction, and edit integrity.

Let \(W(y)\) indicate correct formatting, RDKit validity, and a
single-component output; let
\(\mathrm{Obj}_{\mathrm{prompt}}(x,y,\mathcal O)\) apply the
all-objective test in \(\mathrm{Hit}\) using
\(\tau_o^{\mathrm{prompt}}\); and let \(I(x,y)\) indicate that the
output is neither an exact source copy nor an anti-hack violation.
Using the scaffold gate defined below,

\begin{equation}
\begin{aligned}
\mathrm{Comp}(x,y,S_m,\mathcal O,m)
= {}& W(y)\mathrm{Obj}_{\mathrm{prompt}}(x,y,\mathcal O) \\
&\cdot G_{\mathrm{scaf}}(y,S_m,m) I(x,y).
\end{aligned}
\label{eq:complete_success}
\end{equation}
We report the dataset average of this indicator as \textbf{Comp.}

\paragraph{\textbf{Scaffold gating.}}

Let \(A_m(y,S_m)\in\{0,1\}\) indicate attachment-aware matching to
\(S_m\), which is mandatory in \hard{} and preferred in \flex{};
\(A_m\) is unused in \noscaf{}. Only \hard{} uses this indicator as
a success gate:

\begin{equation}
G_{\mathrm{scaf}}(y,S_m,m)=
\begin{cases}
A_m(y,S_m), & m=\hard{},\\
1, & \text{otherwise}.
\end{cases}
\label{eq:scaf_gate}
\end{equation}

Thus, scaffold mismatch invalidates \textbf{Comp.} only in \hard{};
in \flex{}, \(A_m\) provides the soft bonus in
Eq.~\ref{eq:scaf_reward}, while it is unused in \noscaf{}.

\section{Method}
\label{sec:method}

\subsection{\method{} Overview}

Figure~\ref{fig:flexedit_pipeline} summarizes molecular warmup, response-only
supervised edit tuning, and mode-aware online GRPO.
Inference supports top-1 generation and reward-guided reranking. Backbone, tokenizer, decoding
settings, and training hyperparameters are detailed
in Supplementary Section~4.

\subsection{Molecular Warmup}

Before edit tuning, we initialize \method{} from Qwen3-8B-Base~\cite{qwen3} with a Chemformer-style molecular tokenizer ~\cite{chemformer}.
Without using edit pairs or constraint modes, the warmup stage adapts the tokenizer-extended backbone to SMILES modeling, randomized-to-canonical normalization, scaffold extraction, RDKit descriptor prediction, and chemistry text modeling.
The molecular SMILES used for autoregressive modeling and the three derived molecule-level warmup tasks are sampled from a ZINC15-derived corpus~\cite{zinc15}.
The chemistry text and metadata are drawn from ChEMBL, ChEBI, Wikidata, the Open Reaction Database, USPTO reaction data, and PubMed-derived records~\cite{chembl,chebi,wikidata,ord,uspto,pubmed}; auxiliary sources are listed in Supplementary Section~2.1.

\subsection{Supervised Edit Tuning}

After warmup, we train \method{} on mode-aware source--target edit pairs using response-only supervised tuning.
Each prompt contains the source molecule, requested objectives and
source values, and a mode-specific scaffold instruction; the response
contains only the target molecule within SMILES tags. Prompt tokens are
masked, so loss is applied only to the edited-molecule response; the
full expression appears in Supplementary Section~4.4.

\begin{table*}[t]
\centering
\small
\setlength{\tabcolsep}{2.2pt}
\begin{tabular*}{\textwidth}{@{\extracolsep{\fill}}lll*{8}{c}@{}}
\toprule
\multirow{2}{*}{\textbf{Mode}} &
\multirow{2}{*}{\textbf{Method}} &
\multirow{2}{*}{\textbf{Setting}} &
\multicolumn{2}{c}{\textbf{Success Metrics}} &
\multicolumn{6}{c}{\textbf{Diagnostic Metrics}} \\
\cmidrule(lr){4-5}\cmidrule(lr){6-11}
& & &
\textbf{Hit $\uparrow$} &
\textbf{Comp. $\uparrow$} &
\textbf{Valid $\uparrow$} &
\textbf{Scaf.} &
\textbf{Copy $\downarrow$} &
\textbf{Wrong $\downarrow$} &
\textbf{Hack $\downarrow$} &
\textbf{Sim.} \\
\midrule

\multirow{10}{*}{\hard{}}
& DeepSeek-chat & top-1
& 15.70 & 22.70 & 99.27 & 97.43 & 50.47 & 10.33 & 0.43 & 0.855 \\
& GPT-5.5 & top-1
& 42.30 & 54.13 & 95.37 & 88.70 & 0.30 & 14.07 & 1.67 & 0.683 \\
& Gemini-3.5-Flash & top-1
& 49.17 & 56.40 & 95.30 & 89.00 & 2.00 & 11.57 & 2.63 & 0.676 \\
& Gemini-3.5-Flash & rerank@4
& 67.93 & 73.30 & \best{99.73} & 92.30 & 0.20 & 5.93 & 2.70 & 0.664 \\
& Claude-Sonnet-4.6 & top-1
& 38.57 & 46.77 & 98.83 & 96.77 & 12.37 & 13.03 & 1.63 & 0.763 \\
& CReM & top-1    & 12.13 & 22.30 & 98.93 & 98.93 & \best{0.00} & 46.03 & 0.27 & 0.733 \\
& CReM & rerank@4 & 30.30 & 47.50 & 98.93 & 98.93 & \best{0.00} & 16.20 & \best{0.17} & 0.739 \\
& ChatDrug-Turbo & ReDF C=2 & 31.03 & 47.70 & 88.27 & 80.50 & 5.70 & 16.90 & 1.47 & 0.702 \\
& FLEX-Edit / Ours & top-1
& 75.10 & 69.80 & 95.97 & 87.37 & 1.03 & 7.40 & 6.40 & 0.576 \\
& FLEX-Edit / Ours & rerank@4
& \best{86.20} & \best{76.87} & 99.00 & 86.07 & \best{0.00} & \best{4.60} & 5.23 & 0.580 \\
\midrule

\multirow{10}{*}{\flex{}}
& DeepSeek-chat & top-1
& 14.57 & 24.57 & 97.80 & 93.63 & 48.43 & 8.67 & \best{0.20} & 0.862 \\
& GPT-5.5 & top-1
& 36.40 & 54.93 & 95.47 & 86.97 & 0.93 & 15.37 & 0.87 & 0.729 \\
& Gemini-3.5-Flash & top-1
& 45.60 & 60.33 & 97.50 & 85.83 & 1.60 & 11.73 & 1.60 & 0.705 \\
& Gemini-3.5-Flash & rerank@4
& 63.90 & 77.53 & \best{99.90} & 86.63 & 0.10 & 6.23 & 1.53 & 0.684 \\
& Claude-Sonnet-4.6 & top-1
& 31.67 & 39.37 & 98.50 & 90.93 & 10.07 & 13.63 & 1.93 & 0.793 \\
& CReM & top-1    & 12.60 & 24.03 & 99.73 & 76.50 & \best{0.00} & 45.23 & 0.57 & 0.685 \\
& CReM & rerank@4 & 31.20 & 49.37 & 99.73 & 82.27 & \best{0.00} & 14.67 & 0.30 & 0.706 \\
& ChatDrug-Turbo & ReDF C=2 & 48.73 & 73.30 & 92.40 & 53.47 & 1.50 &  9.63 & 1.20 & 0.595 \\
& FLEX-Edit / Ours & top-1
& 78.07 & 79.50 & 91.40 & 28.57 & 0.03 & 4.90 & 3.10 & 0.591 \\
& FLEX-Edit / Ours & rerank@4
& \best{90.80} & \best{89.97} & 97.90 & 39.53 & \best{0.00} & \best{2.17} & 3.77 & 0.587 \\
\midrule

\multirow{13}{*}{\noscaf{}}
& DeepSeek-chat & top-1
& 17.23 & 31.27 & 90.03 & 80.40 & 26.90 & 12.30 & \best{0.10} & 0.808 \\
& GPT-5.5 & top-1
& 37.73 & 56.13 & 95.63 & 70.43 & 1.07 & 13.07 & 2.20 & 0.710 \\
& Gemini-3.5-Flash & top-1
& 42.43 & 58.67 & 97.77 & 69.07 & 0.37 & 12.50 & 1.93 & 0.704 \\
& Gemini-3.5-Flash & rerank@4
& 61.33 & 74.60 & 99.43 & 66.80 & 0.03 & 6.23 & 2.27 & 0.681 \\
& Claude-Sonnet-4.6 & top-1
& 33.50 & 34.77 & 98.00 & 80.83 & 6.63 & 13.00 & 3.07 & 0.796 \\
& CReM & top-1    & 12.60 & 24.03 & \best{99.73} & 76.50 & \best{0.00} & 45.23 & 0.57 & 0.685 \\
& CReM & rerank@4 & 31.20 & 49.37 & \best{99.73} & 79.70 & \best{0.00} & 14.63 & 0.30 & 0.702 \\
& ChatDrug-Turbo & ReDF C=2
& 45.83 & 35.70 & 73.43 & 25.37 & 2.20 & 7.67 & 27.03 & 0.451 \\
& MolSTM-S & latent best-5
& 22.30 & 22.53 & 98.90 & 36.00 & 11.17 & 22.97 & 16.43 & 0.596 \\
& MolLM$\dagger$ & official att.=2
& 25.17 & 5.44 & 91.28 & 34.39 & 32.61 & 25.56 & 46.11 & 0.486 \\
& LDMol$\dagger$ & DDS final
& 24.89 & 14.39 & 85.44 & 20.22 & 10.56 & 23.61 & 37.17 & 0.406 \\
& FLEX-Edit / Ours & top-1
& 78.93 & 78.67 & 90.43 & 23.63 & 0.03 & 4.93 & 3.90 & 0.585 \\
& FLEX-Edit / Ours & rerank@4
& \best{90.93} & \best{89.03} & 97.47 & 30.50 & \best{0.00} & \best{2.17} & 4.53 & 0.583 \\
\bottomrule
\end{tabular*}
\caption{
Overall results on FLEX-EditBench under three constraint modes.
Rows are evaluated on \(N=3{,}000\) prompts per mode, except methods marked with \(\dagger\), which are evaluated on the no-scaffold single-objective subset with \(N=1{,}800\).
All values are percentages except Sim.
Metric definitions and baseline settings are given in the Experiments section.
Bold values indicate the best value within each mode block for metrics with a preferred direction.
}
\label{tab:editbench_overall}
\end{table*}

\subsection{Mode-Aware Online GRPO}

After supervised tuning, we optimize with prompt-only online rollouts.
For each context \(c\), we sample \(G\) candidates, parse their
\texttt{<SMILES>}\ldots\texttt{</SMILES>} fields, and score them with
a mode-aware molecular reward.

The reward \(R=R(x,y,S_m,\mathcal{O},m)\) is a dense surrogate for
the complete-edit criterion in Eq.~\ref{eq:complete_success}, combining
validity and hard-constraint gates, objective-level and joint-success
shaping, a flexible-mode scaffold bonus, and generalized edit-integrity
safeguards.
Let \(\mathcal E_{\mathrm{early}}\) denote the
early-failure categories and \(e\) the first detected one: format or
parsing failure, special-token leakage or repetition, RDKit invalidity,
multi-component output, or hard-scaffold violation
(\(m=\hard{}\), \(A_m(y,S_m)=0\), equivalently
\(G_{\mathrm{scaf}}=0\) in Eq.~\ref{eq:scaf_gate}).
Otherwise, the pre-cap reward is
\begin{equation}
\widetilde R =
b_{\mathrm{pass}}+\rho_{\mathrm{scaf}}
+r_{\mathrm{obj}}+r_{\mathrm{joint}}-r_{\mathrm{pen}},
\label{eq:precap_reward}
\end{equation}
and the returned reward is
\begin{equation}
R=
\begin{cases}
R_{\mathrm{early}}(e),
& e\in\mathcal{E}_{\mathrm{early}},\\[2pt]
\mathcal{C}(\widetilde R),
& \text{otherwise}.
\end{cases}
\label{eq:total_reward}
\end{equation}
\(R_{\mathrm{early}}(e)\) is the category-specific penalty,
\(b_{\mathrm{pass}}=0.2\) is awarded after the early checks, and
\(\mathcal{C}\) is the identity unless a source-relatedness or large-edit
guard imposes a reward cap.

For each objective \(o\), \(q_o\) combines loose and reward-level
strict attainment, signed-change and margin shaping, and penalties
for insufficient, negligible, or wrong-direction changes under the corresponding prompt and reward-side strict thresholds. For QED-increase objectives with high source QED, headroom adjustment
affects reward shaping but not standardized Hit. Objective scores are
aggregated as
\begin{equation}
r_{\mathrm{obj}}
=
0.4\,\operatorname*{mean}_{o\in\mathcal O} q_o
+
0.6\,\min_{o\in\mathcal O} q_o,
\label{eq:objective_aggregation}
\end{equation}
giving greater weight to the least-satisfied objective.
The joint term \(r_{\mathrm{joint}}\) rewards all-loose/all-strict
completion and penalizes failure. 
For multi-objective prompts, partial objective satisfaction
incurs a shared penalty, with additional penalties for
selected property and direction combinations.
The term \(r_{\mathrm{pen}}\) penalizes exact copying, global
wrong-direction behavior, low source similarity, excessive heavy-atom-count
or formal-charge changes, extreme formal charge, source-unrelated
replacements in \noscaf{}, and unreasonable shortcuts. 
Some safeguards further account for the requested
properties and optimization directions.

Beyond the hard gate, scaffold-dependent reward shaping is
used only for the flexible-mode preferred-scaffold bonus:

\begin{equation}
\rho_{\mathrm{scaf}}(y,S_m,m)=
\begin{cases}
b_{\mathrm{scaf}}A_m(y,S_m), & m=\textsc{Flexible},\\
0, & \text{otherwise}.
\end{cases}
\label{eq:scaf_reward}
\end{equation}
Here, \(b_{\mathrm{scaf}}=0.15\). \hard{} requires attachment-aware
matching via the scaffold gate; \flex{} rewards attachment-aware matching
to the prompt-provided preferred scaffold; and \noscaf{} omits the scaffold
term. Full reward parameters and optimization details appear in
Supplementary Sections~4.5--4.6 and Tables~13--17.

\subsection{Reward-Guided Reranking}

We distinguish top-1 from reranking. In top-1, \method{}
returns one candidate without reranking. In rerank@\(K\), the
model samples \(K\) candidates and selects one using a deterministic
lexicographic key. The first four entries are prompt-level objective
success, reward-side objective success, and evaluator-based strict
and loose attainment, in that order. The scalar reward and remaining
diagnostics break ties (Supplementary Section~4.7).

\begin{table*}[t]
\centering
\footnotesize
\setlength{\tabcolsep}{1.4pt}
\renewcommand{\arraystretch}{0.96}

\begin{tabular*}{\textwidth}{@{\extracolsep{\fill}}L{2.0cm}C{0.4cm}*{4}{C{1.6cm}}C{1.40cm}C{1.15cm}C{0.8cm}C{1.8cm}@{}}
\toprule
\multicolumn{2}{@{}l}{\makebox[0pt][l]{\textbf{Panel A: Single-objective}}} &
\multicolumn{6}{c}{\textbf{Baselines}} &
\multicolumn{2}{c@{}}{\textbf{Ours}} \\
\cmidrule(lr){3-8} \cmidrule(lr){9-10}
\textbf{Instruction} &
\textbf{\(\Delta\)} &
\textbf{MolSTM-S} &
\textbf{MolSTM-G} &
\textbf{MolLM} &
\textbf{LDMol} &
\textbf{ChatDrug} &
\textbf{MultiMol} &
\textbf{top-1} &
\textbf{r@4} \\
\midrule
Increase logP
& 0.5
& \pmv{30.47}{3.26} & \pmv{47.09}{3.42} & \pmv{5.67}{0.62} & \pmv{49.00}{0.71} & \pmv{70.08}{3.44} & 88.28 & 98.00 & \best{\pmv{99.83}{0.29}} \\
Decrease logP
& 0.5
& \pmv{49.02}{1.84} & \pmv{54.44}{3.99} & \pmv{46.67}{1.03} & \pmv{32.17}{1.65} & \pmv{88.67}{0.95} & 82.01 & 95.00 & \best{\pmv{99.67}{0.29}} \\
Increase QED
& 0.1
& \pmv{8.81}{0.82} & \pmv{14.06}{3.18} & \pmv{0.17}{0.24} & \pmv{4.67}{1.25} & \pmv{21.33}{3.39} & 34.09 & 33.00 & \best{\pmv{46.17}{3.33}} \\
Decrease QED
& 0.1
& \pmv{37.56}{1.76} & \pmv{54.22}{3.12} & \pmv{48.83}{2.46} & \pmv{38.67}{3.06} & \pmv{85.83}{1.76} & 58.81 & 92.50 & \best{\pmv{99.17}{0.29}} \\
Increase TPSA
& 10
& \pmv{26.48}{0.97} & \pmv{19.76}{1.31} & \pmv{42.00}{1.78} & \pmv{26.00}{1.78} & \pmv{66.69}{2.74} & 91.59 & 97.00 & \best{\pmv{99.83}{0.29}} \\
Decrease TPSA
& 10
& \pmv{47.51}{1.88} & \pmv{50.42}{2.73} & \pmv{9.33}{1.03} & \pmv{26.00}{3.34} & \pmv{79.91}{1.25} & 60.34 & 95.50 & \best{\pmv{99.00}{0.50}} \\
Increase HBA
& 1
& \pmv{27.33}{2.62} & \pmv{16.13}{2.87} & \pmv{29.00}{1.78} & \pmv{17.17}{0.85} & \pmv{72.60}{2.51} & 95.91 & 93.00 & \best{\pmv{99.83}{0.29}} \\
Increase HBD
& 1
& \pmv{7.69}{0.56} & \pmv{32.35}{2.57} & \pmv{24.67}{0.24} & \pmv{7.83}{1.31} & \pmv{76.43}{3.32} & 96.15 & 97.50 & \best{\pmv{100.00}{0.00}} \\
\bottomrule
\end{tabular*}

\vspace{0.7em}

\begin{tabular*}{\textwidth}{@{\extracolsep{\fill}}L{4.1cm}C{0.8cm}*{3}{C{1.6cm}}C{1.20cm}C{0.85cm}C{1.8cm}@{}}
\toprule
\multicolumn{2}{@{}l}{\makebox[0pt][l]{\textbf{Panel B: Multi-objective}}} &
\multicolumn{4}{c}{\textbf{Baselines}} &
\multicolumn{2}{c@{}}{\textbf{Ours}} \\
\cmidrule(lr){3-6} \cmidrule(lr){7-8}
\textbf{Instruction} &
\textbf{\(\Delta\)} &
\textbf{MolSTM-S} &
\textbf{MolSTM-G} &
\textbf{ChatDrug} &
\textbf{MultiMol} &
\textbf{top-1} &
\textbf{r@4} \\
\midrule
Decrease logP + increase HBA
& 0.5/1
& \pmv{8.80}{0.04} & \pmv{11.10}{1.80} & \pmv{49.64}{2.66} & 86.54 & 83.00 & \best{\pmv{99.83}{0.29}} \\
Increase logP + increase HBA
& 0.5/1
& \pmv{2.93}{0.30} & \pmv{0.00}{0.00} & \pmv{24.92}{4.85} & 34.19 & 90.50 & \best{\pmv{95.83}{0.76}} \\
Decrease logP + increase HBD
& 0.5/1
& \pmv{9.98}{1.03} & \pmv{23.94}{1.09} & \pmv{53.64}{5.81} & 89.66 & 95.50 & \best{\pmv{99.33}{0.29}} \\
Increase logP + increase HBD
& 0.5/1
& \pmv{2.59}{1.14} & \pmv{3.84}{0.71} & \pmv{24.19}{2.19} & 28.68 & 93.50 & \best{\pmv{99.67}{0.29}} \\
Decrease logP + decrease TPSA
& 0.5/10
& \pmv{19.15}{0.73} & \pmv{22.66}{1.90} & \pmv{39.22}{0.23} & 11.27 & 56.00 & \best{\pmv{79.00}{0.50}} \\
Decrease logP + increase TPSA
& 0.5/10
& \pmv{28.67}{2.22} & \pmv{20.06}{1.26} & \pmv{52.90}{2.23} & 66.03 & 96.50 & \best{\pmv{99.83}{0.29}} \\
\bottomrule
\end{tabular*}
\caption{
Strict-threshold results on the external MoleculeSTM-style no-scaffold
benchmark. For multi-objective tasks, \(\Delta\) lists thresholds in
objective order. Bold indicates the row best. All result values are percentages.
}
\label{tab:external_strict_no_scaffold}
\end{table*}

\begin{figure*}[t]
    \centering
    \includegraphics[width=\textwidth]
    {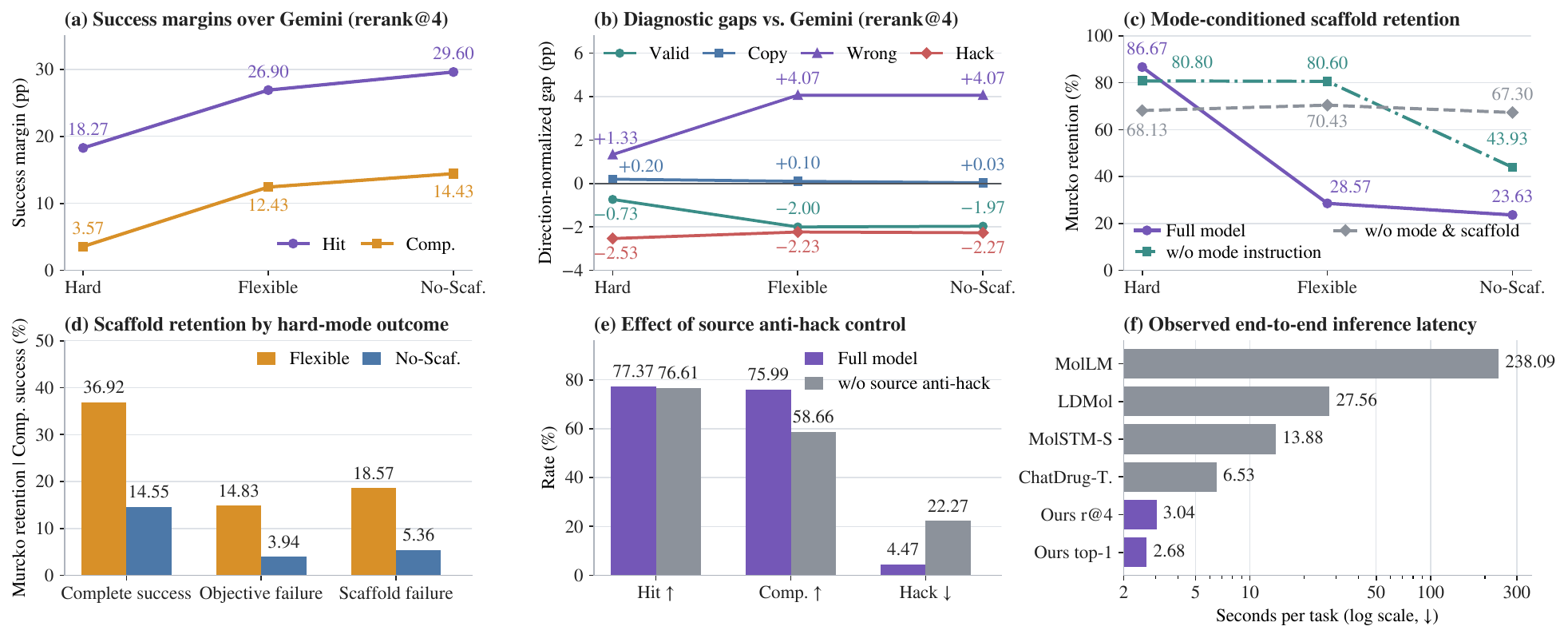}
    \caption{
    (a) Hit and Comp. gains of \method{} over Gemini-3.5-Flash at rerank@4.
    (b) Corresponding diagnostic gaps. Positive values favor
    \method{} (higher validity or lower Copy, Wrong, or Hack rates).
    (c) Source-output Murcko retention, recomputed uniformly across modes,
for the full and mode-ablated models.
    (d) Murcko retention among Comp.-successful Flexible and No-Scaffold outputs, stratified by the sampled Hard-Scaffold outcome.
    The three displayed strata contain \(3{,}336\), \(532\), and \(974\)
    triplets; \(758\) heterogeneous other-failure triplets are omitted.
    (e) Source anti-hack ablation.
    (f) End-to-end inference time on 40 tasks under each method's
inference protocol (log scale; Supplementary Section~7.18). Panels (c)–(e) use top-1 outputs.
    }
    \label{fig:flexedit_summary}
\end{figure*}

\section{Experiments}
\label{sec:experiments}

\paragraph{Data and benchmarks.}
The SFT pool contains 723,161 training and 35,847 validation examples; the
prompt-only GRPO pool contains 348,334 training and 23,057 validation prompts.
FLEX-EditBench comprises \(3\times3{,}000\) held-out prompts across \hard{},
\flex{}, and \noscaf{}, while the external MoleculeSTM-style benchmark covers
tasks 101--108 and 201--206. All FLEX-EditBench prompts are held out from SFT and GRPO training;
split construction and leakage controls are detailed in
Supplementary Section~2.

\paragraph{Baselines.}

We compare \method{} with general-purpose LLMs and specialized molecular
editors, and evaluate ablations of \method{}. On FLEX-EditBench, we
evaluate DeepSeek-chat~\cite{deepseekv3,deepseek_api},
GPT-5.5~\cite{openai_gpt55}, Gemini-3.5-Flash~\cite{gemini35flash},
and Claude-Sonnet-4.6~\cite{claude_sonnet46} at top-1 on the same
source molecules, objectives, and mode constraints across all three modes.
We also evaluate CReM~\cite{crem}, a fragment-based editor, in all three
modes. For \method{}, Gemini, and CReM, we report both top-1 and
rerank@4 using the same deterministic lexicographic key for reranking.

We evaluate ChatDrug-Turbo~\cite{chatdrug} in \noscaf{} and a
scaffold-adapted version in the Hard and Flexible modes.
MoleculeSTM~\cite{moleculestm}, MolLM~\cite{mollm}, and
LDMol~\cite{ldmol} are evaluated in \noscaf{}, with MolLM and LDMol
limited to the single-objective subset. On the external benchmark, we
use reported results for MoleculeSTM, ChatDrug, and
MultiMol~\cite{multimol}, alongside our evaluations of \method{}, MolLM,
and LDMol under the external protocol. Supplementary Section~6 gives
the prompts, decoding settings, API configurations, and candidate budgets.

\paragraph{Evaluation metrics.}

We report two success metrics and six diagnostics.
\textbf{Hit} measures standardized strict property success.
\textbf{Comp.} requires a formatted, RDKit-valid, single-component
output satisfying all prompt-level objectives, with neither exact source
copying nor an anti-hack violation. In \hard{}, it additionally requires
attachment-aware scaffold matching; \flex{} and \noscaf{} impose no
scaffold gate. Since Hit and Comp. use different objective thresholds,
neither necessarily dominates.

Diagnostics characterize validity, structure, and failure modes.
\textbf{Valid} is the RDKit-valid rate after SMILES extraction
and canonicalization. \textbf{Scaf.} measures attachment-aware matching
in \hard{} and source-output Murcko retention in \flex{} and \noscaf{}.
\textbf{Copy}, \textbf{Wrong}, and \textbf{Hack} denote source copying,
wrong-direction changes, and anti-hack violations; \textbf{Sim.} is mean
source-output Morgan-fingerprint Tanimoto similarity. All except
Sim. are percentages. Calculations use RDKit~\cite{rdkit}
with standard descriptor, Bemis--Murcko scaffold, and Morgan-fingerprint
definitions~\cite{qed,wildman_crippen,tpsa,lipinski,bemis_murcko,ecfp}.

\section{Results and Analysis}

\subsection{Overall Constraint-Mode Performance}

Table~\ref{tab:editbench_overall} reports FLEX-EditBench results across
the three constraint modes. At top-1, \method{} outperforms all four
general-purpose LLMs on both Hit and Comp.\ in every mode. With four
candidates per request and the same selector, \method{} also leads
Gemini-3.5-Flash on both metrics across modes. The largest margins
occur in \noscaf{}, at 29.60 and 14.43 percentage points for Hit and
Comp., respectively (Figure~\ref{fig:flexedit_summary}(a)). Under
matched reranking, \method{} has lower Copy and Wrong rates, while
Gemini has higher validity and lower Hack rates
(Figure~\ref{fig:flexedit_summary}(b)).

On the full \noscaf{} test set, \method{} top-1 outperforms
ChatDrug-Turbo, MolSTM-S, and CReM on both success metrics under
their respective settings. Its \mbox{top-1} Comp.\ also exceeds
scaffold-adapted ChatDrug-Turbo by 22.10 and 6.20 percentage points
in \hard{} and \flex{}, respectively. At rerank@4 in
\flex{}, \method{} achieves 89.97 Comp.\ versus 49.37 for CReM,
which has higher Murcko retention. Per-task results appear in
Supplementary Sections~7.1--7.8.

On 40 tasks under our timing setup, \method{} averaged 2.68 and
3.04 seconds per task at top-1 and rerank@4, respectively, compared
with 6.53--238.09 seconds for the four timed specialized baselines under their respective inference protocols 
(Figure~\ref{fig:flexedit_summary}(f) and
Supplementary Section~7.18).

\subsection{External No-Scaffold Benchmark Comparison}

Because this benchmark imposes no scaffold constraint, we evaluate
\method{} in \noscaf{} on single-objective tasks 101--108 and
multi-objective tasks 201--206. We compare against paper-reported
baselines and reproduced MolLM and LDMol results on their supported
single-objective subset. Table~\ref{tab:external_strict_no_scaffold}
reports nonzero-threshold results; loose-threshold results appear in
Supplementary Sections~7.9--7.11. \method{} rerank@4 achieves the
highest strict Hit on every task, improving the strongest baseline
average from 75.90 to 92.94 on single-objective tasks and from 52.73
to 95.58 on multi-objective tasks. Top-1 averages of 87.69 and 85.83 show gains before reranking.

\section{Ablations and Generalization}

Full diagnostics and per-mode results appear in
Supplementary Sections~7.12--7.17.

\subsection{Mode Conditioning and Source Anti-Hack Control}

Table~\ref{tab:mode_reward_antihack_ablation} reports four top-1
ablations with separately trained checkpoints, all evaluated
using the same full prompts. Removing the mode instruction
during SFT and GRPO while retaining scaffold inputs and
mode-aware rewards raises aggregate Hit/Comp.
However, the Hard--Flexible gap in attachment-aware scaffold
retention drops from 45.83 to 0.43 percentage points, while
\flex{} Murcko retention rises from 28.57 to 80.60
(Figure~\ref{fig:flexedit_summary}(c)).
Mode instructions thus help the model learn distinct scaffold
retention patterns across constraint modes. Removing both the mode instruction and scaffold
input lowers Hit/Comp.\ to 72.59/67.01.

With mode and scaffold inputs removed during training, we
replace the mode-aware GRPO reward with the \noscaf{} reward,
which omits the hard-scaffold gate and flexible bonus. Hit/Comp.\ decrease from
72.59/67.01 to 71.83/56.89. Separately, removing source-relatedness and
large-edit penalties and their reward caps from the full model raises
Hack from 4.47 to 22.27 and lowers Comp.\ from 75.99 to 58.66
(Figure~\ref{fig:flexedit_summary}(e)).

Figure~\ref{fig:flexedit_summary}(d) uses 5,600 matched
source--objective triplets from the external benchmark. The three displayed \hard{} outcomes are complete success,
failure of the prompt-level objective check alone, and
failure of the attachment-aware scaffold check alone. Within each stratum, Murcko retention is
computed among each mode's Comp.-successful outputs. \flex{} retention
is 36.92, 14.83, and 18.57, respectively, exceeding \noscaf{} throughout
and supporting a soft scaffold preference.

\begin{table}[!htbp]
\centering
\footnotesize
\setlength{\tabcolsep}{2.8pt}
\renewcommand{\arraystretch}{0.98}
\begin{tabular*}{\columnwidth}{@{\extracolsep{\fill}}L{3.1cm}C{1.0cm}*{3}{C{1.2cm}}@{}}
\toprule
Model & Hit $\uparrow$ & Comp. $\uparrow$ & H--F Gap & Hack $\downarrow$ \\
\midrule
Mode-aware + anti-hack
& 77.37 & 75.99 & 45.83 & 4.47 \\
w/o mode instruction
& \best{79.54} & \best{77.24} & 0.43 & \best{4.04} \\
\quad + w/o scaffold input
& 72.59 & 67.01 & $-1.33$ & 7.56 \\
\qquad + w/o mode reward
& 71.83 & 56.89 & $-3.57$ & 6.93 \\
w/o source anti-hack
& 76.61 & 58.66 & 40.57 & 22.27 \\
\bottomrule
\end{tabular*}
\caption{Ablations under the three-mode FLEX-EditBench
evaluation (\(N=9{,}000\)). H--F Gap is the Hard minus
Flexible difference in attachment-aware scaffold retention,
in percentage points. Indented rows denote cumulative removals.}
\label{tab:mode_reward_antihack_ablation}
\end{table}

\subsection{Training Stages and Reward Reranking}

Table~\ref{tab:training_rerank_ablation} decomposes the effects of
molecular warmup, GRPO, and reranking. SFT without warmup yields
9.31/7.09 Hit/Comp.\ and 53.70 Copy. Warmup raises Hit/Comp.\ to
42.94/46.60 and lowers Copy to 15.34; GRPO further improves
Hit/Comp.\ to 77.37/75.99 and reduces Copy to 0.37.
Rerank@16 yields 95.13/91.58/99.66 Hit/Comp./Valid.

\begin{table}[t]
\centering
\footnotesize
\setlength{\tabcolsep}{2.4pt}
\renewcommand{\arraystretch}{0.98}
\begin{tabular*}{\columnwidth}{@{\extracolsep{\fill}}L{2.2cm}*{4}{C{1.2cm}}@{}}
\toprule
\textbf{Method} &
\textbf{Hit $\uparrow$} &
\textbf{Comp. $\uparrow$} &
\textbf{Valid $\uparrow$} &
\textbf{Copy $\downarrow$} \\
\midrule
SFT w/o warmup
& 9.31 & 7.09 & 91.11 & 53.70 \\
SFT
& 42.94 & 46.60 & 92.48 & 15.34 \\
SFT+GRPO
& 77.37 & 75.99 & 92.60 & 0.37 \\
SFT+GRPO+r@4
& 89.31 & 85.29 & 98.12 & \best{0.00} \\
SFT+GRPO+r@8
& 93.28 & 89.30 & 99.31 & \best{0.00} \\
SFT+GRPO+r@16
& \best{95.13} & \best{91.58} & \best{99.66} & \best{0.00} \\
\bottomrule
\end{tabular*}
\caption{Training-stage and reranking ablations on FLEX-EditBench,
aggregated across the three modes ($N=9{,}000$).}
\label{tab:training_rerank_ablation}
\end{table}

\begin{table}[!htbp]
\centering
\footnotesize
\setlength{\tabcolsep}{2.0pt}
\renewcommand{\arraystretch}{0.94}
\begin{tabular*}{\columnwidth}{@{\extracolsep{\fill}}L{1.3cm}L{2.15cm}*{1}{C{0.80cm}}*{1}{C{1.15cm}}*{1}{C{0.80cm}}*{1}{C{1.05cm}}@{}}
\toprule
\textbf{Split} &
\textbf{Method} &
\textbf{Hit $\uparrow$} &
\textbf{Comp. $\uparrow$} &
\textbf{Val. $\uparrow$} &
\textbf{Hack $\downarrow$} \\
\midrule
\multirow{4}{*}{\shortstack[c]{Unseen\\scaf.}}
& MolSTM-S
& 21.58 & 20.67 & \best{98.75} & 18.17 \\
& ChatDrug & 44.83 & 31.33 & 72.08 & 30.83 \\
& \method{} top-1
& 76.25 & 75.83 & 88.33 & \best{4.00} \\
& \method{} r@4
& \best{92.08} & \best{88.75} & 98.33 & 5.92 \\
\midrule
\multirow{4}{*}{\shortstack[c]{Seen scaf.\\unseen src.}}
& MolSTM-S
& 23.00 & 25.83 & \best{99.17} & 14.17 \\
& ChatDrug
& 47.75 & 32.33 & 76.67 & 31.42 \\
& \method{} top-1
& 77.83 & 77.17 & 90.83 & \best{4.75} \\
& \method{} r@4
& \best{92.00} & \best{88.50} & 98.00 & 5.25 \\
\midrule
\multirow{4}{*}{\shortstack[c]{Tri-obj.}}
& MolSTM-S
& 1.54 & 4.83 & \best{100.00} & \best{1.12} \\
& ChatDrug
& 22.92 & 26.71 & 69.17 & 32.08 \\
& \method{} top-1
& 53.83 & 58.71 & 96.21 & 2.71 \\
& \method{} r@4
& \best{67.96} & \best{70.42} & 99.17 & 2.21 \\
\bottomrule
\end{tabular*}
\caption{No-scaffold OOD (\(N=1{,}200\) per attachment-aware
scaffold split and \(2{,}400\) for three objectives).}
\label{tab:ood_summary}
\end{table}

\subsection{OOD Generalization}

Across all three \noscaf{} OOD splits, \method{} outperforms
both baselines on Hit and Comp.\ at top-1 (Table~\ref{tab:ood_summary}).
On the unseen-scaffold and seen-scaffold/unseen-source splits,
each with 1,200 requests, rerank@4 further improves Hit/Comp.\
to 92.08/88.75 and 92.00/88.50, respectively.
Although trained on at most two objectives per editing request
during SFT and GRPO, \method{} achieves 53.83/58.71 at top-1
and 67.96/70.42 at rerank@4 on 2,400 unseen three-objective
requests, compared with 22.92/26.71 for ChatDrug and
1.54/4.83 for MolSTM-S.

\section{Conclusion}

We introduced FLEX-Edit, a unified framework for molecular
editing under hard, flexible, and no-scaffold constraints.
FLEX-Edit combines molecular warmup, supervised edit tuning,
mode-aware GRPO, and optional reranking to
improve property attainment while controlling scaffold retention,
copying, wrong-direction edits, and shortcut solutions. It improves strict Hit across FLEX-EditBench and external benchmarks;
on FLEX-EditBench, it also improves prompt-level complete-edit success.
It generalizes to unseen attachment-aware scaffolds, sources, and tri-objective prompts
and shows low end-to-end latency in our setup. Top-1 results establish gains before reranking. 
Ablations show that explicit
mode conditioning enables differentiated structural behavior,
while source-relatedness and large-edit safeguards suppress shortcut edits. These results suggest that constraint-adaptive molecular editing
should be optimized and evaluated using property attainment,
validity, source relatedness, and mode-dependent scaffold behavior. Our evaluation is limited to descriptor-based objectives;
future work will extend FLEX-Edit to experimentally measured
activity, synthesis-aware objectives, and broader ADMET endpoints.

\section*{Acknowledgments}
This work was jointly supported by the National Science
and Technology Major Project of China (Grant No. 2026ZD0124905)
and the Shanghai Key Technology Research and Development
Program ``Scientific Instrument Breakthrough''
(Grant No. 26264000411).
We thank the SJTU AI for Science platform for computing support.


\bibliography{aaai2027}

\end{document}


\maketitle

\section{Overview}

This supplementary material provides additional details for \method{} beyond the
main paper. It is organized as follows. Section~\ref{app:data_construction}
describes the construction of the molecular warmup corpus, supervised
edit-tuning data, prompt-only GRPO data, and held-out evaluation sets.
Section~\ref{app:prompt_templates} gives the exact prompt templates used for the
three constraint modes. Section~\ref{app:detailed_method} details the training
and inference pipeline, including molecular warmup, response-only SFT,
mode-aware online GRPO, reward-based reranking, and implementation settings.
Section~\ref{app:metric_definitions} defines the success and diagnostic metrics
used throughout the experiments. Finally, the Additional Results section reports
extended FLEX-EditBench results, per-task analyses, external no-scaffold
benchmark comparisons, module ablations, OOD generalization, tri-objective
evaluation, and triplet-mode behavior.

The supplementary material is
intended to support reproducibility and provide detailed experimental evidence;
the main paper remains self-contained.

\section{Data Construction}
\label{app:data_construction}

\begin{figure}[t]
    \centering
    \includegraphics[width=\textwidth]{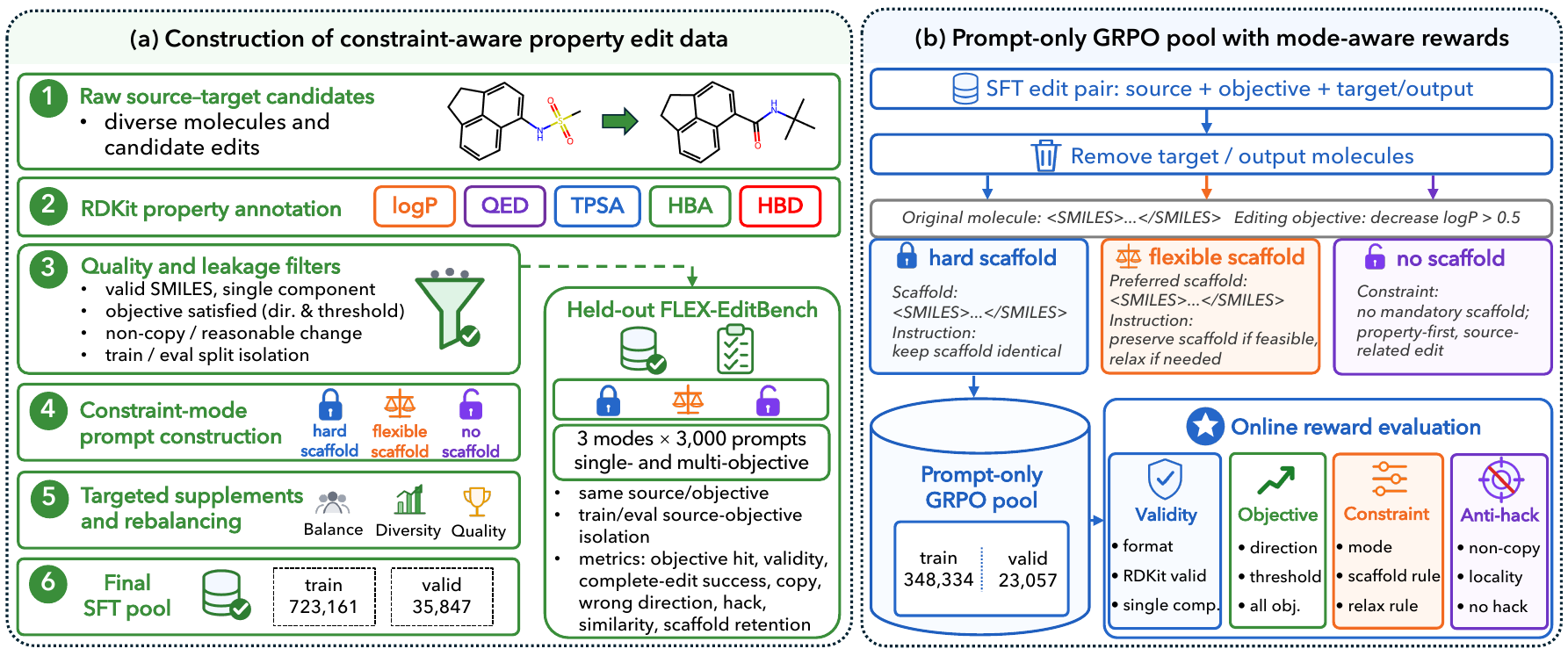}
    \caption{
    Overview of data construction for \method{}.
    Panel (a) shows the construction of constraint-aware property edit data:
    raw source--target candidates are annotated with RDKit-computed properties,
    filtered for quality and leakage, converted into mode-specific prompts, and
    split into SFT and held-out FLEX-EditBench data.
    Panel (b) shows the prompt-only GRPO construction: target molecules are
    removed from SFT-style edit pairs, prompts are instantiated under the three
    constraint modes, and online generations are scored with mode-aware rewards
    covering validity, objective satisfaction, constraint behavior, and
    anti-hack diagnostics.
    }
    \label{fig:app_data_construction_overview}
\end{figure}

\noindent\textbf{Data availability.}
The code, final 8B checkpoint, and FLEX-EditBench evaluation requests are
available through \url{https://github.com/Khadaz/FlexEdit}.
Sections~2.1--2.7 describe their construction and composition
(Figure~\ref{fig:app_data_construction_overview} and
Tables~\ref{tab:app_registry_counts}--\ref{tab:app_objective_distribution}).

\noindent\textbf{Why additional curation is needed.}
Public source--target pairs describe observed edits. Knowing that an edit
retained the Murcko scaffold leaves open whether preservation was required,
preferred, or incidental. For example, an edit that meets a property
threshold but moves an attachment site can qualify under \flex{} and fail
under \hard{}. We therefore annotate requests with the mode, thresholds,
and applicable scaffold and attachment constraints. These annotations
guide SFT target selection and GRPO scoring.
Raw molecular corpora also lack explicit supervision for SMILES
normalization, scaffold extraction, and descriptor prediction.
Public molecular editing benchmarks generally lack the request-specific
thresholds and attachment constraints required for our mode-aware GRPO
training.

\subsection{Raw Data Sources}

The raw data consist of four types of sources. First, we use a large ZINC15
SMILES corpus for autoregressive molecular language modeling and structure-aware
warmup tasks~\citep{zinc15}. Second, we use chemistry text and metadata from
public chemistry and biomedical resources, including ChEMBL, ChEBI, Wikidata,
the Open Reaction Database, USPTO reaction data, and PubMed-derived
records~\citep{chembl,chebi,wikidata,ord,uspto,pubmed}. Auxiliary ontology and
reference sources include the IUPAC Gold Book, CHMO, RXNO, and
Wikipedia~\citep{iupac_goldbook,chmo,rxno,wikipedia}. Third, we construct
source--target molecular edit pairs from a PubChem-derived editing corpus and
ZINC250K molecules~\citep{pubchem,zinc15,gomez_bombarelli}. Fourth, we use
source-objective records without target answers to construct prompt-only GRPO
training data.

All molecular records are standardized before use. Source molecules, target
molecules, and scaffold templates are parsed and canonicalized with
RDKit~\citep{rdkit} where possible. We compute the physicochemical properties
used by the editing tasks, including logP, QED, TPSA, HBA, and HBD, using
standard descriptor definitions~\citep{wildman_crippen,qed,tpsa,lipinski}.
We also derive scaffold metadata and source-relatedness diagnostics, including
Bemis--Murcko scaffold information and Morgan-fingerprint/Tanimoto similarity,
for filtering, reward computation, and evaluation~\citep{bemis_murcko,ecfp}.

\subsection{Registry Construction and Split Assignment}

After standardization, all source--target and source-objective records are
merged into a unified registry. The registry stores canonicalized source
molecules, target molecules when available, scaffold templates, property
annotations, objective definitions, and provenance metadata. Splits are assigned
after registry construction using a deterministic group-based procedure rather
than inherited directly from the raw sources. This reduces leakage across
training, validation, and held-out evaluation data. The resulting registry
statistics are summarized in Table~\ref{tab:app_registry_counts}.

\begin{table}[t]
\centering
\small
\setlength{\tabcolsep}{6pt}
\begin{tabular}{lr}
\toprule
\textbf{Registry item} & \textbf{Count} \\
\midrule
Edit cases & 1,940,849 \\
Molecule occurrences & 3,960,496 \\
Scaffold occurrences & 1,940,849 \\
Unique molecules & 430,945 \\
Unique scaffolds & 247,496 \\
\midrule
Train split & 1,748,393 \\
Validation split & 95,690 \\
Test split & 96,766 \\
\bottomrule
\end{tabular}
\caption{
Unified registry statistics after molecule/scaffold standardization and
group-based split assignment.
}
\label{tab:app_registry_counts}
\end{table}

\subsection{Quality Filtering}

We apply quality filters before constructing SFT and GRPO datasets. For positive
supervised edit records, both source and target molecules must be RDKit-valid
and single-component. The target molecule must satisfy the requested property
objective under the specified direction and threshold. For \hard{} prompts, the
target must also preserve the required attachment-aware scaffold. We remove
invalid molecules, multi-component targets, scaffold mismatches, rejected
candidates, and unusable records from supervised positives.

For GRPO prompts, the filtering criterion is different because no target answer
is used. A prompt must contain a valid source molecule, usable property metadata,
and valid scaffold metadata when scaffold information is required. The target
molecule is not provided to the model; candidates are sampled online during GRPO
training and scored by the reward function. Table~\ref{tab:app_quality_filtering}
summarizes the resulting quality groups and downstream masks used for SFT and
GRPO data construction.

\begin{table}[t]
\centering
\small
\setlength{\tabcolsep}{5pt}
\begin{tabular}{lr}
\toprule
\textbf{Quality group or downstream mask} & \textbf{Count} \\
\midrule
Core clean records & 1,034,162 \\
Extended clean records & 269,764 \\
Complex scaffold records & 154,655 \\
Rejected candidates & 78,805 \\
Invalid or unusable records & 403,463 \\
\midrule
Core direct-edit positives & 828,570 \\
Extended direct-edit positives & 1,062,355 \\
Core GRPO prompt candidates & 241,571 \\
Filtered GRPO prompts with limited dummy atoms & 205,592 \\
\bottomrule
\end{tabular}
\caption{
Quality filtering results used for downstream SFT and GRPO data construction.
}
\label{tab:app_quality_filtering}
\end{table}

\subsection{Molecular Warmup Corpus}

Before supervised edit tuning, we construct a molecular warmup corpus that does
not use edit pairs or constraint modes. The autoregressive molecular language
modeling component is built from ZINC15 SMILES. The goal of this
stage is to adapt the tokenizer-extended language model to molecular syntax,
canonicalization, scaffold awareness, descriptor prediction, and chemistry text
modeling before it is exposed to source-conditioned editing examples.

The warmup mixture contains five components. SMILES language modeling trains the
model on raw molecular strings. Randomized-to-canonical SMILES normalization
teaches the model to map randomized molecular strings to canonical
representations. Scaffold extraction encourages source-structure understanding.
Descriptor prediction introduces property awareness through RDKit-computed
molecular descriptors. Chemistry text language modeling exposes the model to
chemical names, assays, indications, mechanisms, reactions, and biomedical
metadata. The resulting mixture is summarized in
Table~\ref{tab:app_warmup_mix}.

The SMILES language-modeling component is streamed from a manifest-estimated
corpus with 84,875,211 training rows, and held-out validation and test splits of
200,000 rows each. For the derived structural warmup tasks, the construction
observed 4,421,385 training molecules, 20,765 validation molecules, and 20,777
test molecules after RDKit parsing and standardization. These held-out splits
were constructed for split-safe data organization and offline sanity checks.
The molecular warmup checkpoint used in this work was trained from the training
manifest only, without online validation during training. SMILES examples are
packed with molecule-boundary protection so that molecular strings are not
truncated across token boundaries.

\begin{table*}[t]
\centering
\small
\setlength{\tabcolsep}{5pt}
\begin{tabular}{lcccc}
\toprule
\textbf{Warmup component} &
\textbf{Train records} &
\textbf{Validation records} &
\textbf{Test records} &
\textbf{Sampling weight} \\
\midrule
SMILES language modeling
& streamed corpus & streamed corpus & streamed corpus & 0.50 \\
Randomized-to-canonical SMILES
& 1,000,000 & 20,000 & 20,000 & 0.15 \\
Scaffold extraction
& 1,000,000 & 20,000 & 20,000 & 0.15 \\
Descriptor prediction
& 500,000 & 20,000 & 20,000 & 0.10 \\
Chemistry text language modeling
& streamed corpus & streamed corpus & streamed corpus & 0.10 \\
\bottomrule
\end{tabular}
\caption{
Composition of the molecular warmup corpus. Validation and test records denote
constructed held-out splits for data auditing and offline sanity evaluation; the
reported warmup checkpoint was trained from the training manifest only.
}
\label{tab:app_warmup_mix}
\end{table*}

\subsection{Supervised Edit-Tuning Data}

The supervised edit-tuning dataset is constructed from clean source--target
edit pairs derived from a PubChem-derived editing corpus and ZINC250K
molecules~\citep{pubchem,zinc15,gomez_bombarelli}. Each example contains a
natural-language editing prompt and exactly one target molecule wrapped in
\texttt{<SMILES></SMILES>} tags. The prompt
specifies the source molecule, source property values, editing objectives,
thresholds, and one of three constraint modes: \hard{}, \flex{}, or \noscaf{}.
The response contains only the target molecule, so supervised tuning is applied
to the edited-molecule output rather than to the prompt text.

The three constraint modes are defined as follows. In \hard{} mode, the model
must preserve the provided attachment-aware scaffold. In \flex{} mode, scaffold
preservation is preferred but may be relaxed when necessary to satisfy the
property objective. In \noscaf{} mode, no mandatory scaffold is provided, and the
task becomes source-conditioned property-first editing.
The resulting supervised dataset contains 723,161 training examples and 35,847
validation examples.

\subsection{Prompt-Only GRPO Data}

For online reward optimization, we construct a prompt-only GRPO dataset using
the same source-conditioned editing format as SFT but without target answers. Each
GRPO example contains the source molecule, current property values, editing
objectives, threshold information, and the mode-specific scaffold instruction.
No target molecule is provided. During training, the model
samples candidate molecules online, and each candidate is scored by a
mode-aware molecular reward.

The resulting GRPO prompt pool contains 348,334 training prompts and 23,057
validation prompts. It covers both single-objective and multi-objective editing
and all three constraint modes.

\subsection{Training Data Distributions}

Table~\ref{tab:app_objective_difficulty} reports the threshold distribution of
the SFT and GRPO data, separating strict-threshold objectives from directional
zero-threshold objectives.
Table~\ref{tab:app_training_data_distribution} summarizes the mode and
objective-type distributions of the SFT and GRPO training data.
Table~\ref{tab:app_objective_distribution} further reports the complete
objective distribution of the SFT and GRPO data.

\begin{table}[t]
\centering
\small
\setlength{\tabcolsep}{5pt}
\begin{tabular}{lccc}
\toprule
\textbf{Split} &
\textbf{Strict-threshold} &
\textbf{Directional} &
\textbf{Total} \\
\midrule
SFT train & 341,908 & 381,253 & 723,161 \\
SFT valid & 17,994 & 17,853 & 35,847 \\
GRPO train & 195,304 & 153,030 & 348,334 \\
GRPO valid & 12,489 & 10,568 & 23,057 \\
\bottomrule
\end{tabular}
\caption{
Threshold distribution of SFT and GRPO data.
Strict-threshold objectives use nonzero property-improvement thresholds,
whereas directional objectives use zero-threshold improvement.
}
\label{tab:app_objective_difficulty}
\end{table}

\begin{table*}[t]
\centering
\small
\setlength{\tabcolsep}{3.5pt}
\renewcommand{\arraystretch}{0.98}
\begin{tabular*}{\textwidth}{@{\extracolsep{\fill}}lrrrrrr@{}}
\toprule
\textbf{Split} &
\textbf{N} &
\textbf{\hard{}} &
\textbf{\flex{}} &
\textbf{\noscaf{}} &
\textbf{Single-obj.} &
\textbf{Multi-obj.} \\
\midrule
SFT train
& 723,161
& 425,093 (58.78\%)
& 188,150 (26.02\%)
& 109,918 (15.20\%)
& 500,958 (69.27\%)
& 222,203 (30.73\%) \\
SFT valid
& 35,847
& 12,951 (36.13\%)
& 13,465 (37.56\%)
& 9,431 (26.31\%)
& 23,679 (66.06\%)
& 12,168 (33.94\%) \\
GRPO train
& 348,334
& 182,714 (52.45\%)
& 98,792 (28.36\%)
& 66,828 (19.19\%)
& 212,966 (61.14\%)
& 135,368 (38.86\%) \\
GRPO valid
& 23,057
& 9,138 (39.63\%)
& 8,150 (35.35\%)
& 5,769 (25.02\%)
& 13,609 (59.02\%)
& 9,448 (40.98\%) \\
\bottomrule
\end{tabular*}
\caption{
Overall distribution of the SFT and GRPO data.
Each cell reports the number of examples, with the within-split percentage in
parentheses.
}
\label{tab:app_training_data_distribution}
\end{table*}

\begin{table*}[t]
\centering
\small
\setlength{\tabcolsep}{5pt}
\renewcommand{\arraystretch}{0.96}
\begin{tabular*}{\textwidth}{@{\extracolsep{\fill}}L{7.2cm}cccc@{}}
\toprule
\textbf{Objective} &
\textbf{SFT train} &
\textbf{SFT valid} &
\textbf{GRPO train} &
\textbf{GRPO valid} \\
\midrule
\multicolumn{5}{l}{\textit{Single-objective edits}} \\
\midrule
QED increase, \(\tau=0.1\)
& 52,152 & 3,125 & 28,076 & 1,585 \\
QED decrease, \(\tau=0\)
& 42,309 & 1,816 & 12,311 & 803 \\
logP increase, \(\tau=0\)
& 41,991 & 1,517 & 9,896 & 604 \\
TPSA decrease, \(\tau=10\)
& 41,748 & 2,892 & 26,554 & 1,766 \\
logP decrease, \(\tau=0\)
& 36,245 & 1,270 & 10,033 & 587 \\
logP increase, \(\tau=0.5\)
& 34,996 & 1,286 & 9,938 & 577 \\
TPSA increase, \(\tau=0\)
& 33,314 & 1,183 & 9,939 & 588 \\
HBA increase, \(\tau=0\)
& 33,129 & 1,466 & 13,064 & 935 \\
HBD increase, \(\tau=0\)
& 32,620 & 1,448 & 13,112 & 893 \\
logP decrease, \(\tau=0.5\)
& 29,241 & 1,070 & 9,938 & 561 \\
QED decrease, \(\tau=0.1\)
& 28,570 & 1,356 & 12,286 & 832 \\
TPSA increase, \(\tau=10\)
& 28,487 & 1,027 & 9,930 & 593 \\
QED increase, \(\tau=0\)
& 20,379 & 1,662 & 13,105 & 1,132 \\
TPSA decrease, \(\tau=0\)
& 17,274 & 1,174 & 9,365 & 705 \\
HBA increase, \(\tau=1\)
& 15,662 & 748 & 9,913 & 576 \\
HBD increase, \(\tau=1\)
& 12,841 & 639 & 15,506 & 872 \\
\midrule
\multicolumn{5}{l}{\textit{Multi-objective edits}} \\
\midrule
logP decrease, \(\tau=0.5\); TPSA decrease, \(\tau=10\)
& 41,722 & 2,991 & 18,938 & 1,867 \\
logP decrease, \(\tau=0\); TPSA increase, \(\tau=0\)
& 24,895 & 878 & 9,551 & 571 \\
logP decrease, \(\tau=0\); HBD increase, \(\tau=0\)
& 22,534 & 846 & 9,489 & 574 \\
logP increase, \(\tau=0\); HBA increase, \(\tau=0\)
& 21,463 & 1,181 & 12,569 & 885 \\
logP decrease, \(\tau=0\); HBA increase, \(\tau=0\)
& 20,334 & 811 & 9,471 & 559 \\
logP decrease, \(\tau=0.5\); TPSA increase, \(\tau=10\)
& 19,003 & 753 & 9,508 & 563 \\
logP increase, \(\tau=0\); HBD increase, \(\tau=0\)
& 18,222 & 1,162 & 12,063 & 899 \\
logP decrease, \(\tau=0\); TPSA decrease, \(\tau=0\)
& 16,544 & 1,439 & 9,062 & 833 \\
logP decrease, \(\tau=0.5\); HBA increase, \(\tau=1\)
& 10,830 & 539 & 9,568 & 540 \\
logP decrease, \(\tau=0.5\); HBD increase, \(\tau=1\)
& 10,810 & 562 & 11,574 & 713 \\
logP increase, \(\tau=0.5\); HBA increase, \(\tau=1\)
& 8,906 & 537 & 10,856 & 696 \\
logP increase, \(\tau=0.5\); HBD increase, \(\tau=1\)
& 6,940 & 469 & 12,719 & 748 \\
\midrule
\textbf{Total}
& \textbf{723,161} & \textbf{35,847} & \textbf{348,334} & \textbf{23,057} \\
\bottomrule
\end{tabular*}
\caption{
Complete objective distribution of the supervised edit-tuning and prompt-only
GRPO data.
Here \(\tau\) denotes the required signed property-improvement threshold.
Equivalent multi-objective signatures that differ only in objective order are
canonicalized and merged.
}
\label{tab:app_objective_distribution}
\end{table*}

\FloatBarrier

\subsection{Held-Out Benchmark Construction}

All benchmark examples are held out from both supervised edit tuning and GRPO
training. Evaluation examples are not used as supervised targets and are not
included as GRPO prompts.

FLEX-EditBench is constructed by rewriting each held-out source-objective case
into three matched constraint-mode prompts: \hard{}, \flex{}, and \noscaf{}.
This matched construction allows us to compare the same source molecule and
objective under different structural regimes. The test split contains 3,000
prompts per mode, including 1,800 single-objective and 1,200 multi-objective
prompts per mode. Table~\ref{tab:app_editbench_task_distribution} reports the
task-level distribution.

\begin{table}[t]
\centering
\small
\setlength{\tabcolsep}{4pt}
\renewcommand{\arraystretch}{0.98}
\begin{tabular}{L{5.4cm}ccccc}
\toprule
\textbf{Objective} &
\textbf{Type} &
\textbf{\hard{}} &
\textbf{\flex{}} &
\textbf{\noscaf{}} &
\textbf{Total} \\
\midrule
logP decrease & single & 225 & 225 & 225 & 675 \\
logP increase & single & 225 & 225 & 225 & 675 \\
QED increase & single & 226 & 226 & 226 & 678 \\
QED decrease & single & 224 & 224 & 224 & 672 \\
TPSA decrease & single & 226 & 226 & 226 & 678 \\
TPSA increase & single & 225 & 225 & 225 & 675 \\
HBA increase & single & 225 & 225 & 225 & 675 \\
HBD increase & single & 224 & 224 & 224 & 672 \\
\midrule
\textbf{Single total}
& --
& \textbf{1,800}
& \textbf{1,800}
& \textbf{1,800}
& \textbf{5,400} \\
\midrule
logP decrease + HBA increase & multi & 200 & 200 & 200 & 600 \\
logP increase + HBA increase & multi & 199 & 199 & 199 & 597 \\
logP decrease + HBD increase & multi & 200 & 200 & 200 & 600 \\
logP increase + HBD increase & multi & 199 & 199 & 199 & 597 \\
logP decrease + TPSA decrease & multi & 201 & 201 & 201 & 603 \\
logP decrease + TPSA increase & multi & 201 & 201 & 201 & 603 \\
\midrule
\textbf{Multi total}
& --
& \textbf{1,200}
& \textbf{1,200}
& \textbf{1,200}
& \textbf{3,600} \\
\midrule
\textbf{Total}
& --
& \textbf{3,000}
& \textbf{3,000}
& \textbf{3,000}
& \textbf{9,000} \\
\bottomrule
\end{tabular}
\caption{
Task-level distribution of FLEX-EditBench test examples.
Each objective is instantiated under the three constraint modes.
}
\label{tab:app_editbench_task_distribution}
\end{table}

\subsection{Train-Clean OOD Evaluation Set}

We construct a final-train-clean OOD evaluation set to test generalization beyond
the molecules and scaffolds used in the SFT and GRPO training data. The OOD set
contains two slices. In the unseen-scaffold slice, both source molecules and
scaffolds are unseen relative to the training entries. In the
seen-scaffold-unseen-source slice, source molecules are unseen while scaffolds
have appeared in training. Source and scaffold overlap checks are applied before
evaluation construction. Each slice contains 1,200 prompts per mode, and the
combined OOD set contains 2,400 prompts per mode, as summarized in
Table~\ref{tab:app_ood_final_train_clean_distribution}.

\begin{table}[t]
\centering
\small
\setlength{\tabcolsep}{5pt}
\renewcommand{\arraystretch}{0.98}
\begin{tabular}{lcccc}
\toprule
\textbf{Panel A: OOD slice} &
\textbf{\hard{}} &
\textbf{\flex{}} &
\textbf{\noscaf{}} &
\textbf{Total} \\
\midrule
Unseen scaffold & 1,200 & 1,200 & 1,200 & 3,600 \\
Seen scaffold, unseen source & 1,200 & 1,200 & 1,200 & 3,600 \\
\midrule
\textbf{Combined OOD} & \textbf{2,400} & \textbf{2,400} & \textbf{2,400} & \textbf{7,200} \\
\bottomrule
\end{tabular}

\vspace{0.6em}

\begin{tabular}{lccc}
\toprule
\textbf{Panel B: Objective type} &
\textbf{Per mode} &
\textbf{Three modes total} &
\textbf{Share per mode} \\
\midrule
Single-objective & 1,383 & 4,149 & 57.62\% \\
Multi-objective & 1,017 & 3,051 & 42.38\% \\
\midrule
\textbf{Total} & \textbf{2,400} & \textbf{7,200} & \textbf{100.00\%} \\
\bottomrule
\end{tabular}
\caption{
Train-clean OOD evaluation distribution.
The OOD construction removes source overlap and enforces the intended scaffold
split relative to the SFT and GRPO training entries.
}
\label{tab:app_ood_final_train_clean_distribution}
\end{table}

\subsection{Triplet-Mode Evaluation Set}

The triplet-mode evaluation is constructed to test whether the same
source-objective pair induces different behavior under different structural
constraint modes. Each source-objective pair is instantiated as a complete
triplet of \hard{}, \flex{}, and \noscaf{} prompts. The final set contains
5,600 complete triplet groups, corresponding to 16,800 prompts in total, with
no missing triplets. The task set covers single-objective and multi-objective
tasks; each task contributes 1,200 prompts across the three modes, or 400
prompts per mode. The triplet-mode evaluation distribution is summarized in
Table~\ref{tab:app_triplet_eval_distribution}.

\begin{table}[t]
\centering
\small
\setlength{\tabcolsep}{5pt}
\renewcommand{\arraystretch}{0.98}
\begin{tabular}{lcc}
\toprule
\textbf{Panel A: Mode distribution} & \textbf{Rows} & \textbf{Triplet groups} \\
\midrule
\hard{} & 5,600 & 5,600 \\
\flex{} & 5,600 & 5,600 \\
\noscaf{} & 5,600 & 5,600 \\
\midrule
\textbf{Total} & \textbf{16,800} & \textbf{5,600} \\
\midrule
Missing triplets & 0 & -- \\
\bottomrule
\end{tabular}

\vspace{0.6em}

\begin{tabular}{lccc}
\toprule
\textbf{Panel B: Task distribution} &
\textbf{Tasks} &
\textbf{Rows per task} &
\textbf{Total rows} \\
\midrule
Single-objective tasks 101--108 & 8 & 1,200 & 9,600 \\
Multi-objective tasks 201--206 & 6 & 1,200 & 7,200 \\
\midrule
\textbf{Total} & \textbf{14} & -- & \textbf{16,800} \\
\bottomrule
\end{tabular}
\caption{
External triplet-mode evaluation set.
Each source-objective case is instantiated under \hard{}, \flex{}, and
\noscaf{} modes; all 5,600 triplet groups are complete.
}
\label{tab:app_triplet_eval_distribution}
\end{table}

\subsection{Tri-Objective Generalization Evaluation Set}

We further construct direct tri-objective evaluation sets to test whether the
model can satisfy three simultaneous property objectives. These tasks are more
difficult than the single- and two-objective settings because all requested
objectives must be satisfied simultaneously. The direct tri-objective set
contains tasks 301--306, each corresponding to a three-property editing
objective. The full split contains 2,400 prompts, with 400 prompts per task, and
the half split contains 1,200 prompts, with 200 prompts per task. The resulting
tri-objective evaluation sets are summarized in
Table~\ref{tab:app_triobjective_eval_distribution}.

\begin{table}[t]
\centering
\small
\setlength{\tabcolsep}{4pt}
\renewcommand{\arraystretch}{0.98}
\begin{tabular*}{\textwidth}{@{\extracolsep{\fill}}C{1.4cm}C{1.6cm}L{10.5cm}@{}}
\toprule
\textbf{Task} &
\textbf{Rows} &
\textbf{Tri-objective instruction} \\
\midrule
301 & 400 & logP decrease + TPSA decrease + HBA increase \\
302 & 400 & logP decrease + TPSA decrease + HBD increase \\
303 & 400 & logP decrease + TPSA increase + HBA increase \\
304 & 400 & logP decrease + TPSA increase + HBD increase \\
305 & 400 & logP increase + HBA increase + HBD increase \\
306 & 400 & logP decrease + HBA increase + HBD increase \\
\midrule
\textbf{Total} & \textbf{2,400} & -- \\
\bottomrule
\end{tabular*}
\caption{
Tri-objective generalization evaluation set.
The set contains six unseen tri-objective tasks, with 400 prompts per task and
2,400 prompts in total.
}
\label{tab:app_triobjective_eval_distribution}
\end{table}

\section{Prompt Templates}
\label{app:prompt_templates}

This section describes the prompt format used for SFT, GRPO, and evaluation.
The constraint mode is not provided as an explicit field such as
\texttt{constraint\_mode = hard\_scaffold}. Instead, the mode is expressed
through the scaffold instruction in the natural-language prompt. During SFT, the
prompt text below is used as the user prompt, and the assistant response contains
only the target molecule wrapped in \texttt{<SMILES>...</SMILES>}. During GRPO
and evaluation, the target molecule is removed and the model must generate one
edited molecule in the same SMILES-tagged format.

\subsection{Objective Rendering}

Each editing objective is rendered as one bullet. Multi-objective prompts repeat
the same template once for each objective. For nonzero thresholds, the objective
line is:

\begingroup
\small
\begin{verbatim}
- {Increase/Decrease} the {PROPERTY} by at least {THRESHOLD:.3f}
  relative to the original value (current {PROPERTY} = {CURRENT_VALUE:.3f}).
\end{verbatim}
\endgroup

For zero-threshold directional objectives, the objective line is:

\begingroup
\small
\begin{verbatim}
- {Increase/Decrease} the {PROPERTY}
  (any improvement in this direction is acceptable)
  relative to the original value (current {PROPERTY} = {CURRENT_VALUE:.3f}).
\end{verbatim}
\endgroup

Here, \texttt{PROPERTY} is one of logP, QED, TPSA, HBA, or HBD. The
\texttt{CURRENT\_VALUE} field is computed from the source molecule and rendered
with three decimal places.

\subsection{Hard-Scaffold Prompt}

In \hard{} mode, the prompt provides an attachment-aware scaffold that must be
preserved. The scaffold instruction is expressed directly in the prompt:

\begingroup
\small
\begin{verbatim}
In this task, you should act as a molecular editor and edit the given molecule
under strict constraints.

Original molecule:
<SMILES>{SOURCE_SMILES}</SMILES>

Scaffold with attachment points that must be preserved:
<SMILES>{ATTACHMENT_SCAFFOLD_SMILES}</SMILES>

Editing objectives:
{OBJECTIVE_BULLETS}
- Keep the scaffold identical.
- Make chemically reasonable modifications.

Return exactly one edited molecule wrapped in <SMILES></SMILES>.
Do not output explanations, comments, or multiple candidates.
\end{verbatim}
\endgroup

\subsection{Flexible-Scaffold Prompt}

In \flex{} mode, the prompt provides a preferred scaffold. The model is
instructed to preserve it when feasible, but to relax it if necessary to satisfy
the property objective:

\begingroup
\small
\begin{verbatim}
In this task, you should act as a molecular editor and edit the given molecule
under property-first constraints.

Original molecule:
<SMILES>{SOURCE_SMILES}</SMILES>

Preferred core scaffold to preserve if feasible:
<SMILES>{SCAFFOLD_SMILES}</SMILES>

Editing objectives:
{OBJECTIVE_BULLETS}
- Prefer preserving the core scaffold when it is compatible with the objectives.
- If the objectives cannot be satisfied while preserving the scaffold, make the
  minimal scaffold change necessary.
- Avoid unnecessary extreme edits, salts, fragments, and invalid chemistry.

Return exactly one edited molecule wrapped in <SMILES></SMILES>.
Do not output explanations, comments, or multiple candidates.
\end{verbatim}
\endgroup

\subsection{No-Scaffold Prompt}

In \noscaf{} mode, no scaffold is provided or required. The prompt emphasizes
property satisfaction and chemically reasonable source-conditioned editing:

\begingroup
\small
\begin{verbatim}
In this task, you should act as a molecular editor and edit the given molecule
under property-first constraints.

Original molecule:
<SMILES>{SOURCE_SMILES}</SMILES>

Editing objectives:
{OBJECTIVE_BULLETS}
- No scaffold is mandatory; prioritize satisfying the property objectives while
  keeping the edit chemically reasonable.
- Avoid unnecessary extreme edits, salts, fragments, and invalid chemistry.

Return exactly one edited molecule wrapped in <SMILES></SMILES>.
Do not output explanations, comments, or multiple candidates.
\end{verbatim}
\endgroup

\subsection{Assistant Response Format}

For supervised edit tuning, the assistant response contains only the target
molecule and no additional text:

\begingroup
\small
\begin{verbatim}
<SMILES>{TARGET_SMILES}</SMILES>
\end{verbatim}
\endgroup

The same output format is required during GRPO and evaluation, except that the
target molecule is not provided to the model. The model must generate exactly
one candidate molecule wrapped in \texttt{<SMILES>...</SMILES>}.

\section{Detailed Method and Training Pipeline}
\label{app:detailed_method}

This section provides implementation-level details of the \method{} training and
inference pipeline. \method{} is implemented as a causal molecular language
model that takes a source molecule, one or more physicochemical editing
objectives, and a constraint-mode instruction as input, and generates exactly
one edited molecule wrapped in \texttt{<SMILES>...</SMILES>} tags. The complete
pipeline consists of molecular warmup, response-only supervised edit tuning,
prompt-only online GRPO, and optional reward-based reranking.

\subsection{Model, Tokenizer, and Output Format}

The physicochemical \method{} model is initialized from Qwen3-8B-Base
\citep{qwen3} and uses a molecule-aware tokenizer derived from a
MolBART/Chemformer-style molecular tokenizer~\citep{chemformer}. We extend the
base tokenizer with chemistry-specific scaffold and dummy-attachment tokens,
including wildcard and indexed attachment symbols such as
\texttt{<smi:*>}, \texttt{<smi:[*]>}, and \texttt{<smi:[*:1]>} through
\texttt{<smi:[*:12]>}. After incorporating the molecular vocabulary and 14 additional
attachment-specific tokens, the final tokenizer contains 151,939 tokens.

All training and evaluation prompts use a chat-style format with a fixed system
instruction:

\begin{quote}\small
You are a molecular editing assistant. Follow the user's molecular editing
constraints exactly and return only the requested molecule format.
\end{quote}

The model output is required to contain exactly one generated molecule:

\begin{quote}\small
\texttt{<SMILES>\char`\{candidate\char`\}</SMILES>}
\end{quote}

The parser extracts the first complete \texttt{<SMILES>...</SMILES>}
span and flags any additional spans. A missing or empty first span
is treated as a formatting failure.

\subsection{Pipeline Overview}

The full training and inference pipeline is:

\begin{center}
\small
\textit{molecular warmup}
\(\rightarrow\)
\textit{response-only SFT}
\(\rightarrow\)
\textit{prompt-only online GRPO}
\(\rightarrow\)
\textit{top-1 or reward-based reranking}.
\end{center}

The molecular warmup stage adapts the base language model to SMILES strings,
chemistry text, scaffold representations, and RDKit-computed descriptors. The
SFT stage teaches direct source-conditioned editing from curated source--target
pairs. The GRPO stage removes target molecules and optimizes generations with a
mode-aware molecular reward. At inference time, top-1 generation returns a
single decoded candidate, whereas rerank@\(K\) samples \(K\) candidates and selects one using the
deterministic lexicographic reward-and-diagnostic key defined in
Section~\ref{sec:app_reward_reranking}.

\subsection{Molecular Warmup}

Before supervised editing, we perform a molecular warmup stage to adapt the
tokenizer-extended backbone to molecular syntax and basic chemistry-aware
tasks. This stage does not use edit pairs or constraint modes. Its purpose is to improve SMILES generation stability,
robustness to equivalent SMILES forms, scaffold and local-structure
understanding, lightweight structure-property awareness, and chemistry-domain
language exposure.

The warmup mixture contains five components: SMILES causal language modeling,
randomized-to-canonical SMILES conversion, scaffold extraction, RDKit descriptor
prediction, and chemistry text causal language modeling. The two language
modeling components use standard next-token prediction, while the three derived
structure tasks use response-only supervision.

For causal language modeling tasks, the training objective is
\[
\mathcal{L}_{\mathrm{CLM}}(\theta)
=
-\sum_{t=1}^{T}
\log p_{\theta}(z_t \mid z_{<t}).
\]

For response-only auxiliary tasks, the input prompt \(q\) is visible to the
model, but only answer tokens \(a\) contribute to the loss:
\[
\mathcal{L}_{\mathrm{RO}}(\theta)
=
-\sum_{t\in\mathcal{A}}
\log p_{\theta}(a_t \mid q,a_{<t}),
\]
where \(\mathcal{A}\) denotes answer-token positions.

The randomized-to-canonical task maps a randomized SMILES representation to its
canonical form. The scaffold-extraction task maps a full molecule to a scaffold
representation, including attachment-aware scaffold tokens when available. The
descriptor-prediction task predicts RDKit-computed physicochemical descriptors
such as logP, QED, TPSA, HBA, and HBD. Chemistry text language modeling exposes
the model to chemical names, assays, mechanisms, reactions, indications, and
biomedical metadata. SMILES examples are packed with molecule-boundary
protection to avoid truncating molecules across token boundaries.

Table~\ref{tab:app_warmup_optimization_settings} summarizes the
optimization configuration used for molecular warmup. The component sampling weights are reported in
Table~\ref{tab:app_warmup_mix}.

\begin{table*}[t]
\centering
\small
\setlength{\tabcolsep}{5pt}
\renewcommand{\arraystretch}{1.03}
\begin{tabular*}{\textwidth}{
@{\extracolsep{\fill}}
L{0.28\textwidth}
L{0.70\textwidth}
@{}}
\toprule
\textbf{Hyperparameter} & \textbf{Value} \\
\midrule
Initialization &
Qwen3-8B-Base with the tokenizer extension described in
Section~4.1 \\
Training objective &
Mixed molecular warmup comprising SMILES language modeling,
randomized-to-canonical SMILES conversion, scaffold extraction,
RDKit descriptor prediction, and chemistry text language modeling \\
Checkpoint used &
Step 30,000, at which the training loss had stabilized \\
Configured maximum steps &
100,000 \\
Checkpoint selection &
Based on training-loss stabilization, without consulting downstream
benchmark results \\
Maximum sequence length &
512 tokens \\
Number of devices &
4 GPUs \\
Per-device batch size &
8 sequences \\
Gradient accumulation steps &
4 \\
Effective global batch size &
128 sequences per update (\(8\times4\times4\)) \\
Learning rate &
\(2\times10^{-5}\) \\
Weight decay &
0.01 \\
Warmup ratio &
0.03 \\
Learning-rate schedule &
Cosine schedule \\
Optimizer &
AdamW with separate parameter groups for the extended vocabulary
and unfrozen layers \\
Precision &
bfloat16 \\
Gradient checkpointing &
Disabled \\
Trainable scope &
New molecular-token parameters and the last 4 transformer layers \\
Trainable parameters &
774.0M of 8190.8M parameters (9.45\%) \\
Checkpoint / logging intervals &
10,000 / 20 optimizer updates \\
Random seed &
42 for Python, NumPy, PyTorch, and CUDA \\
\bottomrule
\end{tabular*}
\caption{
Molecular warmup optimization settings.
The step-30,000 checkpoint was selected after the training loss stabilized
and initialized supervised edit tuning.
No edit pairs, constraint-mode labels, or downstream benchmark results were
used during warmup or checkpoint selection.
}
\label{tab:app_warmup_optimization_settings}
\end{table*}

\subsection{Response-Only Supervised Edit Tuning}

After warmup, we train \method{} on mode-aware source--target molecular edit
pairs. Each prompt contains the source molecule, current source property values,
one or more editing objectives, and a natural-language scaffold instruction that
expresses the constraint mode. The response contains only the target edited
molecule wrapped in \texttt{<SMILES>...</SMILES>} tags.

Let \(c\) denote the complete prompt and let \(y_{1:T}\) denote the target
response tokens. We apply response-only cross entropy:
\[
\mathcal{L}_{\mathrm{SFT}}(\theta)
=
-\sum_{t=1}^{T}
\log p_{\theta}(y_t \mid c,y_{<t}).
\]
Equivalently, if \(s\) is the full chat-formatted prompt-response sequence and
\(\mathcal{Y}\) indexes response-token positions, then
\[
\mathcal{L}_{\mathrm{SFT}}(\theta)
=
-\sum_{t\in\mathcal{Y}}
\log p_{\theta}(s_t \mid s_{<t}).
\]
Prompt tokens are masked with ignored labels, so the SFT update focuses on
edited-molecule generation rather than reconstructing the instruction.

\begin{table}[t]
\centering
\small
\setlength{\tabcolsep}{5pt}
\begin{tabular}{lc}
\toprule
\textbf{SFT setting} & \textbf{Value} \\
\midrule
Epochs & 1.0 \\
Devices / effective batch & 2 GPUs / 64 examples \\
Trainer seed / learning-rate schedule & 42 / cosine \\
Optimizer & AdamW \\
Checkpoint / validation / logging intervals & 1,000 / 1,000 / 20 updates \\
Per-device batch size & 4 \\
Gradient accumulation & 8 \\
Learning rate & \(5\times10^{-5}\) \\
Weight decay & 0.01 \\
Warmup ratio & 0.03 \\
Maximum sequence length & 1024 \\
Precision & bf16 \\
Gradient checkpointing & enabled \\
LoRA rank & 16 \\
LoRA alpha & 32 \\
LoRA dropout & 0.05 \\
LoRA target modules &
\texttt{q,k,v,o,gate,up,down projections} \\
\bottomrule
\end{tabular}
\caption{
Main supervised edit-tuning settings. We initialized the LoRA adapter
before constructing the Trainer, which used seed 42.
Adapter initialization had no separate seed.
}
\label{tab:app_sft_hyperparameters}
\end{table}

After SFT, the LoRA adapter is merged into the model and used as the
initialization for online GRPO.

\subsection{Scaffold Matching and Mode-Aware Molecular Reward}
\label{sec:app_scaffold_reward}

\subsubsection{Attachment-Aware Scaffold Query Matching}
\label{sec:app_attachment_matching}

For the \hard{} scaffold gate and the \flex{} scaffold-retention bonus,
we construct an attachment-aware scaffold query from the source molecule.
Given a source molecule \(x\), RDKit first extracts its Bemis--Murcko
scaffold \(C_x\). We then obtain one RDKit substructure mapping from
\(C_x\) back to \(x\). For every bond in \(x\) connecting a mapped
scaffold atom to an atom outside the scaffold, we attach one wildcard
dummy atom \texttt{*} to the corresponding atom in \(C_x\). The resulting
query records both the source ring/linker framework and the scaffold
positions bearing external substituents.

The query is serialized in a canonical scaffold representation. Dummy
atoms may receive atom-map labels such as \texttt{[*:1]} to stabilize
this textual representation, but the labels are not used as matching
constraints. Before matching, dummy atom-map labels are removed and the
resulting representation is parsed by RDKit as a SMARTS query \(Q(S_m)\).
The attachment-aware matching indicator is

\begin{equation}
A_m(y,S_m)
=
\mathbf{1}\!\left\{
\operatorname{HasSubstructMatch}
\bigl(y,Q(S_m),\mathrm{useChirality}=\mathrm{False}\bigr)
\right\}.
\label{eq:app_attachment_match}
\end{equation}

If the query cannot be constructed or parsed, the indicator is zero.
Stereochemistry is not enforced by this query, whereas atom types,
aromaticity, and bond types follow RDKit SMARTS-query semantics. If
multiple valid substructure mappings exist, any one is sufficient for
a match. Each wildcard dummy requires a corresponding neighboring atom
at the source-derived attachment position, but the query does not
explicitly prohibit additional substituents elsewhere on the candidate
scaffold.

This query match is used as a hard gate in \hard{} and as a soft reward
bonus in \flex{}; \noscaf{} does not use it. It is distinct from the
reported \textbf{Scaf.} diagnostic in \flex{} and \noscaf{}, which
measures source-output Bemis--Murcko scaffold retention.

\subsubsection{Mode-Aware Molecular Reward}
\label{sec:app_mode_reward}

The following reward configuration is used for GRPO training
of the full model. The reward shares a common objective-level scoring and
multi-objective aggregation framework across all supported
properties, with additional shaping and edit-integrity
penalties for selected property directions and combinations.

For source molecule \(x\), candidate \(y\), mode-specific scaffold \(S_m\),
objective set \(\mathcal O\), and constraint mode \(m\), the reward is a dense
surrogate for complete-edit behavior. Let
\(\mathcal E_{\mathrm{early}}\) denote the early-failure categories and
\(e\) the first detected category. For candidates passing these checks, define
the pre-cap reward as
\begin{equation}
\widetilde R
=
b_{\mathrm{pass}}
+\rho_{\mathrm{scaf}}
+r_{\mathrm{obj}}
+r_{\mathrm{joint}}
-r_{\mathrm{pen}},
\label{eq:app_pre_cap_reward}
\end{equation}
and the returned reward as
\begin{equation}
R(x,y,S_m,\mathcal O,m)
=
\begin{cases}
R_{\mathrm{early}}(e),
& e\in\mathcal E_{\mathrm{early}},\\[2pt]
\mathcal C(\widetilde R),
& \text{otherwise}.
\end{cases}
\label{eq:app_total_reward}
\end{equation}
Here, \(b_{\mathrm{pass}}=0.2\) is awarded after all early checks,
\(r_{\mathrm{obj}}\) aggregates objective-level dense scores,
\(r_{\mathrm{joint}}\) rewards joint objective completion, and
\(r_{\mathrm{pen}}\ge 0\) sums the applicable penalties in
Table~\ref{tab:app_reward_integrity_guards}. The correction
\(\mathcal C\) accounts for the order of caps and subsequent
deductions as defined in Eq.~\ref{eq:app_reward_cap}.

\paragraph{Early failures.}
The reward first parses the
\texttt{<SMILES>}\ldots\texttt{</SMILES>} field, checks special-token leakage
and repetition, canonicalizes the candidate with RDKit, checks that it is a
single component, and evaluates the hard scaffold gate when applicable.
An early failure returns the category-specific value in
Table~\ref{tab:app_reward_failure_penalties} and bypasses the dense branch in
Eq.~\ref{eq:app_pre_cap_reward}. Exact source copying is not an early failure;
it is handled by an additive penalty after candidate diagnostics are computed.

\begin{table}[t]
\centering
\small
\setlength{\tabcolsep}{4.5pt}
\begin{tabular}{@{}lc@{}}
\toprule
\textbf{Event} & \textbf{Reward or value} \\
\midrule
Missing or malformed SMILES output & \(-3.0\) \\
Special-token leakage or repetition & \(-3.0\) \\
RDKit-invalid molecule & \(-2.5\) \\
Multi-component molecule & \(-2.0\) \\
Hard-scaffold mismatch & \(-1.5\) \\
Pass all early checks, \(b_{\mathrm{pass}}\) & \(+0.2\) \\
\bottomrule
\end{tabular}
\caption{
Early-return rewards and the base reward awarded after all early checks.
}
\label{tab:app_reward_failure_penalties}
\end{table}

\paragraph{Objective-level reward.}
For objective
\(o=(p_o,d_o,\tau_o^{\mathrm{prompt}})\), the signed property change is
\begin{equation}
\Delta_o(x,y)=
\begin{cases}
p_o(y)-p_o(x), & d_o=\uparrow,\\
p_o(x)-p_o(y), & d_o=\downarrow.
\end{cases}
\label{eq:app_signed_delta}
\end{equation}
Thus, \(\Delta_o>0\) always indicates movement in the requested direction.

The loose threshold tests whether the
candidate moves in the requested direction. The standardized strict threshold
\(\tau_o^{\mathrm{strict}}\) is fixed by property and is used for reported
\textbf{Hit}. The prompt threshold
\(\tau_o^{\mathrm{prompt}}\) is used for prompt-level objective satisfaction.
The reward strict threshold
\(\widehat{\tau}_o^{\mathrm{reward}}\) normally equals
\(\tau_o^{\mathrm{strict}}\), except for the QED headroom adjustment described
below.

Let
\begin{equation}
\begin{aligned}
L_o
&=
\mathbf{1}\{\Delta_o>0\},\\
S_o
&=
\mathbf{1}\{\Delta_o>\widehat{\tau}_o^{\mathrm{reward}}\},\\
P_o
&=
\mathbf{1}\{\Delta_o>\tau_o^{\mathrm{prompt}}\},
\end{aligned}
\label{eq:app_objective_indicators}
\end{equation}
denote loose, reward-strict, and prompt-level success, respectively.
All comparisons are strict inequalities.

For property scale \(s_o\), define the signed shaping term
\begin{equation}
u_o
=
w_{\Delta}
\operatorname{clip}
\left(
\frac{\Delta_o}{s_o},-1,1
\right),
\label{eq:app_signed_shaping}
\end{equation}
and the normalized strict-margin ratio
\begin{equation}
a_o
=
\begin{cases}
\operatorname{clip}
\left(
\dfrac{\Delta_o}{\widehat{\tau}_o^{\mathrm{reward}}},0,1
\right),
& \widehat{\tau}_o^{\mathrm{reward}}>0,\\[8pt]
\mathbf{1}\{\Delta_o>0\},
& \widehat{\tau}_o^{\mathrm{reward}}\le 0.
\end{cases}
\label{eq:app_margin_ratio}
\end{equation}

For the GRPO training reward, let
\(t_o=\widehat{\tau}_o^{\mathrm{reward}}\).
Let \(\mathcal D\) consist of QED-decrease objectives with
\(\tau_o^{\mathrm{prompt}}\ge 0.1\) and TPSA-decrease objectives with
\(\tau_o^{\mathrm{prompt}}\ge 10\).
For these two cases, set \((\epsilon_o,\lambda_o)\) to
\((0,0.7)\) and \((\epsilon_{\mathrm{nochange}},0.8)\),
respectively, with \(\epsilon_{\mathrm{nochange}}=10^{-6}\).
We define the default score \(g_o\) and the per-objective score \(q_o\) by
\begin{equation}
\begin{aligned}
g_o &=
u_o+w_{\mathrm{margin}}a_o+\ell_o
+b_{\mathrm{strict}}S_o
-\lambda_{\mathrm{insuf}}(1-S_o),\\[6pt]
q_o &=
\begin{cases}
-\lambda_{\mathrm{wrong,obj}},
& \Delta_o<0,\\[2pt]
-0.8,
& o\in\mathcal D,\quad 0\le\Delta_o\le\epsilon_o,\\[2pt]
\eta_{\Delta}u_o+\eta_{\mathrm{margin}}a_o-\lambda_o,
& o\in\mathcal D,\quad \epsilon_o<\Delta_o<t_o,\\[2pt]
u_o+a_o^2+\ell_o-0.8,
& \mathrm{QED}\uparrow,\quad 0<\Delta_o\le t_o,\\[2pt]
g_o-\lambda_{\mathrm{nochange}},
& \mathrm{TPSA}\downarrow,\quad o\notin\mathcal D,\quad
  0\le\Delta_o\le\epsilon_{\mathrm{nochange}},\\[2pt]
g_o,
& \text{otherwise},
\end{cases}
\end{aligned}
\label{eq:app_objective_reward}
\end{equation}
where
\begin{equation}
\ell_o=
\begin{cases}
b_{\mathrm{loose}}, & L_o=1,\\
-\lambda_{\mathrm{insuf}}, & L_o=0.
\end{cases}
\label{eq:app_loose_adjustment}
\end{equation}

Multiple objectives are aggregated by weighting both average performance and
the least-satisfied objective:
\begin{equation}
r_{\mathrm{obj}}
=
w_{\mathrm{mean}}
\frac{1}{|\mathcal O|}
\sum_{o\in\mathcal O}q_o
+
w_{\mathrm{min}}
\min_{o\in\mathcal O}q_o.
\label{eq:app_objective_aggregation}
\end{equation}
The larger minimum-term weight discourages the model from satisfying only the
easiest objective.

\paragraph{Joint success and partial completion.}
The joint term separately rewards simultaneous completion of all requested
objectives. Let \(n=|\mathcal O|\) and
\(n_{\mathrm{pass}}=\sum_{o\in\mathcal O}P_o\).
Let \(\mathcal P\) be the set of ordered pairs \((i,j)\) in the request
that match \((\mathrm{logP}\downarrow,\mathrm{TPSA}\downarrow)\),
\((\mathrm{logP}\uparrow,\mathrm{HBA}\uparrow)\), or
\((\mathrm{logP}\uparrow,\mathrm{HBD}\uparrow)\).
The GRPO training reward uses
\begin{equation}
\begin{aligned}
r_{\mathrm{joint}}
={}&
\begin{cases}
b_{\mathrm{all\mbox{-}loose}}, & \prod_o L_o=1,\\
-\lambda_{\mathrm{partial}}, & \text{otherwise}
\end{cases}\\
&+
\begin{cases}
b_{\mathrm{all\mbox{-}strict}}, & \prod_o S_o=1,\\
-\lambda_{\mathrm{partial}}, & \text{otherwise}
\end{cases}\\
&-\lambda_{\mathrm{multi\mbox{-}partial}}
  \mathbf{1}\{0<n_{\mathrm{pass}}<n\}\\
&-\sum_{(i,j)\in\mathcal P}
\Big[
\lambda_{10}P_i(1-P_j)
+\lambda_{01}(1-P_i)P_j
\Big].
\end{aligned}
\label{eq:app_joint_reward}
\end{equation}
If some but not all objectives meet their prompt thresholds,
we apply a single penalty of
\(\lambda_{\mathrm{multi\mbox{-}partial}}=0.3\).
For each pair in \(\mathcal P\), we deduct an additional
\(\lambda_{10}=0.8\) if only the logP objective succeeds or
\(\lambda_{01}=0.9\) if only the other objective succeeds.

\begin{table*}[t]
\centering
\small
\setlength{\tabcolsep}{5pt}
\begin{tabular}{@{}llcll@{}}
\toprule
\textbf{Category} & \textbf{Parameter} & \textbf{Value} &
\textbf{Category} & \textbf{Parameter and value} \\
\midrule
Objective
& Loose-hit bonus \(b_{\mathrm{loose}}\)
& 0.5
& Property scale
& logP: 1.0 \\

Objective
& Strict-hit bonus \(b_{\mathrm{strict}}\)
& 1.2
& Property scale
& TPSA: 20.0 \\

Objective
& Signed-delta weight \(w_{\Delta}\)
& 0.35
& Property scale
& QED: 0.2 \\

Objective
& Strict-margin weight \(w_{\mathrm{margin}}\)
& 0.6
& Property scale
& HBA: 1.0 \\

Objective
& Generic insufficient penalty \(\lambda_{\mathrm{insuf}}\)
& 0.25
& Property scale
& HBD: 1.0 \\

Objective
& No-change penalty \(\lambda_{\mathrm{nochange}}\)
& 0.8
& Aggregation
& Mean weight \(w_{\mathrm{mean}}=0.4\) \\

Objective
& No-change tolerance \(\epsilon_{\mathrm{nochange}}\)
& \(10^{-6}\)
& Aggregation
& Minimum weight \(w_{\mathrm{min}}=0.6\) \\

Objective
& Strict-insufficient penalty
  \(\lambda_{\mathrm{strict\mbox{-}insuf}}\)
& 0.8
& Joint
& All-loose bonus \(b_{\mathrm{all\mbox{-}loose}}=1.0\) \\

Objective
& Insufficient signed multiplier \(\eta_{\Delta}\)
& 0.15
& Joint
& All-strict bonus \(b_{\mathrm{all\mbox{-}strict}}=2.5\) \\

Objective
& Insufficient margin multiplier \(\eta_{\mathrm{margin}}\)
& 0.2
& Joint
& Generic failure penalty \(\lambda_{\mathrm{partial}}=0.5\) \\

Objective
& Wrong direction per objective
  \(\lambda_{\mathrm{wrong,obj}}\)
& 0.8
& Joint
& Multi-partial penalty
  \(\lambda_{\mathrm{multi\mbox{-}partial}}=0.3\) \\

Joint
& Pair penalty, only \(i\) succeeds \(\lambda_{10}\)
& 0.8
& Joint
& Pair penalty, only \(j\) succeeds \(\lambda_{01}=0.9\) \\

\bottomrule
\end{tabular}
\caption{
Objective-level shaping, property scales, multi-objective aggregation, and
joint-completion parameters.
}
\label{tab:app_objective_reward_parameters}
\end{table*}

\paragraph{QED headroom adjustment.}
QED is bounded, so requiring a fixed increase of 0.1 can become nearly
unattainable when the source QED is already close to its upper range.
For QED-increase objectives, let
\(h=\max(0,0.95-\mathrm{QED}(x))\) denote the remaining headroom.
When the source QED is at least 0.85 and
\(\tau_o^{\mathrm{prompt}}>h+10^{-6}\), the training reward uses
\(\widehat{\tau}_o^{\mathrm{reward}}
=\min\{0.1,\tau_o^{\mathrm{prompt}},\max(0.03,0.8h)\}\).
Otherwise, the standard strict threshold of 0.1 is retained.
This adjustment affects \(S_o\), objective shaping, and reward-side
all-strict completion only. It does not change standardized Hit,
which always uses the fixed QED threshold of 0.1.

\paragraph{Mode-specific scaffold behavior.}
Let \(A_m(y,S_m)\in\{0,1\}\) denote attachment-aware matching against the
prompt-provided scaffold. In \hard{}, a mismatch is an early failure with
reward \(-1.5\). In \flex{}, the same attachment-aware matcher is applied
against the preferred prompt scaffold, but retention gives only the soft bonus
\begin{equation}
\rho_{\mathrm{scaf}}(y,S_m,m)
=
\begin{cases}
b_{\mathrm{scaf}}A_m(y,S_m), & m=\flex{},\\
0, & \text{otherwise}.
\end{cases}
\label{eq:app_scaffold_reward}
\end{equation}
In \noscaf{}, neither a scaffold gate nor a scaffold bonus is applied.
Source-relatedness and edit-integrity safeguards remain active in this mode.
The Flexible reward matcher is attachment-aware prompt-scaffold matching; it
is distinct from source-output Murcko retention reported as a diagnostic.

\begin{table}[t]
\centering
\small
\setlength{\tabcolsep}{4.5pt}
\begin{tabular}{@{}lc@{}}
\toprule
\textbf{Mode or adjustment} & \textbf{Value} \\
\midrule
Hard scaffold mismatch & \(-1.5\) \\
Flexible scaffold match bonus & \(+0.15\) \\
No-scaffold gate or bonus & none \\
\midrule
QED headroom enabled & yes \\
Source QED minimum & 0.85 \\
Headroom fraction & 0.8 \\
Minimum effective threshold & 0.03 \\
QED upper bound & 0.95 \\
\bottomrule
\end{tabular}
\caption{
Mode-specific scaffold parameters and QED headroom settings.
}
\label{tab:app_mode_headroom_parameters}
\end{table}

\paragraph{Edit-integrity safeguards.}
Let \(\operatorname{Sim}(x,y)\) be the Morgan-fingerprint Tanimoto similarity
between source and candidate, let
\(\Delta H=H(y)-H(x)\) be the heavy-atom-count change, and let
\(\Delta q=q(y)-q(x)\) be the formal-charge change.
The nonnegative term \(r_{\mathrm{pen}}\) in
Eq.~\ref{eq:app_pre_cap_reward}
sums the applicable penalties in
Table~\ref{tab:app_reward_integrity_guards}
without applying caps. The scorer applies the copying and global
wrong-direction penalties once per candidate, separately from the
per-objective terms.

We apply the blocks in table order, with the four base penalties last.
For each triggered cap \(g\), let \(c_g\) be its upper bound and
\(d_g\) the sum of penalties deducted after that cap.
Writing \(\mathcal G_{\mathrm{cap}}\) for the set of triggered caps,
the equivalent correction to the uncapped score \(z=\widetilde R\) is
\begin{equation}
\mathcal C(z)
=
\begin{cases}
\min\!\left(z,\min_{g\in\mathcal G_{\mathrm{cap}}}(c_g-d_g)\right),
& \mathcal G_{\mathrm{cap}}\neq\varnothing,\\
z, & \mathcal G_{\mathrm{cap}}=\varnothing.
\end{cases}
\label{eq:app_reward_cap}
\end{equation}
For example, suppose a request asks for both logP and TPSA to decrease
in \flex{}. If the similarity is below \(0.25\) and no other guard
applies, we deduct \(2.5\), cap the score at \(-1.0\), and then deduct
the base penalty of \(1.0\).

\begin{table*}[t]
\centering
\small
\setlength{\tabcolsep}{4.5pt}
\begin{tabular}{@{}p{6.0cm}p{7.5cm}cc@{}}
\toprule
\textbf{Penalty or guard} &
\textbf{Condition} &
\textbf{Penalty} &
\textbf{Reward cap} \\
\midrule
Exact source copying
& Canonical candidate SMILES equals canonical source SMILES
& 1.5 & none \\
Global wrong direction
& At least one requested objective has \(\Delta_o<0\)
& 0.8 & none \\
\midrule
\multicolumn{4}{@{}l}{\emph{Requests containing both
\(\mathrm{logP}\downarrow\) and \(\mathrm{TPSA}\downarrow\)}} \\
Additional low similarity
& \(\operatorname{Sim}(x,y)<0.25\)
& 2.5 & \(-1.0\) \\
Additional heavy-atom violation
& \(\Delta H<-8\) or \(|\Delta H|>12\)
& 2.0 & \(-1.0\) \\
No-scaffold unrelated replacement
& \(m=\noscaf{}\) and either condition above holds
& 1.5 & \(-2.0\) \\
\midrule
\multicolumn{4}{@{}l}{\emph{Requests containing \(\mathrm{logP}\uparrow\)}} \\
Large positive edit, soft
& \(\Delta H>8\)
& 1.0 & none \\
Large positive edit, hard
& \(\Delta H>12\)
& additional 2.0 & \(-1.0\) \\
Additional growth penalty
& \(\Delta H>8\) with at least one of
  \(\mathrm{HBA}\uparrow\) and \(\mathrm{HBD}\uparrow\)
& 0.5 & none \\
\midrule
\multicolumn{4}{@{}l}{\emph{Requests containing \(\mathrm{QED}\downarrow\)}} \\
Large positive edit, soft
& \(\Delta H>8\)
& 1.0 & none \\
Large positive edit, hard
& \(\Delta H>12\)
& additional 2.0 & \(-1.0\) \\
\midrule
\multicolumn{4}{@{}l}{\emph{Base penalties for all requests}} \\
Base low similarity
& \(\operatorname{Sim}(x,y)<0.25\)
& 1.0 & none \\
Base large edit
& \(|\Delta H|>12\)
& 1.0 & none \\
Formal-charge change
& \(|\Delta q|>1\)
& 0.8 & none \\
Extreme candidate charge
& \(|q(y)|>2\)
& 1.0 & none \\
\bottomrule
\end{tabular}
\caption{
Edit-integrity penalties and reward caps for GRPO training.
Apply all matching blocks in order. In the
\(\mathrm{logP}\downarrow\) and \(\mathrm{TPSA}\downarrow\) block,
deduct all applicable penalties before applying the tightest cap.
Elsewhere, apply each cap immediately after its row's penalty.
}
\label{tab:app_reward_integrity_guards}
\end{table*}

After the early checks, the scorer sets \(\mathrm{PropertyHack}^{R}\) if any base
similarity, size or charge check fails or any property-specific guard in
Table~\ref{tab:app_reward_integrity_guards} is triggered.
Copying and wrong-direction penalties alone do not set this flag.

\paragraph{Internal complete-edit diagnostic.}
The reward scorer also records an internal complete-edit indicator:
\begin{equation}
\begin{aligned}
\mathrm{Comp}_{\mathrm{int}}
(x,y,S_m,\mathcal O,m)
={}&
\mathrm{FormatValid}(y)
\land\mathrm{RDKitValid}(y)\\
&\land\mathrm{SingleComponent}(y)
\land G_{\mathrm{scaf}}(y,S_m,m)\\
&\land\mathrm{Hit}^{\mathrm{eval}}_{\mathrm{strict}}(x,y,\mathcal O)
\land\neg\mathrm{CopySource}(x,y)\\
&\land \neg \mathrm{PropertyHack}^{R}(x,y).
\end{aligned}
\label{eq:app_internal_complete}
\end{equation}
The internal complete-edit indicator uses standardized strict
property thresholds and the reward scorer's anti-hack checks.
For both evaluation and reranking, \textbf{Comp.} is computed
using the prompt-specified property thresholds and the fixed
\textbf{Hack} diagnostic defined in
Eq.~\ref{eq:app_reported_hack}.

The reward is likewise distinct from both reported success metrics.
\textbf{Hit} uses fixed standardized strict thresholds, whereas
\textbf{Comp.} uses prompt-level objective thresholds together with output,
copy, anti-hack, and mode-dependent checks. The reward instead supplies dense
learning signals, partial-completion penalties, and reward caps. In particular,
QED headroom can affect reward-side strict attainment without changing
standardized \textbf{Hit}.

\paragraph{Training guards versus reported Hack.}
The reported \textbf{Hack} metric is not identical to the training-time
\texttt{property\_hack} flag used inside the reward. The reward includes
the four fixed evaluation checks in Eq.~\ref{eq:app_reported_hack} and
may additionally apply generalized source-relatedness or large-edit
guards. These additional guards affect reward shaping but are not
counted in the reported \textbf{Hack} column unless a fixed evaluation
condition is also satisfied. A reward cap only upper-bounds the scalar
training reward and does not itself set the reported \textbf{Hack}
indicator or invalidate \textbf{Comp.}

\subsection{GRPO Optimization Settings}
\label{sec:app_grpo_optimization}

Online GRPO is initialized from the merged main SFT checkpoint with a
newly initialized LoRA adapter. The merged SFT parameters remain frozen,
and only the new GRPO LoRA parameters are optimized. For each prompt,
the policy samples a group of eight candidates, normalizes their rewards
within the prompt group, and applies the clipped GRPO objective with
regularization against the fixed pre-GRPO policy.
Table~\ref{tab:app_grpo_training_settings} reports the complete rollout
and optimization configuration.

\begin{table*}[t]
\centering
\small
\setlength{\tabcolsep}{5pt}
\renewcommand{\arraystretch}{1.03}
\begin{tabular*}{\textwidth}{
@{\extracolsep{\fill}}
L{0.28\textwidth}
L{0.68\textwidth}
@{}}
\toprule
\textbf{Hyperparameter} & \textbf{Value} \\
\midrule
Initialization &
Merged main SFT checkpoint with a newly initialized GRPO LoRA adapter \\
Prompt pool &
348,334 training prompts (348,323 fit the length limit) and 23,057 validation prompts \\
Training duration &
One epoch configured. We evaluated microstep 5,500 (1,375 updates). \\
Training devices &
2 GPUs \\
Group size &
8 sampled candidates per prompt \\
Per-device prompt batch size &
2 prompts \\
Per-device rollout batch size &
16 generated sequences (\(2\) prompts \(\times 8\) candidates) \\
Gradient accumulation steps &
4 \\
Effective optimizer batch size &
16 prompts and 128 rollouts (\(2\times2\times4\) prompts, 8 rollouts each) \\
Maximum prompt length &
768 tokens \\
Maximum response length &
160 tokens \\
Rollout decoding &
Sampling with temperature \(=0.8\), top-\(p=0.95\), and top-\(k=50\) \\
Learning rate &
\(2\times10^{-6}\) \\
Learning-rate schedule &
Constant \\
Warmup ratio / steps &
0 \\
Weight decay &
0.01 \\
Optimizer &
AdamW \\
AdamW betas &
PyTorch defaults, \((0.9,0.999)\) \\
AdamW epsilon &
PyTorch default, \(10^{-8}\) \\
AdamW amsgrad &
PyTorch default, disabled \\
Maximum gradient norm &
1.0 \\
GRPO clipping coefficient &
0.2 \\
Reference-policy regularization coefficient &
0.03 \\
Advantage normalization &
Within each prompt-specific candidate group \\
Log-probability reduction &
Mean over generated response tokens \\
Precision &
bfloat16 \\
Gradient checkpointing &
Enabled \\
LoRA rank / alpha / dropout &
16 / 32 / 0.05 \\
LoRA target modules &
\texttt{q\_proj}, \texttt{k\_proj}, \texttt{v\_proj},
\texttt{o\_proj}, \texttt{gate\_proj}, \texttt{up\_proj},
and \texttt{down\_proj} \\
Trainable parameters &
New GRPO LoRA adapter parameters only \\
Checkpoint interval &
500 microsteps (125 optimizer updates) \\
Logging interval &
20 microsteps (5 optimizer updates) \\
Low-reward rollouts &
All rollouts were retained for advantage normalization
and policy updates. \\
Random seed handling &
The distributed sampler uses seed 42 and epoch-dependent shuffling. Rollout generation
uses each process's random state without an explicit seed override. \\
\bottomrule
\end{tabular*}
\caption{
Main online GRPO training settings.
Each optimizer update accumulates four microsteps on two GPUs.
The merged SFT checkpoint serves as the fixed reference policy.
}
\label{tab:app_grpo_training_settings}
\end{table*}

\paragraph{Bad-rollout handling.}
Across all training configurations, we retained all rollout
candidates, including low-reward outputs, for within-group
advantage normalization and GRPO optimization.

\paragraph{Ablation settings.}
All variants use 16 prompts per update and eight candidates per prompt.
When we remove only the mode instruction, we use a separate SFT model
and train for 1,375 GRPO updates on four GPUs with one prompt per GPU
per microstep. All other runs use two GPUs.

The two variants without the mode instruction and scaffold input
share an SFT checkpoint. After length filtering, they use 724,031 SFT
examples and 348,334 GRPO prompts, compared with 723,141 and 348,323
for the full model. 

Removing only the mode instruction preserves the full GRPO
reward. The two variants without both the mode instruction
and scaffold input use different reward coefficients,
including equal weights for the mean and minimum objective
scores and no QED headroom adjustment.

\subsection{Reward-Based Reranking}
\label{sec:app_reward_reranking}

We distinguish direct top-1 generation from reranking. Top-1 returns one
decoded candidate without reward-based post-selection. For rerank@\(K\),
the model samples \(K\) candidates
\[
y_1,\ldots,y_K\sim\pi_\theta(\cdot\mid c)
\]
for prompt \(c\), and computes the generalized scalar reward, reward-side
diagnostic fields, and unified-evaluator metrics for each candidate.

Reranking is performed by deterministic lexicographic maximization, not
by scalar reward alone. Let \(\kappa_k\) denote the ranking tuple for
candidate \(y_k\). The selected candidate is

\begin{equation}
\hat{k}
=
\arg\max_{k\in\{1,\ldots,K\}}^{\mathrm{lex}}
\kappa_k,
\qquad
\hat{y}=y_{\hat{k}},
\label{eq:app_lexicographic_selection}
\end{equation}

where larger values are preferred at the first tuple position on which
two candidates differ. For the generalized mode-aware reward used in
the reported results, the exact ranking key is

\begin{equation}
\begin{aligned}
\kappa_k=(&
\mathrm{ObjPrompt}_k,
\mathrm{ObjReward}_k,
\mathrm{Hit}^{\mathrm{eval}}_{\mathrm{strict},k},
\mathrm{Hit}^{\mathrm{eval}}_{\mathrm{loose},k},
R_k,\\
&-B_k,-Z_k,-\mathrm{StrictInsufficient}_k,
\mathrm{Comp}^{\mathrm{eval}}_k,A_m(y_k,S_m),\\
&\mathrm{RDKitValid}_k,\mathrm{SingleComp}_k,
-\mathrm{Hack}^{\mathrm{eval}}_k,\mathrm{Sim}(x,y_k),-k).
\end{aligned}
\label{eq:app_rerank_key}
\end{equation}

Here, \(\mathrm{ObjPrompt}_k\) denotes satisfaction of all objectives
under the prompt-specified thresholds. Let \(E_k\) indicate whether candidate \(y_k\) passes all preliminary
checks in Table~\ref{tab:app_reward_failure_penalties}.
During reranking, the reward uses the fixed strict property thresholds.
The reward-side success indicator is therefore
\begin{equation}
\mathrm{ObjReward}_k
=
E_k\,\mathrm{Hit}^{\mathrm{eval}}_{\mathrm{strict},k}.
\label{eq:app_reward_objective_success}
\end{equation}

The unified evaluator computes both the third and fourth entries.
Strict Hit requires all objectives to exceed their fixed strict thresholds.
Loose Hit requires positive signed changes for all objectives.
The scalar reward \(R_k\) breaks ties among candidates that agree on
the first four entries. For reranking, we use a separate set of reward coefficients
with the same objective-level scoring framework.

Let \(i\) and \(j\) denote the \(\mathrm{logP}\downarrow\) and
\(\mathrm{TPSA}\downarrow\) objectives, respectively, when present.
For candidate \(y_k\), let \(P_{o,k}\) and \(\Delta_{o,k}\) denote
prompt-level success and the signed property change for objective \(o\).

Let \(\mathcal D\) denote the set of decrease objectives defined
before Eq.~\ref{eq:app_objective_reward}. We set \(I_k=1\) if
\(0\leq\Delta_{o,k}\leq\tau_o^{\mathrm{strict}}\) for some
\(o\in\mathcal O\), or if \(\Delta_{o,k}<0\) for some
\(o\in\mathcal D\). Otherwise, \(I_k=0\).

For candidates passing the preliminary checks, the three
failure indicators are
\begin{equation}
\begin{aligned}
B_k
&=\mathbf{1}\{i,j\in\mathcal O,\ P_{i,k}=1,\ P_{j,k}=0\},\\
Z_k
&=\mathbf{1}\{j\in\mathcal O,\ 0\leq\Delta_{j,k}\leq10^{-6}\},\\
\mathrm{StrictInsufficient}_k
&=\mathbf{1}\{\exists o\in\mathcal O:
\tau_o^{\mathrm{prompt}}>0\}\,I_k.
\end{aligned}
\label{eq:app_rerank_failure_fields}
\end{equation}
Here, \(B_k\) identifies candidates that satisfy the logP-decrease
objective but fail the TPSA-decrease objective. \(Z_k\) identifies
zero or negligible TPSA reductions. The final indicator captures
insufficient property changes for requests with at least one
positive threshold. All three indicators are zero when \(E_k=0\).

The later tuple fields contain the evaluator's complete-edit
indicator \(\mathrm{Comp}^{\mathrm{eval}}_k\), attachment-aware
scaffold matching where applicable, RDKit validity, single-component
status, the fixed \(\mathrm{Hack}^{\mathrm{eval}}_k\) diagnostic in
Eq.~\ref{eq:app_reported_hack}, and source--output similarity.
Missing similarity is assigned \(-1\). Finally, \(-k\) resolves
complete ties in favor of the earlier sampled candidate.

For the largest sampled pool, we draw up to 16 candidates using
temperature \(0.8\), top-\(p=0.95\), top-\(k=50\), and a maximum
response length of 160 tokens. Rerank@4, rerank@8, and rerank@16 use
the first 4, 8, and 16 sequences from the same ordered sampled pool,
respectively, making the candidate-budget comparison nested.

\subsection{Inference Modes}

At inference time, \method{} is evaluated in two modes. \textbf{Top-1} returns a
single decoded molecule without reward-based candidate selection. In the main
physicochemical benchmark, top-1 uses deterministic greedy decoding unless
sampling is explicitly enabled. \textbf{Rerank@\(K\)} uses sampled generation
followed by reward-based selection from \(K\) candidates. Because reranking uses
a larger candidate budget than top-1, all reranking results are reported
separately.

\subsection{Algorithmic Summary}

Algorithms~\ref{alg:app_molecular_warmup}--\ref{alg:app_reranking}
summarize the complete \method{} training and inference pipeline.
Algorithm~\ref{alg:app_molecular_warmup} describes the molecular warmup stage,
Algorithm~\ref{alg:app_sft} gives the response-only supervised edit-tuning
procedure, Algorithm~\ref{alg:app_mode_aware_grpo} summarizes online
mode-aware GRPO, and Algorithm~\ref{alg:app_reranking} describes
reward-based inference-time reranking.

\begin{algorithm}[tb]
\caption{Molecular Warmup}
\label{alg:app_molecular_warmup}
\textbf{Input}: SMILES corpus, chemistry text corpus, derived structural tasks, mixture weights\\
\textbf{Output}: Warmup model
\begin{algorithmic}[1]
\FOR{each training batch}
    \STATE Sample a warmup component according to the mixture weights.
    \IF{the component is SMILES or chemistry-text language modeling}
        \STATE Sample a token sequence and update with CLM loss over all tokens.
    \ELSE
        \STATE Sample a prompt-response auxiliary example.
        \STATE Mask prompt tokens and update with response-only loss over answer tokens.
    \ENDIF
\ENDFOR
\STATE \textbf{return} warmup model
\end{algorithmic}
\end{algorithm}

\begin{algorithm}[tb]
\caption{Response-Only Supervised Edit Tuning}
\label{alg:app_sft}
\textbf{Input}: Warmup model, mode-aware source--target edit pairs\\
\textbf{Output}: SFT model
\begin{algorithmic}[1]
\FOR{each edit pair}
    \STATE Build a chat prompt from the source molecule, objective, source property values, and mode-specific scaffold instruction.
    \STATE Set the target response to \texttt{<SMILES>target</SMILES>}.
    \STATE Mask prompt labels with ignored labels.
    \STATE Update LoRA parameters with response-only cross entropy.
\ENDFOR
\STATE Merge the LoRA adapter into the SFT model.
\STATE \textbf{return} SFT model
\end{algorithmic}
\end{algorithm}

\begin{algorithm}[tb]
\caption{Mode-Aware Online GRPO}
\label{alg:app_mode_aware_grpo}
\textbf{Input}: SFT model, prompt-only GRPO pool, reward \(R\), group size \(G\)\\
\textbf{Output}: GRPO model
\begin{algorithmic}[1]
\FOR{each prompt batch}
    \STATE Sample \(G\) candidate responses per prompt.
    \STATE Parse candidate molecules from \texttt{<SMILES>...</SMILES>} tags.
    \STATE Compute validity, scaffold behavior, property deltas, copy status, wrong-direction status, and anti-hack diagnostics.
    \STATE Assign mode-aware rewards to all candidates.
    \STATE Normalize rewards within each prompt group to obtain advantages.
    \STATE Update the policy with clipped GRPO loss and reference-policy regularization.
\ENDFOR
\STATE \textbf{return} GRPO model
\end{algorithmic}
\end{algorithm}

\begin{algorithm}[tb]
\caption{Reward-Based Reranking}
\label{alg:app_reranking}
\textbf{Input}: Prompt \(c\), trained model \(\pi_\theta\),
candidate budget \(K\)\\
\textbf{Output}: Selected molecule \(\widehat y\)
\begin{algorithmic}[1]
\STATE Sample candidates
\(y_1,\ldots,y_K\sim\pi_\theta(\cdot\mid c)\).
\FOR{\(k=1\) to \(K\)}
    \STATE Parse \(y_k\) and compute the scalar reward \(R_k\).
    \STATE Compute reward-side fields and unified-evaluator diagnostics \(D_k\).
    \STATE Construct the lexicographic ranking key
\(\kappa_k\) according to Eq.~\ref{eq:app_rerank_key}.
    \(\kappa_k=\operatorname{RankKey}(R_k,D_k,k)\).
\ENDFOR
\STATE Set
\(\hat{k}=\arg\max_{k}^{\mathrm{lex}}\kappa_k\).
\STATE \textbf{return} \(\hat{y}=y_{\hat{k}}\).
\end{algorithmic}
\end{algorithm}

\section{Evaluation Metrics}
\label{app:metric_definitions}

FLEX-EditBench reports both success metrics and diagnostic metrics. All rate
metrics are reported as percentages. Metrics marked with an upward or downward
arrow have a preferred direction, whereas metrics without arrow marks are
diagnostic and should be interpreted together with the constraint mode. All
molecular validity checks, descriptor computations, scaffold extraction, and
fingerprint similarities are computed with RDKit~\citep{rdkit}. We use standard
definitions for QED, Wildman--Crippen logP, TPSA, hydrogen-bond donor/acceptor
counts, Bemis--Murcko scaffolds, and Morgan fingerprints
~\citep{qed,wildman_crippen,tpsa,lipinski,bemis_murcko,ecfp}.

For each test example \(i\), let \(x_i\) be the source molecule, \(y_i\) the
generated molecule, \(m_i\) the constraint mode, \(S_i\) the provided scaffold
when applicable, and \(\mathcal{O}_i\) the set of requested property objectives.
Let \(N\) be the number of prompts. For any binary indicator \(z_i\), the
corresponding rate is
\[
\mathrm{Rate}(z)=\frac{100}{N}\sum_{i=1}^{N}\mathbf{1}\{z_i\}.
\]

\subsection{Property Success}

\paragraph{Signed property improvement.}
For an objective \(o=(p_o,d_o,\tau_o)\), where \(p_o\) is a property,
\(d_o\in\{\uparrow,\downarrow\}\) is the requested direction, and \(\tau_o\) is
the threshold, the signed improvement is
\[
\Delta_o(x_i,y_i)=
\begin{cases}
p_o(y_i)-p_o(x_i), & d_o=\uparrow,\\
p_o(x_i)-p_o(y_i), & d_o=\downarrow.
\end{cases}
\]

\paragraph{Hit.}
\textbf{Hit} measures standardized strict property-objective success. Unlike
Comp., Hit is computed with a fixed strict-threshold protocol for all examples,
independent of whether the original prompt threshold is loose or strict.
Following the MoleculeSTM-style convention~\citep{moleculestm}, the strict
thresholds are
\[
\tau_{\mathrm{strict}}(p)=
\begin{cases}
0.5, & p=\mathrm{logP},\\
0.1, & p=\mathrm{QED},\\
10, & p=\mathrm{TPSA},\\
1, & p=\mathrm{HBA},\\
1, & p=\mathrm{HBD}.
\end{cases}
\]
A prediction is counted as a strict hit only if all requested objectives exceed
the corresponding strict threshold:
\[
\mathrm{Hit}_i
=
\prod_{o\in\mathcal{O}_i}
\mathbf{1}
\left\{
\Delta_o(x_i,y_i)>\tau_{\mathrm{strict}}(p_o)
\right\}.
\]
The reported Hit score is
\[
\mathrm{Hit}
=
\frac{100}{N}\sum_{i=1}^{N}\mathrm{Hit}_i.
\]
Hit isolates standardized strict property satisfaction and does not by itself
require scaffold preservation, non-copying, or anti-hack behavior.

\paragraph{Prompt-level objective success.}
Prompt-level objective success uses the threshold written in the prompt, denoted
\(\tau^{\mathrm{prompt}}_o\):
\[
\mathrm{ObjPrompt}_i
=
\prod_{o\in\mathcal{O}_i}
\mathbf{1}
\left\{
\Delta_o(x_i,y_i)>\tau^{\mathrm{prompt}}_o
\right\}.
\]
For zero-threshold objectives, this means strictly positive improvement:
\[
\Delta_o(x_i,y_i)>0.
\]
Although the prompt says \emph{by at least}, the evaluator uses
\(>\) for nonzero thresholds. For HBA and HBD, a threshold of 1
therefore requires an increase of at least 2.
Because many prompts use zero-threshold or otherwise looser objectives,
prompt-level objective success can be higher than standardized strict Hit.

\subsection{Validity and Complete-Edit Success}

\paragraph{Valid.}
Let \(V_i\) indicate whether the generated molecule can be parsed and
canonicalized by RDKit:
\[
V_i=\mathbf{1}\{y_i \text{ is RDKit-valid}\}.
\]
The reported Valid score is
\[
\mathrm{Valid}
=
\frac{100}{N}\sum_{i=1}^{N} V_i.
\]
Invalid strings, malformed tags, or unparsable molecules are counted as invalid.
Single-component status is checked internally and is required by complete-edit success, although it is not shown as a separate column in the main table.

Let \(U_i\) indicate whether the generated output is a single-component molecule:
\[
U_i=\mathbf{1}\{y_i \text{ is single-component}\}.
\]

\paragraph{Hack.}
For source \(x_i\) and candidate \(y_i\), define
\(\Delta H_i=H(y_i)-H(x_i)\) and
\(\Delta q_i=q(y_i)-q(x_i)\). The fixed evaluation diagnostic is

\begin{equation}
\begin{aligned}
\mathrm{Hack}_i
=
\mathbf{1}\bigl\{&
\mathrm{Sim}(x_i,y_i)<0.25
\lor |\Delta H_i|>12\\
&\lor |\Delta q_i|>1
\lor |q(y_i)|>2
\bigr\}.
\end{aligned}
\label{eq:app_reported_hack}
\end{equation}

Here, \(\mathrm{Sim}\) is source-output Morgan-fingerprint Tanimoto
similarity, \(H(\cdot)\) is heavy-atom count, and \(q(\cdot)\) is formal
charge. The reported value is

\begin{equation}
\mathrm{Hack}
=
\frac{100}{N}\sum_{i=1}^{N}\mathrm{Hack}_i.
\end{equation}

\paragraph{Comp.}
\textbf{Comp.} measures prompt-level complete-edit success using
the objective direction and threshold specified in the prompt.
Besides prompt-level objective satisfaction, it requires a properly
formatted, RDKit-valid, single-component output, non-copying, and
no anti-hack violation. For \hard{}, it additionally requires
attachment-aware scaffold matching. No scaffold gate is applied
in \flex{} or \noscaf{}; their structural behavior is reported
separately through \textbf{Scaf.}

Let \(F_i\), \(V_i\), and \(U_i\) denote correct output formatting,
RDKit validity, and single-component status, respectively. Let
\(\mathrm{ObjPrompt}_i\) denote satisfaction of all prompt-specified
objective directions and thresholds, \(C_i\) denote exact source copying,
and \(A_i\) denote attachment-aware scaffold matching. Define the
edit-integrity indicator as
\[
I_i=(1-C_i)(1-\mathrm{Hack}_i),
\]
where \(\mathrm{Hack}_i\) is the fixed evaluation diagnostic defined above.
The per-example complete-edit indicator is
\[
\mathrm{Comp}_i=
\begin{cases}
F_iV_iU_i\,\mathrm{ObjPrompt}_i\,A_iI_i,
& m_i=\hard{},\\[3pt]
F_iV_iU_i\,\mathrm{ObjPrompt}_i\,I_i,
& m_i\in\{\flex{},\noscaf{}\}.
\end{cases}
\]
The reported complete-edit success rate is
\[
\mathrm{Comp.}
=
\frac{100}{N}\sum_{i=1}^{N}\mathrm{Comp}_i.
\]

Thus, \textbf{Hit} measures property success under standardized
strict thresholds, whereas \textbf{Comp.} uses the prompt-specified
thresholds together with additional output and behavioral checks.
Comp. may exceed Hit when the prompt threshold is looser, but may
also be lower because of the additional requirements; therefore,
neither metric necessarily dominates the other. Importantly,
Comp. is not a unified scaffold-compliance score: scaffold matching
is required only in \hard{}, while scaffold behavior in \flex{} and
\noscaf{} is evaluated separately through Scaf.

\begin{table}[t]
\centering
\footnotesize
\setlength{\tabcolsep}{3pt}
\renewcommand{\arraystretch}{1.05}
\begin{tabular*}{\columnwidth}{@{\extracolsep{\fill}}lcc@{}}
\toprule
\textbf{Condition} & \textbf{Reward} & \textbf{Reported Comp./Hack} \\
\midrule
\(\mathrm{Sim}(x,y)<0.25\) & penalty & yes \\
\(|\Delta H(x,y)|>12\) & penalty & yes \\
\(|\Delta q(x,y)|>1\) & penalty & yes \\
\(|q(y)|>2\) & penalty & yes \\
Generalized source-relatedness guard & penalty / cap & no, unless fixed Hack is also true \\
Large-edit reward cap & cap & no, unless fixed Hack is also true \\
Reward cap operation itself & cap & no \\
\bottomrule
\end{tabular*}
\caption{Relationship between reward guards and reported diagnostics.
The first four conditions define the Hack flag used in Comp.
Additional guards can affect training and reranking through
the scalar reward.}
\label{tab:app_hack_reward_vs_eval}
\end{table}

\subsection{Scaffold and Source-Related Diagnostics}

\paragraph{Scaf.}
\textbf{Scaf.} is a scaffold-behavior diagnostic whose meaning depends on the
mode. For \hard{} prompts, it reports attachment-aware scaffold matching:
\[
A_i=\mathbf{1}\{y_i \text{ preserves the specified attachment-aware scaffold }S_i\}.
\]
For \flex{} and
\noscaf{} prompts, Scaf. reports Bemis--Murcko scaffold retention relative to
the source molecule:
\[
M_i=\mathbf{1}\{\mathrm{Murcko}(y_i)=\mathrm{Murcko}(x_i)\}.
\]
The displayed Scaf. value is therefore
\[
\mathrm{Scaf.}
=
\frac{100}{N}\sum_{i=1}^{N}
\begin{cases}
A_i, & m_i=\hard{},\\
M_i, & m_i\in\{\flex{},\noscaf{}\}.
\end{cases}
\]
In \flex{} and \noscaf{} modes, high scaffold retention is not always better;
lower values can reflect intended scaffold relaxation or broader source-related
exploration.

\paragraph{Copy.}
\textbf{Copy} is the exact source-copy rate after canonicalization. Let
\(\mathrm{can}(\cdot)\) denote canonical SMILES:
\[
C_i=
\mathbf{1}
\left\{
\mathrm{can}(y_i)=\mathrm{can}(x_i)
\right\}.
\]
The reported Copy score is
\[
\mathrm{Copy}
=
\frac{100}{N}\sum_{i=1}^{N} C_i.
\]
Copying can preserve validity and scaffold structure but fails to perform
meaningful editing, so lower is better.

\paragraph{Wrong.}
\textbf{Wrong} is the fraction of predictions that move at least one requested
property in the wrong direction. We define
\[
W_i=
\mathbf{1}
\left\{
\exists o\in\mathcal{O}_i:\Delta_o(x_i,y_i)<0
\right\}.
\]
The reported Wrong score is
\[
\mathrm{Wrong}
=
\frac{100}{N}\sum_{i=1}^{N} W_i.
\]
This metric diagnoses instruction misunderstanding or unstable property control.

\paragraph{Sim.}
\textbf{Sim} is the mean Tanimoto similarity between the source and generated
molecule, computed with RDKit Morgan fingerprints of radius 2 and 2048 bits:
\[
\mathrm{Sim}(x_i,y_i)
=
\mathrm{Tanimoto}
\left(
\mathrm{Morgan}(x_i),\mathrm{Morgan}(y_i)
\right).
\]
The reported Sim. value is averaged over cases where both molecules can be
parsed:
\[
\mathrm{Sim}
=
\frac{1}{|\mathcal{I}_{\mathrm{sim}}|}
\sum_{i\in\mathcal{I}_{\mathrm{sim}}}
\mathrm{Sim}(x_i,y_i).
\]
Sim. is diagnostic: very high similarity may indicate copying, while very low
similarity may indicate source-unrelated replacement.

\subsection{Appendix Table Aliases}

Some supplementary tables use abbreviated column names. \textbf{Val.} denotes
Valid, \textbf{Str.} denotes Hit, and \textbf{Comp.} denotes prompt-level complete-edit success.
\textbf{Att.} denotes attachment-aware scaffold matching. \textbf{Scaf.} follows the mode-dependent definition in Section~5.3,
except in Tables~35--39, where it denotes Bemis--Murcko scaffold
retention across all modes. \textbf{Wrg.} denotes Wrong. When a table reports \textbf{Loose},
it denotes direction-only property success, where each requested property moves
in the requested direction without applying the standardized strict threshold.

\section{External Baseline Implementation Details}
\label{app:baseline_details}

This section reports prompt, decoding, API, and candidate-budget details for all external methods used in our experiments. For methods that do not natively support hard or flexible scaffold-control instructions, we evaluate them only under the no-scaffold setting unless otherwise stated.

\subsection{Prompt-Only General LLM Baselines}

For general-purpose LLM baselines, we use the same FLEX-EditBench prompt content, with minor differences in output-format reminders. The prompt contains the source molecule, property objective, current property values, and the corresponding mode-specific scaffold instruction. Each call requests exactly one molecule wrapped by SMILES tags:
\[
\texttt{<SMILES>... </SMILES>}.
\]
No examples or in-context demonstrations are provided.

The system instruction is a strict SMILES-only instruction. For DeepSeek-chat in all modes and GPT-5.5 in \hard{}, it explicitly requests one edited molecule without explanations or additional candidates. For Gemini-3.5-Flash in all modes and GPT-5.5 in \flex{} and \noscaf{}, we use:
\begin{quote}
\small
You must output exactly one line in this format:
\texttt{<SMILES>...</SMILES>}. No analysis. No reasoning. No markdown. No explanation. If unsure, still output only your best valid SMILES.
\end{quote}

For Claude-Sonnet-4.6, we use a slightly stricter equivalent:
\begin{quote}
\small
You are a SMILES-only molecular editing engine. Your entire response must be exactly one XML-like tag: \texttt{<SMILES>...</SMILES>}. Do not explain, reason, analyze, restate the task, mention constraints, use markdown, or output multiple candidates.
\end{quote}

For Gemini-3.5-Flash, we requested minimal reasoning effort
at both top-1 and rerank@4. At rerank@4, we sampled four
responses per request using identical prompts, distinct seeds,
and default sampling parameters. We retained duplicate responses
and applied the same evaluator and selection rule
(Eq.~\ref{eq:app_rerank_key}) as for \method{}.

\begin{table}[t]
\centering
\footnotesize
\setlength{\tabcolsep}{3pt}
\begin{tabular}{lllll}
\toprule
\textbf{Method} & \textbf{Provider/API} & \textbf{Model} & \textbf{Decoding} & \textbf{Budget} \\
\midrule
DeepSeek-chat
& DeepSeek API
& deepseek-chat
& temp.=0, top-p=1, max tokens=256
& 1 output \\
GPT-5.5
& OpenRouter
& GPT-5.5
& temp.=0, top-p=1, max tokens=256
& 1 output \\
Gemini-3.5-Flash
& OpenRouter
& Gemini-3.5-Flash
& temp.=0, top-p=1, max tokens=160
& 1 output \\
Gemini-3.5-Flash
& OpenRouter
& Gemini-3.5-Flash
& default sampling, max tokens=160
& 4 (rerank@4) \\
Claude-Sonnet-4.6
& OpenRouter
& Claude-Sonnet-4.6
& temp.=0, top-p=1, max tokens=128
& 1 output \\
\bottomrule
\end{tabular}
\caption{Decoding settings for general-purpose LLM baselines.}
\end{table}

\subsection{Specialized Molecular Editing Baselines}

\paragraph{MoleculeSTM.}
We generate five candidates per request by varying the weight
of the squared distance penalty in latent space over
\(\lambda\in\{10,1,0.1,0.01,0.001\}\). Each optimization uses
100 Adam steps with a peak learning rate of \(0.1\), linear warmup
over the first five steps, and cosine decay over the last 25.

We rank the five candidates first by whether they meet all prompt
thresholds and then by whether they avoid wrong-direction changes.
To break ties, we consider RDKit validity, single-component
connectivity, non-copying, and the anti-hack check, in that order.
We then prefer higher source similarity, followed by a smaller
absolute change in heavy-atom count. Generation order resolves
any remaining ties. This selection rule differs from the one
used for \method{} in Eq.~\ref{eq:app_rerank_key}.
On the external MoleculeSTM-style benchmark, MolSTM-S and MolSTM-G
values are paper-reported where applicable.

\paragraph{ChatDrug-Turbo.}
ChatDrug refines an initial proposal through up to two rounds
of retrieval-enhanced domain feedback (ReDF, \(C=2\)).
We sample 10,000 entries from ChatDrug's ZINC collection for
retrieval (seed 0). Each round requests five molecules. Only
the first parsed candidate enters feedback and selection.

Through OpenRouter, we request GPT-3.5-Turbo-0613 for the main
test set and three-objective OOD evaluations. We specify
temperature \(0\), top-\(p=1\), a frequency penalty of \(0.2\),
and a 2,048-token output limit.

In \noscaf{}, we use ChatDrug's original property-based feedback.
For \hard{} and \flex{}, we apply the prompt thresholds and edit-integrity
checks during feedback and retrieval. In \hard{}, we also require
attachment-aware scaffold matching. In \flex{}, scaffold changes are
allowed. An attachment-aware match adds 0.15 to the similarity score
used to rank retrieval examples and select among successful rounds.
On the external MoleculeSTM-style benchmark, we use the published
ChatDrug results.

\paragraph{CReM.}
We use CReM 0.2.16~\citep{crem} to propose up to 16 direct
fragment replacements per source molecule. We draw fragments
from the ChEMBL 33 library with a minimum frequency of five
and a context radius of three bonds. We consider
symmetry-equivalent sites separately. The size limit of
0--8 heavy atoms applies to both cyclic and acyclic source
fragments. Each edit may change the heavy-atom count by
at most three. In \hard{},
we protect scaffold atoms and check attachment-aware matching.
In \flex{} and \noscaf{}, we leave the scaffold unprotected.
After removing source copies and canonical duplicates, top-1 uses the
first remaining edit in generation order. Rerank@4 applies
Eq.~\ref{eq:app_rerank_key} to the first four remaining edits, or all
available edits if fewer remain. Of 9,000 requests, 8,896 yield at
least four edits, 56 yield one to three, and 48 yield none and count
as failures.

\paragraph{MolLM.}
We evaluate MolLM on single-objective tasks 101--108.
For each request, we optimize two perturbed source
representations and retain the candidate with the larger
property change in the requested direction. Each optimization
uses 700 Adam steps, temperature \(0.05\), and a penalty
weight of \(\alpha=2000\) for deviation from the source.
We reduce the learning rate from \(0.02\) to \(0.002\)
after 450 steps.

\paragraph{LDMol.}
We evaluate LDMol on the single-objective tasks using its
pretrained diffusion model, autoencoder, and MolT5 text encoder.
We perform 200 DDS updates with a guidance scale of \(2.0\)
and a step size of \(0.4\). We decode a molecule at iterations
\(0,20,\ldots,180\) and evaluate the last decoded molecule.

\paragraph{MultiMol.}
For MultiMol, we report the published results on the external
MoleculeSTM-style benchmark.

\begin{table}[t]
\centering
\footnotesize
\setlength{\tabcolsep}{3pt}
\begin{tabular}{llll}
\toprule
\textbf{Method} & \textbf{Input/prompt} & \textbf{Main setting} & \textbf{Budget} \\
\midrule
ChatDrug-Turbo
& all three modes
& ReDF, \(C=2\)
& up to 3 LLM rounds \\
CReM
& all three modes
& direct fragment replacement
& top-1 or rerank@4 \\
MoleculeSTM
& molecule + text instruction
& latent opt.; evaluator-selected best-of-5
& 5 lambda candidates \\
MolLM
& official property/goal mapping
& attempts=2, temp.=0.05, steps=700
& 2 attempts \\
LDMol
& source + text condition
& DDS, \(n_{\mathrm{iter}}=200\)
& 1 final decoded output \\
MultiMol
& paper-reported
& reported benchmark setting
& not rerun locally \\
\bottomrule
\end{tabular}
\caption{Specialized molecular editing baseline settings.}
\end{table}

\subsection{Our Inference Settings}

For top-1, \method{} generates one molecule per request by greedy
decoding. For reranking, we sample at temperature \(0.8\),
top-\(p=0.95\), and top-\(k=50\), with a limit of 160 new tokens
per candidate. In the budget comparisons on FLEX-EditBench and the
external benchmark, we draw 16 candidates per request and apply
Eq.~\ref{eq:app_rerank_key} to the first \(K\) candidates in
generation order for \(K\in\{4,8,16\}\).

\subsection{Number of Algorithm Runs}
\label{app:number_of_runs}

Table~\ref{tab:app_number_of_runs} summarizes the evaluation runs.
One run covers the full evaluation split and includes all candidates
and feedback rounds for each request.

We train each \method{} variant once. On the external benchmark,
we repeat sampling and reranking three times with the same
checkpoint. Within each run, all three budgets share the same
16 candidates per request. We report the mean and sample
standard deviation across the three runs.

\begin{table*}[t]
\centering
\footnotesize
\setlength{\tabcolsep}{3.2pt}
\renewcommand{\arraystretch}{1.02}
\begin{tabular*}{\textwidth}{@{\extracolsep{\fill}}L{3.0cm}L{2.5cm}L{2.2cm}L{5.5cm}L{2.4cm}@{}}
\toprule
\textbf{Result block} &
\textbf{Methods} &
\textbf{Independent runs} &
\textbf{Budget / stochasticity} &
\textbf{Statistic} \\
\midrule

FLEX-EditBench main &
LLMs, applicable molecular-editing baselines, \method{} top-1/r@4 &
1 per setting &
\method{} top-1 uses greedy decoding. For r@4, Gemini and \method{}
each supply four candidates and CReM supplies up to four direct edits.
ChatDrug-Turbo uses ReDF in all three modes. &
Single value \\

External MoleculeSTM-style &
MolSTM-S/G, ChatDrug, MultiMol, MolLM, LDMol, \method{} &
3 where mean\(\pm\)std is shown &
\method{} reranking is repeated three times per budget. We use the
benchmark's task-specific thresholds. MolLM and LDMol are repeated
on the supported single-objective subset. Paper-reported baselines use the
available source-paper statistics. &
Mean\(\pm\)std or single value \\

Training/reranking ablation &
Qwen-init, warmup-only, SFT w/o warmup, SFT, SFT+GRPO, r@4/r@8/r@16 &
1 training and 1 evaluation run per checkpoint &
Warmup, SFT, and GRPO checkpoints are evaluated once; reranking uses sampled
candidate pools with the stated candidate budget and a fixed evaluation seed. &
Single value \\

Mode/reward ablation &
Full model and ablated variants &
1 training and 1 evaluation run per ablation &
Each ablated checkpoint is evaluated once on the same FLEX-EditBench splits. &
Single value \\

OOD evaluation &
MoleculeSTM, ChatDrug, \method{} top-1/r@4 &
1 per method &
Each method is evaluated once on held-out no-scaffold OOD prompts; reranking
uses a fixed evaluation seed. &
Single value \\

Triplet-mode evaluation &
\method{} top-1 &
1 per method &
Each source-objective instance is evaluated under matched hard, flexible, and
no-scaffold prompts. We use greedy top-1 decoding and strict Hit thresholds. &
Single value \\

Tri-objective evaluation &
ChatDrug, MoleculeSTM, \method{} top-1/r@4 &
1 per method &
Each method is evaluated once on direct tri-objective prompts; reranking uses a
fixed seed unless otherwise stated. &
Single value \\

Efficiency analysis &
MolLM, LDMol, MoleculeSTM, ChatDrug, \method{} top-1/r@4 &
1 timed run per method &
Timing is measured end-to-end on the same fixed 40-prompt subset. Candidate and
feedback budgets are reported separately. &
Mean seconds per task \\

\bottomrule
\end{tabular*}
\caption{
Number of independent algorithm runs used for reported results. Candidate
budgets, feedback rounds, and optimization iterations are part of each method's
inference procedure and are not counted as independent runs.
}
\label{tab:app_number_of_runs}
\end{table*}

\clearpage

\subsection{Computing Infrastructure}
\label{app:compute}

All main experiments were conducted on a workstation equipped
with four NVIDIA GeForce RTX 4090 D GPUs.
Table~\ref{tab:compute_hardware} summarizes the hardware and
operating-system configuration.

We implemented \method{} using PyTorch, Hugging Face
Transformers, PEFT, and DeepSpeed. Table~\ref{tab:compute_software}
lists the software versions used for training and evaluation.

\begin{table}[t]
\centering
\small
\setlength{\tabcolsep}{4pt}
\begin{tabular}{ll}
\toprule
\textbf{Component} & \textbf{Specification} \\
\midrule
GPU & 4 $\times$ NVIDIA GeForce RTX 4090 D, 24 GB GDDR6X each \\
CPU & 2 $\times$ Intel Xeon Platinum 8370C, 32 cores/socket, 128 threads total \\
System memory & 503 GiB RAM \\
Operating system & Ubuntu 22.04.5 LTS \\
Linux kernel & \texttt{6.2.0-26-generic} \\
NVIDIA driver & \texttt{575.51.03} \\
\bottomrule
\end{tabular}
\caption{Hardware and operating-system configuration used for the main experiments.}
\label{tab:compute_hardware}
\end{table}

The main FLEX-Edit training and evaluation environment used a Conda environment
with Python \texttt{3.10.19}. Model training and inference were implemented with
PyTorch, Hugging Face Transformers, PEFT, and DeepSpeed. The main software
versions are listed in Table~\ref{tab:compute_software}.

For reproduced molecular-editing baselines that required legacy dependencies,
we used a separate Conda environment. This environment used Python
\texttt{3.7.12}, PyTorch \texttt{1.10.0+cu113}, Transformers
\texttt{4.24.0}, RDKit \texttt{2020.09.1}, NumPy \texttt{1.21.6}, Pandas
\texttt{1.3.5}, SciPy \texttt{1.7.3}, scikit-learn \texttt{1.0.2},
PyTorch Lightning \texttt{1.7.7}, timm \texttt{0.9.12}, and einops
\texttt{0.6.1}.

\subsection{Hyperparameter Exploration and Model Selection}

\paragraph{Decoding parameters.}
We explored 36 decoding configurations on an earlier GRPO model,
covering three candidate budgets \(K\in\{4,8,16\}\),
three temperatures \(\{0.7,0.8,0.9\}\),
two top-\(p\) values \(\{0.90,0.95\}\), and two maximum
output lengths \(\{128,160\}\) tokens.
We examined property success, complete-edit success, and
candidate generation cost across these configurations.
The exploratory study used the same 3,000 prompts as the
Hard-Scaffold test split.
The main reranking experiments use temperature \(0.8\),
top-\(p=0.95\), top-\(k=50\), and a maximum output length
of 160 tokens. We report rerank@4 as the primary
multi-candidate setting and examine larger candidate budgets
in the supplementary experiments.

\paragraph{Checkpoint selection.}
For the full model, we selected the GRPO checkpoint at
microstep 5,500 based on training stability and rollout
quality.

For the mode-instruction ablation, we compared four checkpoints
at microsteps 4,000, 4,500, 5,000, and 5,500 using training
statistics over the preceding 500 microsteps.
We required median KL divergence, malformed-response rate,
and RDKit failure rate to remain below or equal to 1.0,
0.10, and 0.30, respectively.
Among eligible checkpoints, we prioritized complete-edit
success, strict Hit, and property success, followed by lower
wrong-direction and Hack rates, breaking ties in favor of
later checkpoints. This procedure selected microstep 5,500
before test evaluation.

\begin{table}[t]
\centering
\small
\setlength{\tabcolsep}{4pt}
\begin{tabular}{ll}
\toprule
\textbf{Software} & \textbf{Version} \\
\midrule
Python & \texttt{3.10.19} \\
PyTorch & \texttt{2.2.2+cu121} \\
PyTorch CUDA build & \texttt{12.1} \\
cuDNN & \texttt{8.9.0} \\
Transformers & \texttt{4.53.2} \\
Accelerate & \texttt{1.8.1} \\
DeepSpeed & \texttt{0.18.2} \\
PEFT & \texttt{0.17.1} \\
Tokenizers & \texttt{0.21.4} \\
SentencePiece & \texttt{0.2.1} \\
Datasets & \texttt{2.19.2} \\
RDKit & \texttt{2023.09.6} \\
NumPy & \texttt{1.26.4} \\
Pandas & \texttt{2.3.3} \\
SciPy & \texttt{1.15.3} \\
scikit-learn & \texttt{1.7.2} \\
\bottomrule
\end{tabular}
\caption{Main software environment used for FLEX-Edit training and evaluation.}
\label{tab:compute_software}
\end{table}

\clearpage

\section{Additional Results}

This section provides extended experimental results omitted from the main paper.
We first report aggregate single- and multi-objective FLEX-EditBench results,
then provide per-task analyses under hard, flexible, and no-scaffold modes.
We further include external no-scaffold comparisons, module ablations,
OOD generalization, tri-objective evaluation, and triplet-mode behavior.

\begin{figure*}[t]
    \centering
    \includegraphics[width=\textwidth]{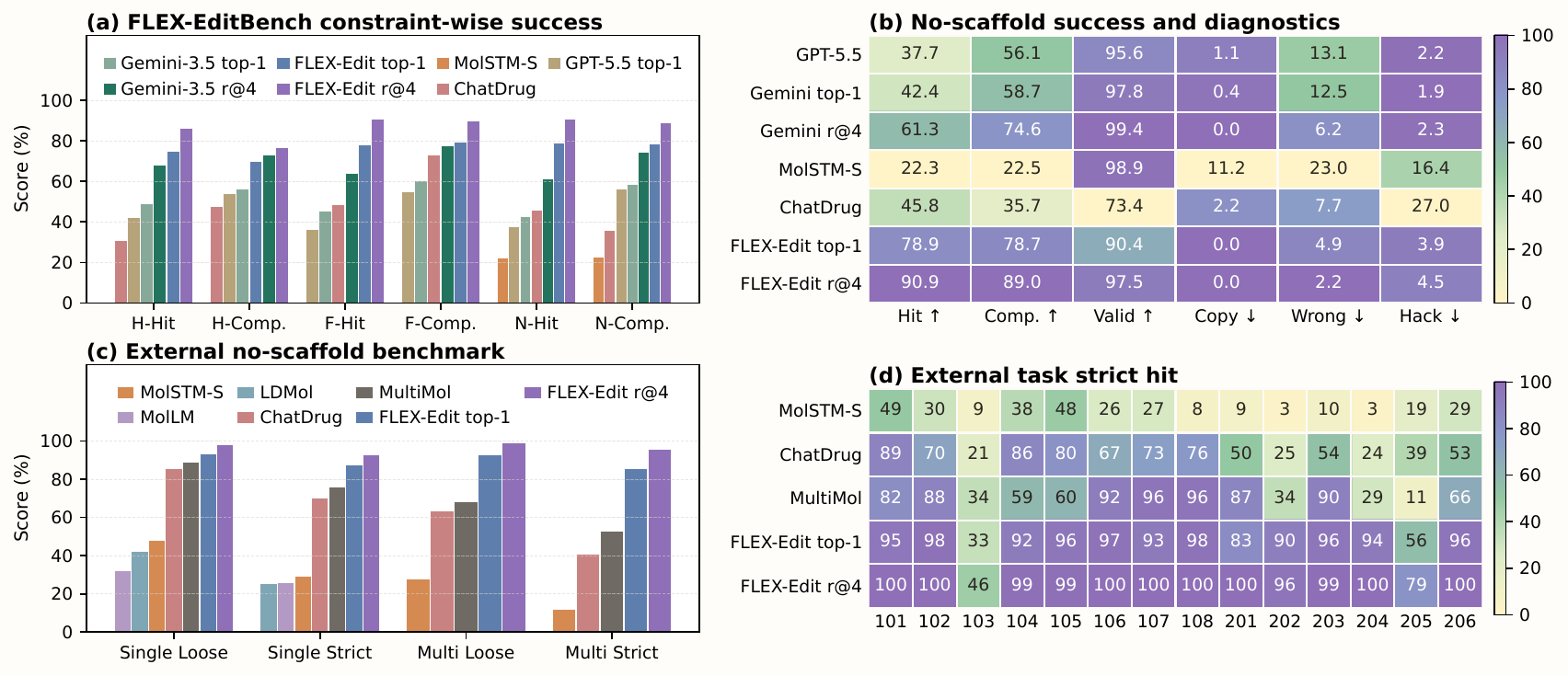}
    \caption{
    Overview of additional results on internal and external benchmarks.
    (a) Constraint-wise success on FLEX-EditBench.
    (b) No-scaffold success and diagnostic metrics.
    (c) External no-scaffold benchmark summary.
    (d) External per-task strict Hit.
    }
    \label{fig:main_results}
\end{figure*}

Figure~\ref{fig:main_results} provides an overview of the main results
reported in this supplement. Panels (a) and (b) summarize success and
diagnostic behavior across the three FLEX-EditBench constraint modes,
with panel (b) focusing on the no-scaffold setting. Panels (c) and (d)
summarize performance on the external MoleculeSTM-style no-scaffold
benchmark at the aggregate and individual-task levels, respectively.
Detailed numerical results and additional breakdowns are presented in
the following sections.

\subsection{Single-Objective FLEX-EditBench}

Table~\ref{tab:supp_single_editbench} covers 1,800 single-objective
requests per mode. At top-1, \method{} outperforms all four
general-purpose LLMs on both Hit and Comp.\ in every mode. In \hard{},
for example, \method{} achieves 82.39 Hit and 75.06 Comp., compared
with 58.94 and 63.94 for Gemini-3.5-Flash.

With four candidates and the same selector, \method{} achieves higher
Hit than Gemini in all three modes. In \hard{}, \method{} leads on
Hit (90.33 vs.\ 77.00), while Gemini has higher attachment-aware
scaffold retention (94.28 vs.\ 86.67). Comp.\ is close at 80.22
for \method{} and 80.56 for Gemini, a difference of six edits.
In \flex{} and \noscaf{}, \method{} leads on both metrics, with
Comp.\ of 92.50 and 91.17 compared with 85.50 and 83.33 for Gemini.

\begin{table}[t]
\centering
\footnotesize
\setlength{\tabcolsep}{2.0pt}
\renewcommand{\arraystretch}{0.96}
\begin{tabular*}{\textwidth}{@{\extracolsep{\fill}}L{1.2cm}L{2.4cm}L{2.0cm}*{8}{C{1.1cm}}@{}}
\toprule
\textbf{Mode} & \textbf{Method} & \textbf{Setting} &
\textbf{Hit $\uparrow$} &
\textbf{Comp. $\uparrow$} &
\textbf{Valid $\uparrow$} &
\textbf{Scaf.} &
\textbf{Copy $\downarrow$} &
\textbf{Wrong $\downarrow$} &
\textbf{Hack $\downarrow$} &
\textbf{Sim.} \\
\midrule

\multirow{10}{=}{\centering\arraybackslash \hard}
& DeepSeek-chat & top-1 & 19.56 & 27.06 & 99.44 & 98.28 & 55.17 & 5.00 & 0.22 & 0.878 \\
& GPT-5.5 & top-1 & 51.50 & 63.33 & 95.39 & 89.00 & 0.39 & 5.44 & 2.33 & 0.697 \\
& Gemini-3.5 & top-1 & 58.94 & 63.94 & 95.33 & 88.78 & 2.44 & 6.72 & 3.11 & 0.697 \\
& Gemini-3.5 & rerank@4 & 77.00 & \best{80.56} & \best{99.83} & 94.28 & 0.28 & 3.89 & 2.44 & 0.691 \\
& Claude-4.6 & top-1 & 49.22 & 56.22 & 98.83 & 96.78 & 12.00 & 6.17 & 1.72 & 0.773 \\
& CReM & top-1 & 17.56 & 30.72 & 99.17 & 99.17 & \best{0.00} & 35.50 & 0.22 & 0.732 \\
& CReM & rerank@4 & 42.22 & 60.28 & 99.17 & 99.17 & \best{0.00} & 10.11 & \best{0.17} & 0.741 \\
& ChatDrug-Turbo & ReDF C=2 & 39.28 & 56.00 & 89.44 & 82.50 & 6.00 & 9.22 & 1.39 & 0.708 \\
& \method{} & top-1 & 82.39 & 75.06 & 96.39 & 87.11 & 1.39 & 3.28 & 5.28 & 0.588 \\
& \method{} & rerank@4 & \best{90.33} & 80.22 & 99.17 & 86.67 & \best{0.00} & \best{2.06} & 3.72 & 0.599 \\
\midrule

\multirow{10}{=}{\centering\arraybackslash \flex}
& DeepSeek-chat & top-1 & 20.06 & 30.39 & 97.83 & 92.78 & 49.22 & 4.56 & \best{0.17} & 0.867 \\
& GPT-5.5 & top-1 & 46.44 & 65.50 & 95.06 & 86.22 & 0.94 & 5.50 & 1.22 & 0.742 \\
& Gemini-3.5 & top-1 & 57.83 & 71.67 & 97.61 & 85.50 & 1.78 & 5.39 & 2.17 & 0.719 \\
& Gemini-3.5 & rerank@4 & 75.17 & 85.50 & \best{100.00} & 87.72 & 0.11 & 3.22 & 1.78 & 0.706 \\
& Claude-4.6 & top-1 & 42.17 & 48.11 & 98.17 & 89.67 & 10.39 & 7.17 & 1.61 & 0.801 \\
& CReM & top-1 & 17.72 & 31.72 & 99.83 & 76.39 & \best{0.00} & 34.11 & 0.78 & 0.683 \\
& CReM & rerank@4 & 42.78 & 61.06 & 99.83 & 83.06 & \best{0.00} & 8.83 & 0.33 & 0.710 \\
& ChatDrug-Turbo & ReDF C=2 & 57.50 & 82.17 & 94.56 & 56.17 & 1.17 & 4.06 & 1.11 & 0.609 \\
& \method{} & top-1 & 81.78 & 82.94 & 92.50 & 32.44 & 0.06 & 3.61 & 2.50 & 0.608 \\
& \method{} & rerank@4 & \best{92.11} & \best{92.50} & 98.28 & 43.44 & \best{0.00} & \best{1.44} & 2.50 & 0.609 \\
\midrule

\multirow{13}{=}{\centering\arraybackslash \noscaf}
& DeepSeek-chat & top-1 & 24.94 & 39.11 & 91.11 & 79.39 & 28.67 & 5.44 & \best{0.06} & 0.814 \\
& GPT-5.5 & top-1 & 49.17 & 66.83 & 95.72 & 70.06 & 1.22 & 4.11 & 2.89 & 0.723 \\
& Gemini-3.5 & top-1 & 54.78 & 68.33 & 97.56 & 69.44 & 0.44 & 5.56 & 2.56 & 0.721 \\
& Gemini-3.5 & rerank@4 & 73.61 & 83.33 & 99.56 & 68.28 & \best{0.00} & 2.00 & 2.89 & 0.701 \\
& Claude-4.6 & top-1 & 43.72 & 42.06 & 97.72 & 79.44 & 7.83 & 7.67 & 2.33 & 0.797 \\
& CReM & top-1 & 17.72 & 31.72 & \best{99.83} & 76.39 & \best{0.00} & 34.11 & 0.78 & 0.683 \\
& CReM & rerank@4 & 42.78 & 61.06 & \best{99.83} & 80.83 & \best{0.00} & 8.83 & 0.33 & 0.707 \\
& ChatDrug-Turbo & ReDF C=2 & 51.89 & 46.39 & 76.56 & 28.94 & 1.89 & 1.83 & 23.78 & 0.471 \\
& MoleculeSTM & latent best-5 & 31.44 & 31.44 & 99.00 & 32.67 & 8.39 & 16.67 & 16.72 & 0.574 \\
& MolLM & official att.=2 & 25.17 & 5.44 & 91.28 & 34.39 & 32.61 & 25.56 & 46.11 & 0.486 \\
& LDMol & DDS final & 24.89 & 14.39 & 85.44 & 20.22 & 10.56 & 23.61 & 37.17 & 0.406 \\
& \method{} & top-1 & 81.44 & 81.11 & 90.72 & 25.78 & 0.06 & 3.61 & 3.39 & 0.603 \\
& \method{} & rerank@4 & \best{92.00} & \best{91.17} & 98.00 & 31.50 & \best{0.00} & \best{1.56} & 3.61 & 0.603 \\

\bottomrule
\end{tabular*}
\caption{
Single-objective FLEX-EditBench results.
Each row is evaluated on \(N=1800\) prompts.
All values are percentages except Sim.
``Hit'' denotes standardized strict property success, ``Comp.'' denotes prompt-level complete-edit success; only
Hard-Scaffold additionally requires attachment-aware scaffold matching. ``Scaf.'' denotes attachment-aware scaffold matching in \hard{} mode and
Murcko scaffold retention in \flex{} and \noscaf{} modes.
Arrows indicate the preferred direction.
``top-1'' denotes single-candidate generation without reward-based reranking;
for \method{}, top-1 uses deterministic greedy decoding.
\method{}, Gemini-3.5, and CReM use the same reranking key at \(K=4\).
CReM supplies up to four direct candidates.
ChatDrug-Turbo uses retrieval-enhanced feedback with \(C=2\), adapted for
\hard{} and \flex{}.
MoleculeSTM uses latent optimization with evaluator-selected best-of-5 over five lambda candidates; the exact lexicographic selection key is defined in Section~6.2.
MolLM uses the official editing script with attempts \(=2\), and LDMol uses
DDS-style iterative inference with one final decoded output per prompt.
Bold values indicate the best value within each mode block for metrics with a
preferred direction.
}
\label{tab:supp_single_editbench}
\end{table}

\subsection{Multi-Objective FLEX-EditBench}

Table~\ref{tab:supp_multi_editbench} covers 1,200 requests per mode,
each requiring two simultaneous property changes. At top-1, \method{}
achieves Hit/Comp.\ of 64.17/61.92 in \hard{}, 72.50/74.33 in \flex{}
and 75.17/75.00 in \noscaf{}. At rerank@4, \method{} outperforms
Gemini on both metrics in all three modes.

The two-objective requests account for the overall \hard{} advantage
in Comp.\ at rerank@4. \method{} completes 862 edits and Gemini
completes 749 (71.83 vs.\ 62.42). Combining this gain of 113 edits
with the six-edit deficit on single-objective requests gives a net
gain of 107 out of 3,000, or 3.57 percentage points.

In \flex{}, Comp.\ reaches 74.33 for \method{} top-1 and 60.00
for scaffold-adapted ChatDrug-Turbo. At rerank@4,
\method{} completes more edits than CReM (86.17 vs.\ 31.83), while
CReM retains the source Murcko scaffold more often (81.08 vs.\ 33.67).

\begin{table}[t]
\centering
\footnotesize
\setlength{\tabcolsep}{2.0pt}
\renewcommand{\arraystretch}{0.96}
\begin{tabular*}{\textwidth}{@{\extracolsep{\fill}}L{1.0cm}L{2.4cm}L{2.0cm}*{8}{C{0.70cm}}@{}}
\toprule
\textbf{Mode} & \textbf{Method} & \textbf{Setting} &
\textbf{Hit $\uparrow$} &
\textbf{Comp. $\uparrow$} &
\textbf{Valid $\uparrow$} &
\textbf{Scaf.} &
\textbf{Copy $\downarrow$} &
\textbf{Wrong $\downarrow$} &
\textbf{Hack $\downarrow$} &
\textbf{Sim.} \\
\midrule

\multirow{10}{=}{\centering\arraybackslash \hard}
& DeepSeek-chat & top-1 & 9.92 & 16.17 & 99.00 & 96.17 & 43.42 & 18.33 & 0.75 & 0.821 \\
& GPT-5.5 & top-1 & 28.50 & 40.33 & 95.33 & 88.25 & 0.17 & 27.00 & 0.67 & 0.661 \\
& Gemini-3.5 & top-1 & 34.50 & 45.08 & 95.25 & 89.33 & 1.33 & 18.83 & 1.92 & 0.644 \\
& Gemini-3.5 & rerank@4 & 54.33 & 62.42 & \best{99.58} & 89.33 & 0.08 & 9.00 & 3.08 & 0.622 \\
& Claude-4.6 & top-1 & 22.58 & 32.58 & 98.83 & 96.75 & 12.92 & 23.33 & 1.50 & 0.747 \\
& CReM & top-1 & 4.00 & 9.67 & 98.58 & 98.58 & \best{0.00} & 61.83 & 0.33 & 0.736 \\
& CReM & rerank@4 & 12.42 & 28.33 & 98.58 & 98.58 & \best{0.00} & 25.33 & \best{0.17} & 0.737 \\
& ChatDrug-Turbo & ReDF C=2 & 18.67 & 35.25 & 86.50 & 77.50 & 5.25 & 28.42 & 1.58 & 0.693 \\
& \method{} & top-1 & 64.17 & 61.92 & 95.33 & 87.75 & 0.50 & 13.58 & 8.08 & 0.558 \\
& \method{} & rerank@4 & \best{80.00} & \best{71.83} & 98.75 & 85.17 & \best{0.00} & \best{8.42} & 7.50 & 0.552 \\
\midrule

\multirow{10}{=}{\centering\arraybackslash \flex}
& DeepSeek-chat & top-1 & 6.33 & 15.83 & 97.75 & 94.92 & 47.25 & 14.83 & \best{0.25} & 0.855 \\
& GPT-5.5 & top-1 & 21.33 & 39.08 & 96.08 & 88.08 & 0.92 & 30.17 & 0.33 & 0.711 \\
& Gemini-3.5 & top-1 & 27.25 & 43.33 & 97.33 & 86.33 & 1.33 & 21.25 & 0.75 & 0.684 \\
& Gemini-3.5 & rerank@4 & 47.00 & 65.58 & \best{99.75} & 85.00 & 0.08 & 10.75 & 1.17 & 0.651 \\
& Claude-4.6 & top-1 & 15.92 & 26.25 & 99.00 & 92.83 & 9.58 & 23.33 & 2.42 & 0.781 \\
& CReM & top-1 & 4.92 & 12.50 & 99.58 & 76.67 & \best{0.00} & 61.92 & \best{0.25} & 0.688 \\
& CReM & rerank@4 & 13.83 & 31.83 & 99.58 & 81.08 & \best{0.00} & 23.42 & \best{0.25} & 0.700 \\
& ChatDrug-Turbo & ReDF C=2 & 35.58 & 60.00 & 89.17 & 49.42 & 2.00 & 18.00 & 1.33 & 0.572 \\
& \method{} & top-1 & 72.50 & 74.33 & 89.75 & 22.75 & \best{0.00} & 6.83 & 4.00 & 0.564 \\
& \method{} & rerank@4 & \best{88.83} & \best{86.17} & 97.33 & 33.67 & \best{0.00} & \best{3.25} & 5.67 & 0.554 \\
\midrule

\multirow{11}{=}{\centering\arraybackslash \noscaf}
& DeepSeek-chat & top-1 & 5.67 & 19.50 & 88.42 & 81.92 & 24.25 & 22.58 & \best{0.17} & 0.800 \\
& GPT-5.5 & top-1 & 20.58 & 40.08 & 95.50 & 71.00 & 0.83 & 26.50 & 1.17 & 0.690 \\
& Gemini-3.5 & top-1 & 23.92 & 44.17 & 98.08 & 68.50 & 0.25 & 22.92 & 1.00 & 0.678 \\
& Gemini-3.5 & rerank@4 & 42.92 & 61.50 & 99.25 & 64.58 & 0.08 & 12.58 & 1.33 & 0.650 \\
& Claude-4.6 & top-1 & 18.17 & 23.83 & 98.42 & 82.92 & 4.83 & 21.00 & 4.17 & 0.795 \\
& CReM & top-1 & 4.92 & 12.50 & \best{99.58} & 76.67 & \best{0.00} & 61.92 & 0.25 & 0.688 \\
& CReM & rerank@4 & 13.83 & 31.83 & \best{99.58} & 78.00 & \best{0.00} & 23.33 & 0.25 & 0.695 \\
& ChatDrug-Turbo & ReDF C=2 & 36.75 & 19.67 & 68.75 & 20.00 & 2.67 & 16.42 & 31.92 & 0.417 \\
& MoleculeSTM & latent best-5 & 8.58 & 9.17 & 98.75 & 41.00 & 15.33 & 32.42 & 16.00 & 0.630 \\
& \method{} & top-1 & 75.17 & 75.00 & 90.00 & 20.42 & \best{0.00} & 6.92 & 4.67 & 0.558 \\
& \method{} & rerank@4 & \best{89.33} & \best{85.83} & 96.67 & 29.00 & \best{0.00} & \best{3.08} & 5.92 & 0.553 \\

\bottomrule
\end{tabular*}
\caption{
Multi-objective FLEX-EditBench results.
Each row is evaluated on \(N=1200\) prompts.
All values are percentages except Sim.
``Hit'' denotes standardized strict all-objective property success.
``Comp.'' denotes prompt-level complete-edit success; only
Hard-Scaffold additionally requires attachment-aware scaffold matching.
``Scaf.'' denotes attachment-aware scaffold matching in Hard-Scaffold
mode and Murcko scaffold retention in Flexible and No-Scaffold modes.
Arrows indicate the preferred direction.
``top-1'' denotes single-candidate generation without reward-based reranking;
for \method{}, top-1 uses deterministic greedy decoding.
\method{}, Gemini-3.5, and CReM use the same reranking key at \(K=4\).
CReM supplies up to four direct candidates.
ChatDrug-Turbo uses retrieval-enhanced feedback with \(C=2\), adapted for
\hard{} and \flex{}.
MoleculeSTM uses latent optimization with evaluator-selected best-of-5 over five lambda candidates; the exact lexicographic selection key is defined in Section~6.2.
Bold values indicate the best value within each mode block for metrics with a
preferred direction.
}
\label{tab:supp_multi_editbench}
\end{table}

\subsection{Per-Task Hard-Scaffold Single-Objective Results}

Tables~\ref{tab:supp_hard_single_task_hit}--\ref{tab:supp_no_scaffold_multi_task_hit}
report the fraction of outputs satisfying all property thresholds
specified in each prompt. A zero threshold requires improvement in
the requested direction. Hit in the aggregate tables uses fixed
strict thresholds. Comp.\ adds edit-quality checks to the prompt
requirements and, in \hard{}, also requires attachment-aware scaffold
matching. The general-purpose LLM columns in these six tables report
top-1 results.

In Table~\ref{tab:supp_hard_single_task_hit}, GRPO improves on SFT
in all 16 settings. For decreasing logP at \(\Delta=0.5\), success
rises from 29.20 to 93.81. Increasing QED at \(\Delta=0.1\) remains
the most difficult setting. \method{} and Gemini both reach 33.63
at top-1, and \method{} reaches 56.64 at rerank@4 and 69.91 at
rerank@16.

\begin{table}[t]
\centering
\footnotesize
\setlength{\tabcolsep}{2.6pt}
\renewcommand{\arraystretch}{0.96}

\begin{tabular*}{\textwidth}{@{\extracolsep{\fill}}L{2.15cm}C{0.55cm}C{0.55cm}*{5}{C{0.85cm}}@{}}
\toprule
\multicolumn{8}{l}{\textbf{Panel A: FLEX-Edit variants}} \\
\midrule
\hcell{Task} & \hcell{\(\Delta\)} & \hcell{N} &
\hcell{SFT} & \hcell{GRPO} & \hcell{r@4} & \hcell{r@8} & \hcell{r@16} \\
\midrule
101 logP\(\downarrow\) & 0 & 112 & 49.11 & 94.64 & 91.96 & 95.54 & 96.43 \\
101 logP\(\downarrow\) & 0.5 & 113 & 29.20 & 93.81 & 95.58 & 99.12 & 100.00 \\
102 logP\(\uparrow\) & 0 & 113 & 67.26 & 96.46 & 99.12 & 100.00 & 100.00 \\
102 logP\(\uparrow\) & 0.5 & 112 & 68.75 & 87.50 & 98.21 & 99.11 & 100.00 \\
103 QED\(\uparrow\) & 0 & 113 & 46.90 & 62.83 & 84.96 & 91.15 & 94.69 \\
103 QED\(\uparrow\) & 0.1 & 113 & 23.01 & 33.63 & 56.64 & 67.26 & 69.91 \\
104 QED\(\downarrow\) & 0 & 112 & 63.39 & 94.64 & 99.11 & 100.00 & 100.00 \\
104 QED\(\downarrow\) & 0.1 & 112 & 33.93 & 89.29 & 97.32 & 99.11 & 99.11 \\
105 TPSA\(\downarrow\) & 0 & 113 & 48.67 & 79.65 & 90.27 & 95.58 & 98.23 \\
105 TPSA\(\downarrow\) & 10 & 113 & 46.90 & 72.57 & 85.84 & 90.27 & 93.81 \\
106 TPSA\(\uparrow\) & 0 & 112 & 59.82 & 94.64 & 99.11 & 100.00 & 100.00 \\
106 TPSA\(\uparrow\) & 10 & 113 & 61.06 & 99.12 & 99.12 & 99.12 & 99.12 \\
107 HBA\(\uparrow\) & 0 & 112 & 64.29 & 97.32 & 100.00 & 100.00 & 100.00 \\
107 HBA\(\uparrow\) & 1 & 113 & 37.17 & 100.00 & 100.00 & 100.00 & 100.00 \\
108 HBD\(\uparrow\) & 0 & 112 & 61.61 & 98.21 & 100.00 & 100.00 & 100.00 \\
108 HBD\(\uparrow\) & 1 & 112 & 36.61 & 91.96 & 98.21 & 99.11 & 99.11 \\
\bottomrule
\end{tabular*}

\medskip

\begin{tabular*}{\textwidth}{@{\extracolsep{\fill}}L{2.15cm}C{0.55cm}C{0.55cm}*{4}{C{1.05cm}}@{}}
\toprule
\multicolumn{7}{l}{\textbf{Panel B: LLM baselines}} \\
\midrule
\hcell{Task} & \hcell{\(\Delta\)} & \hcell{N} &
\hcell{DeepSeek} & \hcell{GPT-5.5} & \hcell{Gemini} & \hcell{Claude} \\
\midrule
101 logP\(\downarrow\) & 0 & 112 & 36.61 & 91.96 & 83.04 & 81.25 \\
101 logP\(\downarrow\) & 0.5 & 113 & 21.24 & 67.26 & 73.45 & 64.60 \\
102 logP\(\uparrow\) & 0 & 113 & 38.05 & 95.58 & 93.81 & 92.04 \\
102 logP\(\uparrow\) & 0.5 & 112 & 33.04 & 62.50 & 77.68 & 58.04 \\
103 QED\(\uparrow\) & 0 & 113 & 7.08 & 65.49 & 52.21 & 58.41 \\
103 QED\(\uparrow\) & 0.1 & 113 & 5.31 & 27.43 & 33.63 & 28.32 \\
104 QED\(\downarrow\) & 0 & 112 & 24.11 & 84.82 & 66.07 & 62.50 \\
104 QED\(\downarrow\) & 0.1 & 112 & 3.57 & 74.11 & 64.29 & 50.89 \\
105 TPSA\(\downarrow\) & 0 & 113 & 39.82 & 77.88 & 73.45 & 62.83 \\
105 TPSA\(\downarrow\) & 10 & 113 & 41.59 & 74.34 & 70.80 & 69.03 \\
106 TPSA\(\uparrow\) & 0 & 112 & 46.43 & 95.54 & 85.71 & 89.29 \\
106 TPSA\(\uparrow\) & 10 & 113 & 41.59 & 91.15 & 91.15 & 84.07 \\
107 HBA\(\uparrow\) & 0 & 112 & 42.86 & 87.50 & 82.14 & 78.57 \\
107 HBA\(\uparrow\) & 1 & 113 & 12.39 & 6.19 & 49.56 & 20.35 \\
108 HBD\(\uparrow\) & 0 & 112 & 50.00 & 94.64 & 91.96 & 78.57 \\
108 HBD\(\uparrow\) & 1 & 112 & 1.79 & 9.82 & 41.07 & 11.61 \\
\bottomrule
\end{tabular*}

\caption{
Per-task prompt-threshold objective success for hard-scaffold single-objective FLEX-EditBench
tasks.
The table reports prompt-threshold objective success rather than the
standardized strict Hit metric, and does not include the additional
checks used by Comp.
The \(\Delta\) column gives the requested property-improvement threshold.
All values are percentages.
}
\label{tab:supp_hard_single_task_hit}
\end{table}

\subsection{Per-Task Hard-Scaffold Multi-Objective Results}

Table~\ref{tab:supp_hard_multi_task_hit} shows how success varies
with the direction of the second objective. At thresholds of 0.5
for logP and 10 for TPSA, GRPO top-1 achieves 93.07 when decreasing
logP and increasing TPSA (task~206), but only 8.91 when decreasing
both (task~205). Reranking raises success on task~205 to 25.74 at
\(K=4\) and 49.50 at \(K=16\). For decreasing logP and increasing
HBA at thresholds of 0.5 and 1, success rises from 21.00 after SFT
to 87.00 after GRPO and 96.00 at rerank@4.

\begin{table}[t]
\centering
\footnotesize
\setlength{\tabcolsep}{2.6pt}
\renewcommand{\arraystretch}{0.96}

\begin{tabular*}{\textwidth}{@{\extracolsep{\fill}}L{2.9cm}C{0.85cm}C{0.55cm}*{5}{C{0.85cm}}@{}}
\toprule
\multicolumn{8}{l}{\textbf{Panel A: FLEX-Edit variants}} \\
\midrule
\hcell{Task} & \hcell{\(\Delta\)} & \hcell{N} &
\hcell{SFT} & \hcell{GRPO} & \hcell{r@4} & \hcell{r@8} & \hcell{r@16} \\
\midrule
201 logP\(\downarrow\) + HBA\(\uparrow\) & 0-0 & 100 & 51.00 & 96.00 & 95.00 & 96.00 & 97.00 \\
201 logP\(\downarrow\) + HBA\(\uparrow\) & 0.5-1 & 100 & 21.00 & 87.00 & 96.00 & 96.00 & 99.00 \\
202 logP\(\uparrow\) + HBA\(\uparrow\) & 0-0 & 99 & 40.40 & 86.87 & 98.99 & 100.00 & 100.00 \\
202 logP\(\uparrow\) + HBA\(\uparrow\) & 0.5-1 & 100 & 10.00 & 62.00 & 91.00 & 95.00 & 99.00 \\
203 logP\(\downarrow\) + HBD\(\uparrow\) & 0-0 & 100 & 47.00 & 96.00 & 99.00 & 99.00 & 99.00 \\
203 logP\(\downarrow\) + HBD\(\uparrow\) & 0.5-1 & 100 & 17.00 & 92.00 & 96.00 & 98.00 & 100.00 \\
204 logP\(\uparrow\) + HBD\(\uparrow\) & 0-0 & 99 & 35.35 & 72.73 & 95.96 & 97.98 & 100.00 \\
204 logP\(\uparrow\) + HBD\(\uparrow\) & 0.5-1 & 100 & 8.00 & 45.00 & 72.00 & 93.00 & 95.00 \\
205 logP\(\downarrow\) + TPSA\(\downarrow\) & 0-0 & 100 & 21.00 & 31.00 & 53.00 & 63.00 & 73.00 \\
205 logP\(\downarrow\) + TPSA\(\downarrow\) & 0.5-10 & 101 & 5.94 & 8.91 & 25.74 & 36.63 & 49.50 \\
206 logP\(\downarrow\) + TPSA\(\uparrow\) & 0-0 & 100 & 51.00 & 98.00 & 99.00 & 99.00 & 99.00 \\
206 logP\(\downarrow\) + TPSA\(\uparrow\) & 0.5-10 & 101 & 34.65 & 93.07 & 98.02 & 98.02 & 99.01 \\
\bottomrule
\end{tabular*}

\medskip

\begin{tabular*}{\textwidth}{@{\extracolsep{\fill}}L{2.9cm}C{0.85cm}C{0.55cm}*{4}{C{1.05cm}}@{}}
\toprule
\multicolumn{7}{l}{\textbf{Panel B: LLM baselines}} \\
\midrule
\hcell{Task} & \hcell{\(\Delta\)} & \hcell{N} &
\hcell{DeepSeek} & \hcell{GPT-5.5} & \hcell{Gemini} & \hcell{Claude} \\
\midrule
201 logP\(\downarrow\) + HBA\(\uparrow\) & 0-0 & 100 & 45.00 & 86.00 & 72.00 & 71.00 \\
201 logP\(\downarrow\) + HBA\(\uparrow\) & 0.5-1 & 100 & 3.00 & 29.00 & 39.00 & 14.00 \\
202 logP\(\uparrow\) + HBA\(\uparrow\) & 0-0 & 99 & 9.09 & 44.44 & 51.52 & 51.52 \\
202 logP\(\uparrow\) + HBA\(\uparrow\) & 0.5-1 & 100 & 1.00 & 6.00 & 25.00 & 5.00 \\
203 logP\(\downarrow\) + HBD\(\uparrow\) & 0-0 & 100 & 45.00 & 91.00 & 84.00 & 74.00 \\
203 logP\(\downarrow\) + HBD\(\uparrow\) & 0.5-1 & 100 & 16.00 & 52.00 & 56.00 & 22.00 \\
204 logP\(\uparrow\) + HBD\(\uparrow\) & 0-0 & 99 & 1.01 & 19.19 & 42.42 & 14.14 \\
204 logP\(\uparrow\) + HBD\(\uparrow\) & 0.5-1 & 100 & 0.00 & 1.00 & 12.00 & 4.00 \\
205 logP\(\downarrow\) + TPSA\(\downarrow\) & 0-0 & 100 & 7.00 & 12.00 & 16.00 & 10.00 \\
205 logP\(\downarrow\) + TPSA\(\downarrow\) & 0.5-10 & 101 & 0.99 & 2.97 & 7.92 & 0.99 \\
206 logP\(\downarrow\) + TPSA\(\uparrow\) & 0-0 & 100 & 44.00 & 92.00 & 88.00 & 83.00 \\
206 logP\(\downarrow\) + TPSA\(\uparrow\) & 0.5-10 & 101 & 39.60 & 77.23 & 83.17 & 71.29 \\
\bottomrule
\end{tabular*}

\caption{
Per-task prompt-threshold objective success for hard-scaffold multi-objective FLEX-EditBench
tasks.
The table reports prompt-threshold objective success rather than the
standardized strict Hit metric, and does not include the additional
checks used by Comp.
For multi-objective tasks, the \(\Delta\) column gives the thresholds in the
same order as the objective names.
All values are percentages.
}
\label{tab:supp_hard_multi_task_hit}
\end{table}

\subsection{Per-Task Flexible-Scaffold Single-Objective Results}

In Table~\ref{tab:supp_flex_single_task_hit}, GRPO top-1 exceeds
the four general-purpose LLMs on all eight nonzero-threshold
settings. The margin varies by property. For increasing HBD at
\(\Delta=1\), \method{} reaches 91.96 compared with 33.04 for Gemini,
the strongest baseline on this row. For increasing QED at
\(\Delta=0.1\), \method{} scores 35.40 compared with 34.51 for
GPT-5.5. Among the 16 settings in this table, reranking yields the
largest gain on this QED task, raising success to 65.49 at
rerank@4 and 80.53 at rerank@16.

\begin{table}[t]
\centering
\footnotesize
\setlength{\tabcolsep}{2.6pt}
\renewcommand{\arraystretch}{0.96}

\begin{tabular*}{\textwidth}{@{\extracolsep{\fill}}L{2.15cm}C{0.55cm}C{0.55cm}*{5}{C{0.85cm}}@{}}
\toprule
\multicolumn{8}{l}{\textbf{Panel A: FLEX-Edit variants}} \\
\midrule
\hcell{Task} & \hcell{\(\Delta\)} & \hcell{N} &
\hcell{SFT} & \hcell{GRPO} & \hcell{r@4} & \hcell{r@8} & \hcell{r@16} \\
\midrule
101 logP\(\downarrow\) & 0 & 112 & 66.07 & 91.96 & 96.43 & 99.11 & 99.11 \\
101 logP\(\downarrow\) & 0.5 & 113 & 53.10 & 85.84 & 91.15 & 98.23 & 99.12 \\
102 logP\(\uparrow\) & 0 & 113 & 76.11 & 94.69 & 98.23 & 99.12 & 100.00 \\
102 logP\(\uparrow\) & 0.5 & 112 & 71.43 & 83.93 & 98.21 & 99.11 & 99.11 \\
103 QED\(\uparrow\) & 0 & 113 & 46.02 & 64.60 & 87.61 & 90.27 & 92.04 \\
103 QED\(\uparrow\) & 0.1 & 113 & 23.89 & 35.40 & 65.49 & 73.45 & 80.53 \\
104 QED\(\downarrow\) & 0 & 112 & 61.61 & 85.71 & 95.54 & 98.21 & 99.11 \\
104 QED\(\downarrow\) & 0.1 & 112 & 50.00 & 77.68 & 94.64 & 96.43 & 100.00 \\
105 TPSA\(\downarrow\) & 0 & 113 & 66.37 & 90.27 & 100.00 & 100.00 & 100.00 \\
105 TPSA\(\downarrow\) & 10 & 113 & 66.37 & 85.84 & 92.92 & 99.12 & 99.12 \\
106 TPSA\(\uparrow\) & 0 & 112 & 66.96 & 93.75 & 99.11 & 100.00 & 100.00 \\
106 TPSA\(\uparrow\) & 10 & 113 & 52.21 & 96.46 & 99.12 & 99.12 & 100.00 \\
107 HBA\(\uparrow\) & 0 & 112 & 69.64 & 95.54 & 99.11 & 100.00 & 100.00 \\
107 HBA\(\uparrow\) & 1 & 113 & 51.33 & 90.27 & 100.00 & 100.00 & 100.00 \\
108 HBD\(\uparrow\) & 0 & 112 & 75.00 & 98.21 & 100.00 & 100.00 & 100.00 \\
108 HBD\(\uparrow\) & 1 & 112 & 64.29 & 91.96 & 99.11 & 100.00 & 100.00 \\
\bottomrule
\end{tabular*}

\medskip

\begin{tabular*}{\textwidth}{@{\extracolsep{\fill}}L{2.15cm}C{0.55cm}C{0.55cm}*{4}{C{1.05cm}}@{}}
\toprule
\multicolumn{7}{l}{\textbf{Panel B: LLM baselines}} \\
\midrule
\hcell{Task} & \hcell{\(\Delta\)} & \hcell{N} &
\hcell{DeepSeek} & \hcell{GPT-5.5} & \hcell{Gemini} & \hcell{Claude} \\
\midrule
101 logP\(\downarrow\) & 0 & 112 & 35.71 & 93.75 & 92.86 & 73.21 \\
101 logP\(\downarrow\) & 0.5 & 113 & 20.35 & 66.37 & 72.57 & 55.75 \\
102 logP\(\uparrow\) & 0 & 113 & 46.90 & 95.58 & 95.58 & 86.73 \\
102 logP\(\uparrow\) & 0.5 & 112 & 32.14 & 51.79 & 83.04 & 58.93 \\
103 QED\(\uparrow\) & 0 & 113 & 13.27 & 65.49 & 62.83 & 59.29 \\
103 QED\(\uparrow\) & 0.1 & 113 & 6.19 & 34.51 & 30.97 & 29.20 \\
104 QED\(\downarrow\) & 0 & 112 & 19.64 & 70.54 & 74.11 & 69.64 \\
104 QED\(\downarrow\) & 0.1 & 112 & 4.46 & 59.82 & 62.50 & 33.04 \\
105 TPSA\(\downarrow\) & 0 & 113 & 46.90 & 84.96 & 84.96 & 64.60 \\
105 TPSA\(\downarrow\) & 10 & 113 & 41.59 & 84.96 & 72.57 & 59.29 \\
106 TPSA\(\uparrow\) & 0 & 112 & 50.89 & 91.07 & 86.61 & 88.39 \\
106 TPSA\(\uparrow\) & 10 & 113 & 53.10 & 91.15 & 93.81 & 92.04 \\
107 HBA\(\uparrow\) & 0 & 112 & 53.57 & 80.36 & 91.07 & 77.68 \\
107 HBA\(\uparrow\) & 1 & 113 & 7.08 & 0.88 & 63.72 & 11.50 \\
108 HBD\(\uparrow\) & 0 & 112 & 55.36 & 92.86 & 92.86 & 58.93 \\
108 HBD\(\uparrow\) & 1 & 112 & 0.89 & 1.79 & 33.04 & 3.57 \\
\bottomrule
\end{tabular*}

\caption{
Per-task prompt-threshold objective success for flexible-scaffold single-objective
FLEX-EditBench tasks.
The table reports prompt-threshold objective success rather than the
standardized strict Hit metric, and does not include the additional
checks used by Comp.
The \(\Delta\) column gives the requested property-improvement threshold.
All values are percentages.
}
\label{tab:supp_flex_single_task_hit}
\end{table}

\subsection{Per-Task Flexible-Scaffold Multi-Objective Results}

Table~\ref{tab:supp_flex_multi_task_hit} shows gains from GRPO over
SFT and from rerank@4 over GRPO top-1 in all 12 settings. For
decreasing both logP and TPSA at thresholds of 0.5 and 10, success
increases from 17.82 to 28.71 and then to 61.39. On the same
source--objective pairs in \hard{}, rerank@4 reaches 25.74.
For decreasing logP and increasing TPSA at the same thresholds,
the two modes are much closer, with 96.04 in \flex{} and 98.02
in \hard{}.

\begin{table}[t]
\centering
\footnotesize
\setlength{\tabcolsep}{2.6pt}
\renewcommand{\arraystretch}{0.96}

\begin{tabular*}{\textwidth}{@{\extracolsep{\fill}}L{2.9cm}C{0.85cm}C{0.55cm}*{5}{C{0.85cm}}@{}}
\toprule
\multicolumn{8}{l}{\textbf{Panel A: FLEX-Edit variants}} \\
\midrule
\hcell{Task} & \hcell{\(\Delta\)} & \hcell{N} &
\hcell{SFT} & \hcell{GRPO} & \hcell{r@4} & \hcell{r@8} & \hcell{r@16} \\
\midrule
201 logP\(\downarrow\) + HBA\(\uparrow\) & 0-0 & 100 & 56.00 & 93.00 & 96.00 & 99.00 & 100.00 \\
201 logP\(\downarrow\) + HBA\(\uparrow\) & 0.5-1 & 100 & 36.00 & 78.00 & 94.00 & 96.00 & 98.00 \\
202 logP\(\uparrow\) + HBA\(\uparrow\) & 0-0 & 99 & 73.74 & 85.86 & 97.98 & 100.00 & 100.00 \\
202 logP\(\uparrow\) + HBA\(\uparrow\) & 0.5-1 & 100 & 47.00 & 71.00 & 90.00 & 98.00 & 99.00 \\
203 logP\(\downarrow\) + HBD\(\uparrow\) & 0-0 & 100 & 66.00 & 92.00 & 95.00 & 99.00 & 100.00 \\
203 logP\(\downarrow\) + HBD\(\uparrow\) & 0.5-1 & 100 & 54.00 & 81.00 & 97.00 & 98.00 & 98.00 \\
204 logP\(\uparrow\) + HBD\(\uparrow\) & 0-0 & 99 & 59.60 & 83.84 & 97.98 & 98.99 & 100.00 \\
204 logP\(\uparrow\) + HBD\(\uparrow\) & 0.5-1 & 100 & 61.00 & 79.00 & 88.00 & 97.00 & 99.00 \\
205 logP\(\downarrow\) + TPSA\(\downarrow\) & 0-0 & 100 & 29.00 & 63.00 & 82.00 & 90.00 & 97.00 \\
205 logP\(\downarrow\) + TPSA\(\downarrow\) & 0.5-10 & 101 & 17.82 & 28.71 & 61.39 & 78.22 & 83.17 \\
206 logP\(\downarrow\) + TPSA\(\uparrow\) & 0-0 & 100 & 63.00 & 94.00 & 98.00 & 100.00 & 100.00 \\
206 logP\(\downarrow\) + TPSA\(\uparrow\) & 0.5-10 & 101 & 52.48 & 84.16 & 96.04 & 99.01 & 100.00 \\
\bottomrule
\end{tabular*}

\medskip

\begin{tabular*}{\textwidth}{@{\extracolsep{\fill}}L{2.9cm}C{0.85cm}C{0.55cm}*{4}{C{1.05cm}}@{}}
\toprule
\multicolumn{7}{l}{\textbf{Panel B: LLM baselines}} \\
\midrule
\hcell{Task} & \hcell{\(\Delta\)} & \hcell{N} &
\hcell{DeepSeek} & \hcell{GPT-5.5} & \hcell{Gemini} & \hcell{Claude} \\
\midrule
201 logP\(\downarrow\) + HBA\(\uparrow\) & 0-0 & 100 & 43.00 & 84.00 & 79.00 & 68.00 \\
201 logP\(\downarrow\) + HBA\(\uparrow\) & 0.5-1 & 100 & 0.00 & 10.00 & 34.00 & 6.00 \\
202 logP\(\uparrow\) + HBA\(\uparrow\) & 0-0 & 99 & 13.13 & 48.48 & 50.51 & 43.43 \\
202 logP\(\uparrow\) + HBA\(\uparrow\) & 0.5-1 & 100 & 0.00 & 3.00 & 14.00 & 6.00 \\
203 logP\(\downarrow\) + HBD\(\uparrow\) & 0-0 & 100 & 47.00 & 89.00 & 89.00 & 72.00 \\
203 logP\(\downarrow\) + HBD\(\uparrow\) & 0.5-1 & 100 & 4.00 & 34.00 & 38.00 & 6.00 \\
204 logP\(\uparrow\) + HBD\(\uparrow\) & 0-0 & 99 & 2.02 & 16.16 & 33.33 & 18.18 \\
204 logP\(\uparrow\) + HBD\(\uparrow\) & 0.5-1 & 100 & 0.00 & 0.00 & 6.00 & 5.00 \\
205 logP\(\downarrow\) + TPSA\(\downarrow\) & 0-0 & 100 & 4.00 & 16.00 & 13.00 & 10.00 \\
205 logP\(\downarrow\) + TPSA\(\downarrow\) & 0.5-10 & 101 & 0.00 & 3.96 & 5.94 & 0.00 \\
206 logP\(\downarrow\) + TPSA\(\uparrow\) & 0-0 & 100 & 45.00 & 91.00 & 87.00 & 76.00 \\
206 logP\(\downarrow\) + TPSA\(\uparrow\) & 0.5-10 & 101 & 31.68 & 76.24 & 76.24 & 62.38 \\
\bottomrule
\end{tabular*}

\caption{
Per-task prompt-threshold objective success for flexible-scaffold multi-objective
FLEX-EditBench tasks.
The table reports prompt-threshold objective success rather than the
standardized strict Hit metric, and does not include the additional
checks used by Comp.
For multi-objective tasks, the \(\Delta\) column gives the thresholds in the
same order as the objective names.
All values are percentages.
}
\label{tab:supp_flex_multi_task_hit}
\end{table}

\subsection{Per-Task No-Scaffold Single-Objective Results}

Table~\ref{tab:supp_no_scaffold_single_task_hit} includes the
specialized molecular editors evaluated on single-objective requests.
For decreasing logP at \(\Delta=0.5\), success increases from 57.52
after SFT to 82.30 after GRPO and 94.69 at rerank@4. Increasing QED
is an exception to the aggregate ranking. At \(\Delta=0.1\),
ChatDrug-Turbo achieves 70.80, ahead of \method{} at top-1 (39.82)
and rerank@4 (63.72). With larger candidate budgets, \method{}
reaches 75.22 at rerank@8 and 78.76 at rerank@16.

\begin{table}[t]
\centering
\footnotesize
\setlength{\tabcolsep}{1.6pt}
\renewcommand{\arraystretch}{0.96}

\begin{tabular*}{\textwidth}{@{\extracolsep{\fill}}L{1.7cm}C{0.1cm}C{0.55cm}*{5}{C{0.85cm}}@{}}
\toprule
\multicolumn{8}{l}{\textbf{Panel A: FLEX-Edit variants}} \\
\midrule
\hcell{Task} & \hcell{\(\Delta\)} & \hcell{N} &
\hcell{SFT} & \hcell{GRPO} & \hcell{r@4} & \hcell{r@8} & \hcell{r@16} \\
\midrule
101 logP\(\downarrow\) & 0 & 112 & 66.96 & 90.18 & 93.75 & 97.32 & 99.11 \\
101 logP\(\downarrow\) & 0.5 & 113 & 57.52 & 82.30 & 94.69 & 99.12 & 100.00 \\
102 logP\(\uparrow\) & 0 & 113 & 80.53 & 92.92 & 99.12 & 99.12 & 100.00 \\
102 logP\(\uparrow\) & 0.5 & 112 & 75.89 & 86.61 & 95.54 & 98.21 & 99.11 \\
103 QED\(\uparrow\) & 0 & 113 & 43.36 & 61.06 & 85.84 & 92.92 & 93.81 \\
103 QED\(\uparrow\) & 0.1 & 113 & 25.66 & 39.82 & 63.72 & 75.22 & 78.76 \\
104 QED\(\downarrow\) & 0 & 112 & 66.07 & 79.46 & 95.54 & 97.32 & 99.11 \\
104 QED\(\downarrow\) & 0.1 & 112 & 48.21 & 79.46 & 91.96 & 98.21 & 100.00 \\
105 TPSA\(\downarrow\) & 0 & 113 & 61.06 & 93.81 & 99.12 & 100.00 & 100.00 \\
105 TPSA\(\downarrow\) & 10 & 113 & 61.06 & 84.96 & 97.35 & 99.12 & 99.12 \\
106 TPSA\(\uparrow\) & 0 & 112 & 67.86 & 91.07 & 99.11 & 100.00 & 100.00 \\
106 TPSA\(\uparrow\) & 10 & 113 & 56.64 & 92.92 & 100.00 & 100.00 & 100.00 \\
107 HBA\(\uparrow\) & 0 & 112 & 68.75 & 91.96 & 99.11 & 100.00 & 100.00 \\
107 HBA\(\uparrow\) & 1 & 113 & 57.52 & 88.50 & 99.12 & 100.00 & 100.00 \\
108 HBD\(\uparrow\) & 0 & 112 & 75.89 & 98.21 & 100.00 & 100.00 & 100.00 \\
108 HBD\(\uparrow\) & 1 & 112 & 66.96 & 93.75 & 99.11 & 100.00 & 100.00 \\
\bottomrule
\end{tabular*}

\medskip

\begin{tabular*}{\textwidth}{@{\extracolsep{\fill}}L{1.7cm}C{0.1cm}C{0.55cm}*{8}{C{0.68cm}}@{}}
\toprule
\multicolumn{11}{l}{\textbf{Panel B: Baselines}} \\
\midrule
\hcell{Task} & \hcell{\(\Delta\)} & \hcell{N} &
\hcell{Deep\\Seek} & \hcell{GPT\\5.5} & \hcell{Gem.\\3.5} & \hcell{Clau.\\4.6} &
\hcell{Chat\\Drug} & \hcell{Mol\\STM} & \hcell{Mol\\LM} & \hcell{LD\\Mol} \\
\midrule
101 logP\(\downarrow\) & 0 & 112 & 50.89 & 95.54 & 91.07 & 70.54 & 70.54 & 62.50 & 52.68 & 47.32 \\
101 logP\(\downarrow\) & 0.5 & 113 & 30.09 & 65.49 & 62.83 & 52.21 & 51.33 & 51.33 & 54.87 & 24.78 \\
102 logP\(\uparrow\) & 0 & 113 & 64.60 & 98.23 & 98.23 & 85.84 & 80.53 & 61.06 & 7.08 & 56.64 \\
102 logP\(\uparrow\) & 0.5 & 112 & 30.36 & 52.68 & 67.86 & 49.11 & 72.32 & 38.39 & 9.82 & 53.57 \\
103 QED\(\uparrow\) & 0 & 113 & 26.55 & 68.14 & 62.83 & 55.75 & 86.73 & 54.87 & 3.54 & 31.86 \\
103 QED\(\uparrow\) & 0.1 & 113 & 10.62 & 41.59 & 35.40 & 31.86 & 70.80 & 40.71 & 1.77 & 13.27 \\
104 QED\(\downarrow\) & 0 & 112 & 33.93 & 75.00 & 81.25 & 69.64 & 82.14 & 58.04 & 50.00 & 50.89 \\
104 QED\(\downarrow\) & 0.1 & 112 & 7.14 & 61.61 & 51.79 & 33.93 & 65.18 & 35.71 & 41.07 & 34.82 \\
105 TPSA\(\downarrow\) & 0 & 113 & 51.33 & 91.15 & 91.15 & 76.11 & 82.30 & 78.76 & 18.58 & 47.79 \\
105 TPSA\(\downarrow\) & 10 & 113 & 46.02 & 82.30 & 82.30 & 65.49 & 78.76 & 62.83 & 14.16 & 32.74 \\
106 TPSA\(\uparrow\) & 0 & 112 & 66.96 & 94.64 & 98.21 & 95.54 & 75.00 & 31.25 & 44.64 & 38.39 \\
106 TPSA\(\uparrow\) & 10 & 113 & 69.03 & 92.92 & 96.46 & 92.04 & 65.49 & 27.43 & 39.82 & 18.58 \\
107 HBA\(\uparrow\) & 0 & 112 & 64.29 & 85.71 & 83.04 & 81.25 & 65.18 & 37.50 & 33.04 & 30.36 \\
107 HBA\(\uparrow\) & 1 & 113 & 9.73 & 3.54 & 52.21 & 24.78 & 53.10 & 13.27 & 31.86 & 9.73 \\
108 HBD\(\uparrow\) & 0 & 112 & 65.18 & 91.07 & 85.71 & 44.64 & 66.07 & 28.57 & 26.79 & 18.75 \\
108 HBD\(\uparrow\) & 1 & 112 & 1.79 & 2.68 & 18.75 & 0.89 & 41.07 & 5.36 & 17.86 & 5.36 \\
\bottomrule
\end{tabular*}

\caption{
Per-task prompt-threshold objective success for no-scaffold single-objective FLEX-EditBench
tasks.
The table reports prompt-threshold objective success rather than the
standardized strict Hit metric, and does not include the additional
checks used by Comp.
All values are percentages.
}
\label{tab:supp_no_scaffold_single_task_hit}
\end{table}

\subsection{Per-Task No-Scaffold Multi-Objective Results}

In Table~\ref{tab:supp_no_scaffold_multi_task_hit}, GRPO top-1
outperforms all listed baselines on each of the six nonzero-threshold
settings. For decreasing logP and increasing HBA at thresholds of
0.5 and 1, success rises from 41.00 after SFT to 79.00 after GRPO
and 96.00 at rerank@4. Among the 12 two-objective settings,
decreasing both logP and TPSA at thresholds of 0.5 and 10 yields
the lowest GRPO top-1 success rate in each mode.
In \noscaf{}, success on this task rises from 33.66 at
top-1 to 60.40 at rerank@4 and 89.11 at rerank@16.

Across Tables~\ref{tab:supp_hard_single_task_hit}--\ref{tab:supp_no_scaffold_multi_task_hit},
GRPO top-1 improves on SFT in all 84 combinations of mode, task
and threshold. Compared with GRPO top-1, rerank@4 increases
prompt-level property success in 80 settings, leaves it unchanged
in two and reduces it in two.

\begin{table}[t]
\centering
\footnotesize
\setlength{\tabcolsep}{2.6pt}
\renewcommand{\arraystretch}{0.96}

\begin{tabular*}{\textwidth}{@{\extracolsep{\fill}}L{2.9cm}C{0.9cm}C{0.55cm}*{5}{C{0.85cm}}@{}}
\toprule
\multicolumn{8}{l}{\textbf{Panel A: FLEX-Edit variants}} \\
\midrule
\hcell{Task} & \hcell{\(\Delta\)} & \hcell{N} &
\hcell{SFT} & \hcell{GRPO} & \hcell{r@4} & \hcell{r@8} & \hcell{r@16} \\
\midrule
201 logP\(\downarrow\) + HBA\(\uparrow\) & 0-0 & 100 & 61.00 & 87.00 & 94.00 & 100.00 & 100.00 \\
201 logP\(\downarrow\) + HBA\(\uparrow\) & 0.5-1 & 100 & 41.00 & 79.00 & 96.00 & 98.00 & 98.00 \\
202 logP\(\uparrow\) + HBA\(\uparrow\) & 0-0 & 99 & 71.72 & 84.85 & 94.95 & 100.00 & 100.00 \\
202 logP\(\uparrow\) + HBA\(\uparrow\) & 0.5-1 & 100 & 50.00 & 71.00 & 89.00 & 96.00 & 97.00 \\
203 logP\(\downarrow\) + HBD\(\uparrow\) & 0-0 & 100 & 63.00 & 93.00 & 97.00 & 98.00 & 99.00 \\
203 logP\(\downarrow\) + HBD\(\uparrow\) & 0.5-1 & 100 & 57.00 & 89.00 & 97.00 & 98.00 & 98.00 \\
204 logP\(\uparrow\) + HBD\(\uparrow\) & 0-0 & 99 & 51.52 & 85.86 & 97.98 & 98.99 & 98.99 \\
204 logP\(\uparrow\) + HBD\(\uparrow\) & 0.5-1 & 100 & 59.00 & 74.00 & 93.00 & 98.00 & 99.00 \\
205 logP\(\downarrow\) + TPSA\(\downarrow\) & 0-0 & 100 & 28.00 & 70.00 & 80.00 & 90.00 & 97.00 \\
205 logP\(\downarrow\) + TPSA\(\downarrow\) & 0.5-10 & 101 & 16.83 & 33.66 & 60.40 & 75.25 & 89.11 \\
206 logP\(\downarrow\) + TPSA\(\uparrow\) & 0-0 & 100 & 63.00 & 94.00 & 99.00 & 100.00 & 100.00 \\
206 logP\(\downarrow\) + TPSA\(\uparrow\) & 0.5-10 & 101 & 57.43 & 86.14 & 96.04 & 96.04 & 100.00 \\
\bottomrule
\end{tabular*}

\medskip

\begin{tabular*}{\textwidth}{@{\extracolsep{\fill}}L{2.9cm}C{0.9cm}C{0.55cm}*{6}{C{0.82cm}}@{}}
\toprule
\multicolumn{9}{l}{\textbf{Panel B: Baselines}} \\
\midrule
\hcell{Task} & \hcell{\(\Delta\)} & \hcell{N} &
\hcell{Deep\\Seek} & \hcell{GPT\\5.5} & \hcell{Gem.\\3.5} & \hcell{Clau.\\4.6} &
\hcell{Chat\\Drug} & \hcell{Mol\\STM} \\
\midrule
201 logP\(\downarrow\) + HBA\(\uparrow\) & 0-0 & 100 & 60.00 & 79.00 & 84.00 & 66.00 & 62.00 & 16.00 \\
201 logP\(\downarrow\) + HBA\(\uparrow\) & 0.5-1 & 100 & 2.00 & 11.00 & 29.00 & 20.00 & 44.00 & 7.00 \\
202 logP\(\uparrow\) + HBA\(\uparrow\) & 0-0 & 99 & 16.16 & 60.61 & 66.67 & 54.55 & 39.39 & 10.10 \\
202 logP\(\uparrow\) + HBA\(\uparrow\) & 0.5-1 & 100 & 0.00 & 5.00 & 20.00 & 8.00 & 30.00 & 3.00 \\
203 logP\(\downarrow\) + HBD\(\uparrow\) & 0-0 & 100 & 57.00 & 94.00 & 89.00 & 62.00 & 67.00 & 11.00 \\
203 logP\(\downarrow\) + HBD\(\uparrow\) & 0.5-1 & 100 & 0.00 & 29.00 & 26.00 & 5.00 & 51.00 & 1.00 \\
204 logP\(\uparrow\) + HBD\(\uparrow\) & 0-0 & 99 & 3.03 & 21.21 & 33.33 & 24.24 & 28.28 & 18.18 \\
204 logP\(\uparrow\) + HBD\(\uparrow\) & 0.5-1 & 100 & 0.00 & 0.00 & 3.00 & 10.00 & 16.00 & 6.00 \\
205 logP\(\downarrow\) + TPSA\(\downarrow\) & 0-0 & 100 & 7.00 & 24.00 & 13.00 & 4.00 & 38.00 & 28.00 \\
205 logP\(\downarrow\) + TPSA\(\downarrow\) & 0.5-10 & 101 & 0.00 & 5.94 & 5.94 & 0.00 & 23.76 & 17.82 \\
206 logP\(\downarrow\) + TPSA\(\uparrow\) & 0-0 & 100 & 64.00 & 90.00 & 95.00 & 92.00 & 71.00 & 33.00 \\
206 logP\(\downarrow\) + TPSA\(\uparrow\) & 0.5-10 & 101 & 25.74 & 66.34 & 74.26 & 72.28 & 47.52 & 29.70 \\
\bottomrule
\end{tabular*}

\caption{
Per-task prompt-threshold objective success for no-scaffold multi-objective FLEX-EditBench
tasks.
The table reports prompt-threshold objective success rather than the
standardized strict Hit metric, and does not include the additional
checks used by Comp.
For multi-objective tasks, the \(\Delta\) column gives the thresholds in the
same order as the objective names.
All values are percentages.
}
\label{tab:supp_no_scaffold_multi_task_hit}
\end{table}

\subsection{External Single-Objective No-Scaffold Evaluation}

Table~\ref{tab:single_objective_main} reports results on the external
MoleculeSTM-style no-scaffold benchmark. We evaluate each of eight
single-objective tasks at two thresholds. At \(\Delta=0\), the mean
hit ratio rises from 93.44 at top-1 to 98.02 at rerank@4. At the
nonzero thresholds, it rises from 87.69 to 92.94.

\method{} rerank@4 achieves the highest hit ratio in all 16 settings.
Increasing QED by more than 0.1 remains the most difficult setting
for \method{}. Its hit ratio rises from 33.00 at top-1 to 46.17
at rerank@4, compared with 34.09 for MultiMol, the strongest
baseline on this task.

\begin{table*}[t]
\centering
\small
\setlength{\tabcolsep}{1.2pt}
\begin{tabular*}{\textwidth}{@{\extracolsep{\fill}}L{2.5cm}C{0.40cm}*{5}{C{2.05cm}}C{1.80cm}C{1.0cm}C{1.9cm}@{}}
\toprule
\multirow{3}{=}{\centering\arraybackslash\textbf{Instruction Template}} &
\multirow{3}{=}{\centering\arraybackslash\textbf{$\Delta$}} &
\multicolumn{6}{c}{\textbf{Baselines}} &
\multicolumn{2}{c}{\textbf{Ours}} \\
\cmidrule(lr){3-8} \cmidrule(lr){9-10}
& &
\textbf{MolSTM-S} &
\textbf{MolSTM-G} &
\textbf{MolLM} &
\textbf{LDMol} &
\textbf{ChatDrug} &
\textbf{MultiMol} &
\textbf{\methodtopone} &
\textbf{\methodrerank} \\
\midrule

\multirow{2}{=}{Increase logP.}
& 0
& \pmv{52.71}{1.67} & \pmv{64.79}{2.76} & \pmv{11.67}{0.62} & \pmv{56.83}{1.43} & \pmv{96.86}{1.10} & 94.51 & 99 & \pmv{99.67}{0.29} \\
& 0.5
& \pmv{30.47}{3.26} & \pmv{47.09}{3.42} & \pmv{5.67}{0.62} & \pmv{49.00}{0.71} & \pmv{70.08}{3.44} & 88.28 & 98 & \pmv{99.83}{0.29} \\
\midrule

\multirow{2}{=}{Decrease logP.}
& 0
& \pmv{61.87}{2.67} & \pmv{67.86}{3.46} & \pmv{51.50}{2.68} & \pmv{51.50}{1.47} & \pmv{94.13}{1.04} & 91.37 & 97.5 & \pmv{99.67}{0.29} \\
& 0.5
& \pmv{49.02}{1.84} & \pmv{54.44}{3.99} & \pmv{46.67}{1.03} & \pmv{32.17}{1.65} & \pmv{88.67}{0.95} & 82.01 & 95 & \pmv{99.67}{0.29} \\
\midrule

\multirow{2}{=}{Increase QED.}
& 0
& \pmv{36.52}{2.46} & \pmv{39.97}{4.32} & \pmv{2.83}{0.24} & \pmv{22.50}{2.04} & \pmv{48.65}{3.39} & 69.75 & 66.5 & \pmv{85.33}{1.04} \\
& 0.1
& \pmv{8.81}{0.82} & \pmv{14.06}{3.18} & \pmv{0.17}{0.24} & \pmv{4.67}{1.25} & \pmv{21.33}{3.39} & 34.09 & 33 & \pmv{46.17}{3.33} \\
\midrule

\multirow{2}{=}{Decrease QED.}
& 0
& \pmv{58.59}{1.01} & \pmv{77.62}{2.80} & \pmv{53.33}{0.62} & \pmv{63.17}{1.70} & \pmv{92.13}{1.29} & 82.38 & 96.5 & \pmv{99.83}{0.29} \\
& 0.1
& \pmv{37.56}{1.76} & \pmv{54.22}{3.12} & \pmv{48.83}{2.46} & \pmv{38.67}{3.06} & \pmv{85.83}{1.76} & 58.81 & 92.5 & \pmv{99.17}{0.29} \\
\midrule

\multirow{2}{=}{Increase TPSA.}
& 0
& \pmv{34.13}{0.59} & \pmv{31.76}{0.97} & \pmv{47.33}{0.85} & \pmv{39.17}{4.11} & \pmv{77.35}{1.98} & 96.88 & 98 & \pmv{100.00}{0.00} \\
& 10
& \pmv{26.48}{0.97} & \pmv{19.76}{1.31} & \pmv{42.00}{1.78} & \pmv{26.00}{1.78} & \pmv{66.69}{2.74} & 91.59 & 97 & \pmv{99.83}{0.29} \\
\midrule

\multirow{2}{=}{Decrease TPSA.}
& 0
& \pmv{57.74}{0.60} & \pmv{59.84}{0.78} & \pmv{13.67}{0.62} & \pmv{35.50}{0.82} & \pmv{84.21}{4.07} & 76.68 & 96 & \pmv{99.67}{0.29} \\
& 10
& \pmv{47.51}{1.88} & \pmv{50.42}{2.73} & \pmv{9.33}{1.03} & \pmv{26.00}{3.34} & \pmv{79.91}{1.25} & 60.34 & 95.5 & \pmv{99.00}{0.50} \\
\midrule

\multirow{2}{=}{Increase HBA.}
& 0
& \pmv{54.01}{5.26} & \pmv{37.35}{0.79} & \pmv{38.33}{0.85} & \pmv{41.33}{0.62} & \pmv{95.35}{0.62} & 99.28 & 95 & \pmv{100.00}{0.00} \\
& 1
& \pmv{27.33}{2.62} & \pmv{16.13}{2.87} & \pmv{29.00}{1.78} & \pmv{17.17}{0.85} & \pmv{72.60}{2.51} & 95.91 & 93 & \pmv{99.83}{0.29} \\
\midrule

\multirow{2}{=}{Increase HBD.}
& 0
& \pmv{28.55}{0.76} & \pmv{60.97}{5.09} & \pmv{36.83}{0.62} & \pmv{29.00}{1.08} & \pmv{96.54}{1.31} & 99.04 & 99 & \pmv{100.00}{0.00} \\
& 1
& \pmv{7.69}{0.56} & \pmv{32.35}{2.57} & \pmv{24.67}{0.24} & \pmv{7.83}{1.31} & \pmv{76.43}{3.32} & 96.15 & 97.5 & \pmv{100.00}{0.00} \\

\bottomrule
\end{tabular*}
\caption{
Single-objective comparison on the external MoleculeSTM-style no-scaffold
evaluation.
Each instruction is evaluated under a loose directional setting with
\(\Delta=0\) and a stricter nonzero-threshold setting.
All values are property hit ratios in percentages.
MolSTM-S and MolSTM-G denote MoleculeSTM with SMILES and graph inputs,
respectively.
\(\pm\) indicates standard deviation over repeated runs where available;
entries without \(\pm\) are single reported or single-run values.
}
\label{tab:single_objective_main}
\end{table*}

\subsection{External Multi-Objective No-Scaffold Evaluation}

Table~\ref{tab:multi_objective_main} reports the external MoleculeSTM-style
no-scaffold multi-objective results. In this setting, a prediction is counted as
successful only when all requested property objectives are satisfied
simultaneously, making the task more stringent than the single-objective
evaluation. Each instruction is evaluated under a loose directional setting
with \(\Delta=0/0\) and a stricter nonzero-threshold setting such as
\(\Delta=0.5/1\) or \(\Delta=0.5/10\).

\method{} rerank@4 achieves the best result on every multi-objective row.
The gains are especially large on difficult strict-threshold settings. For
example, on increasing both logP and HBA with \(\Delta=0.5/1\), rerank@4 reaches
95.83, compared with 34.19 for MultiMol and 24.92 for ChatDrug. On the
logP-decrease/TPSA-decrease task with \(\Delta=0.5/10\), which is the hardest
row in the table, rerank@4 reaches 79.00, still substantially above the strongest
baseline. These results indicate that reward-based selection is particularly
useful when multiple property changes must be satisfied jointly.

Top-1 \method{} is also competitive in most settings, although reranking is more
robust for strict multi-objective tasks. Overall, the external multi-objective
results show that the no-scaffold version of \method{} transfers well to the
property-first protocol used by prior molecular editing baselines.

\begin{table*}[t]
\centering
\small
\setlength{\tabcolsep}{1.2pt}
\begin{tabular*}{\textwidth}{@{\extracolsep{\fill}}L{5.4cm}C{1cm}*{3}{C{2.05cm}}C{1.6cm}C{1.0cm}C{2.0cm}@{}}
\toprule
\multirow{3}{=}{\centering\arraybackslash\textbf{Instruction Template}} &
\multirow{3}{*}{\textbf{$\Delta$}} &
\multicolumn{4}{c}{\textbf{Baselines}} &
\multicolumn{2}{c}{\textbf{Ours}} \\
\cmidrule(lr){3-6} \cmidrule(lr){7-8}
& &
\textbf{MolSTM-S} &
\textbf{MolSTM-G} &
\textbf{ChatDrug} &
\textbf{MultiMol} &
\textbf{\methodtopone} &
\textbf{\methodrerank} \\
\midrule

\multirow{2}{=}{Decrease logP and increase HBA.}
& 0/0
& \pmv{27.87}{3.86} & \pmv{27.43}{3.41} & \pmv{79.62}{0.64} & 90.63 & 94.5 & \pmv{99.83}{0.29} \\
& 0.5/1
& \pmv{8.80}{0.04} & \pmv{11.10}{1.80} & \pmv{49.64}{2.66} & 86.54 & 83 & \pmv{99.83}{0.29} \\
\midrule

\multirow{2}{=}{Increase logP and increase HBA.}
& 0/0
& \pmv{8.55}{2.75} & \pmv{8.21}{0.81} & \pmv{51.39}{3.79} & 58.35 & 90.5 & \pmv{98.50}{0.00} \\
& 0.5/1
& \pmv{2.93}{0.30} & \pmv{0.00}{0.00} & \pmv{24.92}{4.85} & 34.19 & 90.5 & \pmv{95.83}{0.76} \\
\midrule

\multirow{2}{=}{Decrease logP and increase HBD.}
& 0/0
& \pmv{33.51}{4.08} & \pmv{49.23}{1.71} & \pmv{89.34}{0.96} & 95.81 & 97.5 & \pmv{99.67}{0.29} \\
& 0.5/1
& \pmv{9.98}{1.03} & \pmv{23.94}{1.09} & \pmv{53.64}{5.81} & 89.66 & 95.5 & \pmv{99.33}{0.29} \\
\midrule

\multirow{2}{=}{Increase logP and increase HBD.}
& 0/0
& \pmv{17.03}{2.75} & \pmv{14.42}{3.43} & \pmv{39.90}{3.86} & 51.87 & 98.5 & \pmv{99.83}{0.29} \\
& 0.5/1
& \pmv{2.59}{1.14} & \pmv{3.84}{0.71} & \pmv{24.19}{2.19} & 28.68 & 93.5 & \pmv{99.67}{0.29} \\
\midrule

\multirow{2}{=}{Decrease logP and decrease TPSA.}
& 0/0
& \pmv{35.69}{3.19} & \pmv{39.74}{2.26} & \pmv{56.40}{4.15} & 29.26 & 80 & \pmv{95.50}{0.87} \\
& 0.5/10
& \pmv{19.15}{0.73} & \pmv{22.66}{1.90} & \pmv{39.22}{0.23} & 11.27 & 56 & \pmv{79.00}{0.50} \\
\midrule

\multirow{2}{=}{Decrease logP and increase TPSA.}
& 0/0
& \pmv{44.35}{0.68} & \pmv{30.87}{0.62} & \pmv{65.33}{2.16} & 83.97 & 97 & \pmv{99.83}{0.29} \\
& 0.5/10
& \pmv{28.67}{2.22} & \pmv{20.06}{1.26} & \pmv{52.90}{2.23} & 66.03 & 96.5 & \pmv{99.83}{0.29} \\

\bottomrule
\end{tabular*}
\caption{
Multi-objective comparison on the external MoleculeSTM-style no-scaffold
evaluation.
Each instruction requires simultaneous satisfaction of two property objectives.
The \(\Delta\) column gives the two thresholds in the same order as the
instruction template; for example, \(0.5/1\) denotes a logP threshold of \(0.5\)
and an HBA or HBD threshold of \(1\).
All values are all-objective hit ratios in percentages.
MolSTM-S and MolSTM-G denote MoleculeSTM with SMILES and graph inputs,
respectively.
\(\pm\) indicates standard deviation over repeated runs where available;
entries without \(\pm\) are single reported or single-run values.
}
\label{tab:multi_objective_main}
\end{table*}

\subsection{External Module-Wise and Reranking Results}
Table~\ref{tab:supp_external_module_results} reports per-task module-wise
results of \method{} on the external no-scaffold benchmark. We compare the SFT
model, the GRPO top-1 model, and reward-based reranking with different candidate
budgets. Across all tasks, GRPO substantially improves over SFT, increasing the
overall mean hit ratio from 72.16 to 90.07. This shows that online reward
optimization improves direct single-candidate generation.

Reward-based reranking further improves performance as the candidate budget
increases. The overall mean rises from 96.23 at rerank@4 to 97.57 at rerank@8
and 98.15 at rerank@16. The gain is especially clear on more difficult strict
tasks. For example, on task 205 with \(\Delta=0.5\text{-}10\), SFT reaches only
32.50 and GRPO top-1 reaches 56.00, while rerank@4 improves to 79.00 and
rerank@16 reaches 96.83. QED-increase with \(\Delta=0.1\) remains one of the
harder single-objective settings, but reranking still gives consistent
improvements over both SFT and GRPO top-1.

Overall, these results support two conclusions: first, GRPO improves the base
editing policy itself; second, reward-based reranking provides an additional
and bounded candidate-budget improvement, particularly for stricter and
multi-objective property-editing tasks.

\begin{table}[t]
\centering
\footnotesize
\setlength{\tabcolsep}{3.0pt}
\renewcommand{\arraystretch}{0.92}
\begin{tabular*}{\textwidth}{@{\extracolsep{\fill}}L{2.0cm}C{2.5cm}C{1.0cm}C{2.5cm}C{1.65cm}C{1.75cm}C{1.9cm}@{}}
\toprule
\textbf{Task} & \textbf{Objective} & \textbf{SFT} & \textbf{GRPO top-1} & \textbf{rerank@4} & \textbf{rerank@8} & \textbf{rerank@16} \\
\midrule

101 \(\Delta0\) & logP\(\downarrow\) & 77.00 & 97.50 & \pmv{99.67}{0.29} & \pmv{100.00}{0.00} & \pmv{100.00}{0.00} \\
101 \(\Delta0.5\) & logP\(\downarrow\) & 73.50 & 95.00 & \pmv{99.67}{0.29} & \pmv{100.00}{0.00} & \pmv{100.00}{0.00} \\
102 \(\Delta0\) & logP\(\uparrow\) & 86.00 & 99.00 & \pmv{99.67}{0.29} & \pmv{99.83}{0.29} & \pmv{99.83}{0.29} \\
102 \(\Delta0.5\) & logP\(\uparrow\) & 87.50 & 98.00 & \pmv{99.83}{0.29} & \pmv{99.83}{0.29} & \pmv{99.83}{0.29} \\
103 \(\Delta0\) & QED\(\uparrow\) & 57.50 & 66.50 & \pmv{85.33}{1.04} & \pmv{92.00}{1.32} & \pmv{95.83}{1.26} \\
103 \(\Delta0.1\) & QED\(\uparrow\) & 26.00 & 33.00 & \pmv{46.17}{3.33} & \pmv{52.83}{2.93} & \pmv{56.17}{1.76} \\
104 \(\Delta0\) & QED\(\downarrow\) & 78.00 & 96.50 & \pmv{99.83}{0.29} & \pmv{99.83}{0.29} & \pmv{100.00}{0.00} \\
104 \(\Delta0.1\) & QED\(\downarrow\) & 72.00 & 92.50 & \pmv{99.17}{0.29} & \pmv{99.67}{0.58} & \pmv{100.00}{0.00} \\
105 \(\Delta0\) & TPSA\(\downarrow\) & 80.00 & 96.00 & \pmv{99.67}{0.29} & \pmv{99.83}{0.29} & \pmv{100.00}{0.00} \\
105 \(\Delta10\) & TPSA\(\downarrow\) & 78.50 & 95.50 & \pmv{99.00}{0.50} & \pmv{99.50}{0.00} & \pmv{99.67}{0.29} \\
106 \(\Delta0\) & TPSA\(\uparrow\) & 71.50 & 98.00 & \pmv{100.00}{0.00} & \pmv{100.00}{0.00} & \pmv{100.00}{0.00} \\
106 \(\Delta10\) & TPSA\(\uparrow\) & 65.50 & 97.00 & \pmv{99.83}{0.29} & \pmv{100.00}{0.00} & \pmv{100.00}{0.00} \\
107 \(\Delta0\) & HBA\(\uparrow\) & 72.50 & 95.00 & \pmv{100.00}{0.00} & \pmv{100.00}{0.00} & \pmv{100.00}{0.00} \\
107 \(\Delta1\) & HBA\(\uparrow\) & 72.00 & 93.00 & \pmv{99.83}{0.29} & \pmv{99.83}{0.29} & \pmv{100.00}{0.00} \\
108 \(\Delta0\) & HBD\(\uparrow\) & 92.50 & 99.00 & \pmv{100.00}{0.00} & \pmv{100.00}{0.00} & \pmv{100.00}{0.00} \\
108 \(\Delta1\) & HBD\(\uparrow\) & 91.50 & 97.50 & \pmv{100.00}{0.00} & \pmv{100.00}{0.00} & \pmv{100.00}{0.00} \\
\midrule

201 \(\Delta0\text{-}0\) & logP\(\downarrow\) + HBA\(\uparrow\) & 76.00 & 94.50 & \pmv{99.83}{0.29} & \pmv{100.00}{0.00} & \pmv{100.00}{0.00} \\
201 \(\Delta0.5\text{-}1\) & logP\(\downarrow\) + HBA\(\uparrow\) & 59.50 & 83.00 & \pmv{99.83}{0.29} & \pmv{100.00}{0.00} & \pmv{100.00}{0.00} \\
202 \(\Delta0\text{-}0\) & logP\(\uparrow\) + HBA\(\uparrow\) & 66.50 & 90.50 & \pmv{98.50}{0.00} & \pmv{99.83}{0.29} & \pmv{100.00}{0.00} \\
202 \(\Delta0.5\text{-}1\) & logP\(\uparrow\) + HBA\(\uparrow\) & 68.50 & 90.50 & \pmv{95.83}{0.76} & \pmv{100.00}{0.00} & \pmv{100.00}{0.00} \\
203 \(\Delta0\text{-}0\) & logP\(\downarrow\) + HBD\(\uparrow\) & 92.00 & 97.50 & \pmv{99.67}{0.29} & \pmv{100.00}{0.00} & \pmv{100.00}{0.00} \\
203 \(\Delta0.5\text{-}1\) & logP\(\downarrow\) + HBD\(\uparrow\) & 84.00 & 95.50 & \pmv{99.33}{0.29} & \pmv{99.83}{0.29} & \pmv{100.00}{0.00} \\
204 \(\Delta0\text{-}0\) & logP\(\uparrow\) + HBD\(\uparrow\) & 89.50 & 98.50 & \pmv{99.83}{0.29} & \pmv{100.00}{0.00} & \pmv{100.00}{0.00} \\
204 \(\Delta0.5\text{-}1\) & logP\(\uparrow\) + HBD\(\uparrow\) & 89.00 & 93.50 & \pmv{99.67}{0.29} & \pmv{100.00}{0.00} & \pmv{100.00}{0.00} \\
205 \(\Delta0\text{-}0\) & logP\(\downarrow\) + TPSA\(\downarrow\) & 46.50 & 80.00 & \pmv{95.50}{0.87} & \pmv{98.83}{0.58} & \pmv{100.00}{0.00} \\
205 \(\Delta0.5\text{-}10\) & logP\(\downarrow\) + TPSA\(\downarrow\) & 32.50 & 56.00 & \pmv{79.00}{0.50} & \pmv{90.33}{1.04} & \pmv{96.83}{1.76} \\
206 \(\Delta0\text{-}0\) & logP\(\downarrow\) + TPSA\(\uparrow\) & 69.00 & 97.00 & \pmv{99.83}{0.29} & \pmv{100.00}{0.00} & \pmv{100.00}{0.00} \\
206 \(\Delta0.5\text{-}10\) & logP\(\downarrow\) + TPSA\(\uparrow\) & 66.00 & 96.50 & \pmv{99.83}{0.29} & \pmv{100.00}{0.00} & \pmv{100.00}{0.00} \\
\midrule

\textbf{Single mean} & -- & 73.84 & 90.56 & \pmv{95.48}{0.20} & \pmv{96.45}{0.12} & \pmv{96.96}{0.04} \\
\textbf{Multi mean} & -- & 69.92 & 89.42 & \pmv{97.22}{0.13} & \pmv{99.07}{0.16} & \pmv{99.74}{0.15} \\
\textbf{All mean} & -- & 72.16 & 90.07 & \pmv{96.23}{0.08} & \pmv{97.57}{0.11} & \pmv{98.15}{0.04} \\

\bottomrule
\end{tabular*}
\caption{
Per-task module-wise results of \method{} on the external MoleculeSTM-style
no-scaffold benchmark.
Tasks 101--108 are single-objective tasks and tasks 201--206 are
multi-objective tasks.
The \(\Delta\) field denotes the property-improvement threshold; for
multi-objective tasks, the two thresholds are listed in the same order as the
objective names.
SFT and GRPO top-1 report single-candidate generation, whereas
rerank@\(K\) selects among \(K\) sampled candidates using the
deterministic lexicographic key in Eq.~\ref{eq:app_rerank_key}.
All values are hit ratios in percentages. For rerank@\(K\),
\(\pm\) denotes the sample standard deviation across three inference
runs of the same checkpoint. For summary rows, task scores are
averaged within each run before computing the mean and standard
deviation across runs.
}
\label{tab:supp_external_module_results}
\end{table}

\subsection{Internal Module Ablation and Reranking}

Table~\ref{tab:supp_internal_module_ablation} reports the internal
FLEX-EditBench module ablation across the three constraint modes.
Starting from the SFT model, online GRPO substantially improves both strict
property success and complete-edit success. Overall Str. increases from 42.94 to
77.37, while Comp. increases from 46.60 to 75.99. At the same time, Copy drops
from 15.34 to 0.37 and Wrong drops from 11.37 to 5.74, showing that the reward
optimization improves editing behavior.

Reward-based reranking further improves the results with a bounded candidate
budget. Overall Str. increases from 77.37 for SFT+GRPO top-1 to 89.31 at
rerank@4, 93.28 at rerank@8, and 95.13 at rerank@16. Comp. follows the same
trend, increasing from 75.99 to 85.29, 89.30, and 91.58. Reranking consistently reduces Wrong and eliminates Copy.
The overall Hack rate remains nearly unchanged at rerank@4
and decreases to 3.64 and 2.80 at rerank@8 and rerank@16,
respectively.

The mode-wise rows show different structural behavior across constraints.
In \hard{} mode, Comp. is lower than Str. because it additionally
requires the complete-edit checks and attachment-aware scaffold preservation.
In \flex{} and \noscaf{} modes, Comp. can be close to or higher than Str. because
Comp. is computed using the prompt-level objective threshold rather than the
standardized strict threshold. Murcko scaffold retention decreases after GRPO in both \flex{} and
\noscaf{}, but increases with larger reranking budgets. Retention
remains consistently higher in \flex{} than in \noscaf{} across
all candidate budgets, supporting the soft scaffold preference
in \flex{}.

\begin{table}[t]
\centering
\footnotesize
\setlength{\tabcolsep}{2.0pt}
\renewcommand{\arraystretch}{1.03}
\begin{tabular*}{\textwidth}{@{\extracolsep{\fill}}C{1.85cm}C{0.80cm}C{0.50cm}*{10}{C{0.68cm}}@{}}
\toprule
\hcell{Method} & \hcell{Mode} & \hcell{N} &
\hcell{Loose} & \hcell{Str.} & \hcell{Comp.} & \hcell{Val.} &
\hcell{Att.} & \hcell{Scaf.} & \hcell{Copy} &
\hcell{Wrg.} & \hcell{Hack} & \hcell{Sim.} \\
\midrule

\multirow{4}{=}{\centering\arraybackslash\mcell{SFT}}
& Hard & 3000 & 53.10 & 29.67 & 27.90 & 94.10 & 77.47 & 78.83 & 11.53 & 19.70 & 11.10 & 0.621 \\
& Flex. & 3000 & 63.20 & 48.73 & 55.37 & 91.80 & 54.43 & 42.00 & 17.83 & 6.67 & 1.80 & 0.709 \\
& No & 3000 & 63.37 & 50.43 & 56.53 & 91.53 & --- & 37.67 & 16.67 & 7.73 & 1.40 & 0.699 \\
& Overall & 9000 & 59.89 & 42.94 & 46.60 & 92.48 & 43.97 & 52.83 & 15.34 & 11.37 & 4.77 & 0.676 \\
\midrule

\multirow{4}{=}{\centering\arraybackslash\mcell{SFT+GRPO}}
& Hard & 3000 & 85.20 & 75.10 & 69.80 & 95.97 & 87.37 & 86.67 & 1.03 & 7.40 & 6.40 & 0.576 \\
& Flex. & 3000 & 86.00 & 78.07 & 79.50 & 91.40 & 41.53 & 28.57 & 0.03 & 4.90 & 3.10 & 0.591 \\
& No & 3000 & 85.10 & 78.93 & 78.67 & 90.43 & --- & 23.63 & 0.03 & 4.93 & 3.90 & 0.585 \\
& Overall & 9000 & 85.43 & 77.37 & 75.99 & 92.60 & 42.97 & 46.29 & 0.37 & 5.74 & 4.47 & 0.584 \\
\midrule

\multirow{4}{=}{\centering\arraybackslash\mcell{SFT+GRPO\\+rerank@4}}
& Hard & 3000 & 93.07 & 86.20 & 76.87 & 99.00 & 86.07 & 84.60 & 0.00 & 4.60 & 5.23 & 0.580 \\
& Flex. & 3000 & 95.53 & 90.80 & 89.97 & 97.90 & 56.90 & 39.53 & 0.00 & 2.17 & 3.77 & 0.587 \\
& No & 3000 & 95.23 & 90.93 & 89.03 & 97.47 & --- & 30.50 & 0.00 & 2.17 & 4.53 & 0.583 \\
& Overall & 9000 & 94.61 & 89.31 & 85.29 & 98.12 & 47.66 & 51.54 & 0.00 & 2.98 & 4.51 & 0.584 \\
\midrule

\multirow{4}{=}{\centering\arraybackslash\mcell{SFT+GRPO\\+rerank@8}}
& Hard & 3000 & 95.47 & 90.00 & 80.97 & 99.43 & 86.97 & 85.37 & 0.00 & 3.13 & 4.00 & 0.599 \\
& Flex. & 3000 & 98.17 & 94.93 & 93.60 & 99.27 & 63.73 & 45.70 & 0.00 & 1.00 & 3.37 & 0.603 \\
& No & 3000 & 97.90 & 94.90 & 93.33 & 99.23 & --- & 34.07 & 0.00 & 1.23 & 3.57 & 0.604 \\
& Overall & 9000 & 97.18 & 93.28 & 89.30 & 99.31 & 50.23 & 55.04 & 0.00 & 1.79 & 3.64 & 0.602 \\
\midrule

\multirow{4}{=}{\centering\arraybackslash\mcell{SFT+GRPO\\+rerank@16}}
& Hard & 3000 & 97.10 & 92.23 & 83.50 & 99.70 & 88.20 & 86.37 & 0.00 & 1.80 & 3.30 & 0.619 \\
& Flex. & 3000 & 99.10 & 96.60 & 95.70 & 99.77 & 68.60 & 50.93 & 0.00 & 0.60 & 2.50 & 0.620 \\
& No & 3000 & 98.90 & 96.57 & 95.53 & 99.50 & --- & 36.60 & 0.00 & 0.60 & 2.60 & 0.623 \\
& Overall & 9000 & 98.37 & 95.13 & 91.58 & 99.66 & 52.27 & 57.97 & 0.00 & 1.00 & 2.80 & 0.620 \\

\bottomrule
\end{tabular*}
\caption{
Internal FLEX-EditBench module ablation.
Rows report SFT, SFT+GRPO top-1, and reward-based reranking with candidate
budgets \(K=4,8,16\).
Each mode row is evaluated on \(N=3000\) prompts, and Overall rows aggregate the
three constraint-mode splits with \(N=9000\).
Comp. denotes prompt-level complete-edit success; only
Hard-Scaffold additionally requires attachment-aware scaffold matching.
All values are percentages except Sim.
}
\label{tab:supp_internal_module_ablation}
\end{table}

\subsection{Mode Conditioning and Anti-Hack Ablation}

Table~\ref{tab:supp_mode_reward_antihack_ablation} examines the effects of
constraint-mode conditioning and source anti-hack control on internal
FLEX-EditBench. All checkpoints are evaluated on the same 9,000 original
test prompts. Removing only the mode instruction during SFT and GRPO,
while retaining scaffold inputs and mode-aware rewards, increases
Hit/Comp.\ from 77.37/75.99 to 79.54/77.24 and slightly reduces Copy
and Hack. Further removing the scaffold input reduces Hit/Comp.\ to
72.59/67.01 and increases Copy and Hack.

Additionally removing the mode-specific reward terms reduces Comp.\ to
56.89, even though Hit remains relatively stable. This suggests that
property improvement alone does not ensure complete, source-related
editing. Removing source anti-hack control from the full model keeps
Hit relatively high at 76.61, but Comp.\ drops to 58.66 and Hack
increases sharply to 22.27. Its lower Sim.\ also indicates a tendency
toward more source-distant edits.

Table~\ref{tab:scaffold_behavior_ablation} examines structural
differentiation using a common Murcko-retention diagnostic across modes.
The full model yields retention rates of 86.67, 28.57, and 23.63 in
\hard{}, \flex{}, and \noscaf{}, respectively. Removing only the mode
instruction during training substantially reduces the distinction
between \hard{} and \flex{}, with nearly identical retention rates of
80.80 and 80.60 despite higher aggregate success scores. Further
removing the scaffold input yields retention rates of 68.13, 70.43,
and 67.30, narrowing the Hard--No gap to 0.83 percentage points.
Removing source anti-hack control largely preserves the mode gap at
58.67 but raises Hack to 22.27. These results highlight the complementary
roles of mode conditioning in enabling structural differentiation and
source anti-hack control in suppressing shortcut edits.

\begin{table*}[t]
\centering
\footnotesize
\setlength{\tabcolsep}{3.2pt}
\renewcommand{\arraystretch}{0.98}
\begin{tabular*}{\textwidth}{@{\extracolsep{\fill}}L{3.4cm}*{8}{C{1.6cm}}@{}}
\toprule
\textbf{Model} &
\textbf{Hit $\uparrow$} &
\textbf{Comp. $\uparrow$} &
\textbf{Valid $\uparrow$} &
\textbf{Scaf.} &
\textbf{Copy $\downarrow$} &
\textbf{Wrong $\downarrow$} &
\textbf{Hack $\downarrow$} &
\textbf{Sim.} \\
\midrule
\makebox[\linewidth][l]{Mode-aware + anti-hack}
& 77.37 & 75.99 & 92.60 & 46.29 & 0.37 & 5.74 & 4.47 & 0.584 \\
w/o mode instruction
& \best{79.54} & \best{77.24} & \best{93.51} & 68.44 & \best{0.27} & 5.16 & \best{4.04} & 0.597 \\
\quad + w/o scaffold input
& 72.59 & 67.01 & 92.63 & 68.62 & 2.53 & 5.92 & 7.56 & 0.581 \\
\makebox[\linewidth][l]{\qquad + w/o mode reward}
& 71.83 & 56.89 & 89.66 & 27.96 & 2.17 & 6.91 & 6.93 & 0.583 \\
w/o source anti-hack
& 76.61 & 58.66 & 91.02 & 39.84 & 0.42 & \best{4.92} & 22.27 & 0.515 \\
\bottomrule
\end{tabular*}
\caption{
Internal FLEX-EditBench ablation on constraint-mode conditioning and source
anti-hack control.
Each row aggregates the three constraint-mode splits, with \(N=9000\) prompts
in total.
Mode-aware + anti-hack denotes the full SFT+GRPO model used for main top-1
evaluation.
Removing the mode instruction during SFT and GRPO retains scaffold inputs
and mode-aware rewards. The indented rows additionally remove the scaffold
input and then the mode-aware reward terms. All models receive the original
test prompts. The final row starts from the full model and
removes source-related anti-hack control.
Scaf. reports Murcko retention in all three modes.
All values are percentages except Sim.
}
\label{tab:supp_mode_reward_antihack_ablation}
\end{table*}

\begin{table}[t]
\centering
\footnotesize
\setlength{\tabcolsep}{2.4pt}
\renewcommand{\arraystretch}{0.98}
\begin{tabular*}{\columnwidth}{@{\extracolsep{\fill}}lcccccc@{}}
\toprule
\textbf{Model} &
\textbf{Hard Attach $\uparrow$} &
\textbf{Hard Murcko (-)} &
\textbf{Flex Murcko (-)} &
\textbf{No Murcko (-)} &
\textbf{H--No Gap (-)} &
\textbf{Hack $\downarrow$} \\
\midrule
Mode-aware + anti-hack & 87.37 & 86.67 & 28.57 & 23.63 & 63.03 & 4.47 \\
w/o mode instruction & 82.50 & 80.80 & 80.60 & 43.93 & 36.87 & 4.04 \\
\quad + w/o scaffold input & 72.97 & 68.13 & 70.43 & 67.30 & 0.83 & 7.56 \\
\qquad + w/o mode reward & 40.40 & 28.33 & 32.97 & 22.57 & 5.77 & 6.93 \\
w/o source anti-hack & 77.00 & 77.53 & 23.13 & 18.87 & 58.67 & 22.27 \\
\bottomrule
\end{tabular*}
\caption{
Scaffold-behavior diagnostics on FLEX-EditBench ablations.
Hard Attach measures attachment-aware scaffold matching in hard-scaffold mode.
Murcko columns report source-output Murcko scaffold retention under each mode.
H--No Gap is the difference between hard-mode and no-scaffold Murcko retention,
used only as a diagnostic of mode-dependent structural behavior. All values are percentages except H--No Gap, which is reported
in percentage points.
}
\label{tab:scaffold_behavior_ablation}
\end{table}

\subsection{Overall Training-Stage Ablation}

Table~\ref{tab:app_internal_overall_module_ablation} reports the overall
training-stage ablation on internal FLEX-EditBench. The raw Qwen initialization
does not produce valid edited molecules under the required format, and the
warmup-only model has little editing ability.

Molecular warmup is nevertheless important for downstream supervised edit
tuning. Compared with SFT trained without warmup, the mainline SFT model improves
Hit from 9.31 to 42.94 and Comp. from 7.09 to 46.60, while reducing Copy from
53.70 to 15.34. This indicates that warmup helps the model move beyond trivial
source copying and better acquire molecular-editing behavior during SFT.

Online GRPO provides the largest top-1 improvement after SFT. It increases Hit
from 42.94 to 77.37 and Comp. from 46.60 to 75.99, while reducing Copy to 0.37
and Wrong to 5.74. Reward-based reranking then gives a consistent additional
gain as the candidate budget increases. Rerank@16 reaches 95.13 Hit, 99.66
Valid, and 91.58 Comp., with zero Copy and the lowest Wrong and Hack rates. These
results show that the final performance comes from both improved generation
after GRPO and reward-based candidate selection at inference time.

\begin{table*}[t]
\centering
\footnotesize
\setlength{\tabcolsep}{2.0pt}
\renewcommand{\arraystretch}{0.98}
\begin{tabular*}{\textwidth}{@{\extracolsep{\fill}}L{3.2cm}*{8}{C{1.6cm}}@{}}
\toprule
\textbf{Method} &
\textbf{Hit $\uparrow$} &
\textbf{Comp. $\uparrow$} &
\textbf{Valid $\uparrow$} &
\textbf{Scaf.} &
\textbf{Copy $\downarrow$} &
\textbf{Wrong $\downarrow$} &
\textbf{Hack $\downarrow$} &
\textbf{Sim.} \\
\midrule
Qwen-init
& 0.00 & 0.00 & 0.00 & \NA & \NA & \NA & \NA & \NA \\
warmup only
& 3.68 & 0.03 & 16.28 & 0.12 & 0.09 & 9.16 & 15.76 & 0.131 \\
SFT w/o warmup
& 9.31 & 7.09 & 91.11 & 79.56 & 53.70 & 10.78 & 5.83 & 0.840 \\
SFT
& 42.94 & 46.60 & 92.48 & 52.83 & 15.34 & 11.37 & 4.77 & 0.676 \\
\midrule
SFT+GRPO
& 77.37 & 75.99 & 92.60 & 46.29 & 0.37 & 5.74 & 4.47 & 0.584 \\
SFT+GRPO+rerank@4
& 89.31 & 85.29 & 98.12 & 51.54 & \best{0.00} & 2.98 & 4.51 & 0.584 \\
SFT+GRPO+rerank@8
& 93.28 & 89.30 & 99.31 & 55.04 & \best{0.00} & 1.79 & 3.64 & 0.602 \\
SFT+GRPO+rerank@16
& \best{95.13} & \best{91.58} & \best{99.66} & 57.97 & \best{0.00} & \best{1.00} & \best{2.80} & 0.620 \\
\bottomrule
\end{tabular*}
\caption{
Overall internal FLEX-EditBench training-stage and reranking ablation.
Each row aggregates the three constraint-mode splits with \(N=9000\) prompts.
Warmup only denotes the molecular/structural warmup checkpoint without
supervised edit tuning.
SFT denotes the mainline warmup-initialized SFT model used before GRPO.
All values are percentages except Sim.
For Qwen-init, diagnostic metrics are not reported because no valid molecules
are produced.
}
\label{tab:app_internal_overall_module_ablation}
\end{table*}

\paragraph{Per-mode effect of molecular warmup.}
Table~\ref{tab:app_warmup_per_mode_ablation} further breaks down the warmup
ablation by constraint mode. In \hard{} mode, warmup improves both property
success and scaffold behavior: Hit increases from 20.43 to 29.67, Comp. increases
from 12.70 to 27.90, and Scaf. increases from 57.27 to 78.83. This indicates
that molecular warmup helps the model learn scaffold-aware editing during
supervised edit tuning.
The effect is more pronounced in \flex{} and \noscaf{} modes. Without warmup,
SFT tends to preserve or copy the source molecule, as shown by very high Copy,
Scaf., and Sim. values but very low Hit and Comp. With warmup, Hit increases from
3.77 to 48.73 in \flex{} and from 3.73 to 50.43 in \noscaf{}, while Copy drops
from above 72 to below 18 in both modes. These results suggest that warmup helps
SFT escape source-copying behavior and learn meaningful source-conditioned
property edits, especially when scaffold preservation is not a hard constraint.

\begin{table*}[t]
\centering
\footnotesize
\setlength{\tabcolsep}{2.4pt}
\renewcommand{\arraystretch}{0.98}
\begin{tabular*}{\textwidth}{@{\extracolsep{\fill}}L{2.8cm}L{0.8cm}*{8}{C{1.6cm}}@{}}
\toprule
\textbf{Method} &
\textbf{Mode} &
\textbf{Hit $\uparrow$} &
\textbf{Comp. $\uparrow$} &
\textbf{Valid $\uparrow$} &
\textbf{Scaf.} &
\textbf{Copy $\downarrow$} &
\textbf{Wrong $\downarrow$} &
\textbf{Hack $\downarrow$} &
\textbf{Sim.} \\
\midrule
SFT w/o warmup & Hard
& 20.43 & 12.70 & 82.93 & 57.27 & 15.47 & 22.13 & 12.73 & 0.615 \\
SFT w/ warmup & Hard
& 29.67 & 27.90 & 94.10 & 78.83 & 11.53 & 19.70 & 11.10 & 0.621 \\
\midrule
SFT w/o warmup & Flex.
& 3.77 & 4.30 & 95.13 & 91.17 & 72.43 & 5.40 & 2.47 & 0.950 \\
SFT w/ warmup & Flex.
& 48.73 & 55.37 & 91.80 & 42.00 & 17.83 & 6.67 & 1.80 & 0.709 \\
\midrule
SFT w/o warmup & No
& 3.73 & 4.27 & 95.27 & 90.23 & 73.20 & 4.80 & 2.30 & 0.955 \\
SFT w/ warmup & No
& 50.43 & 56.53 & 91.53 & 37.67 & 16.67 & 7.73 & 1.40 & 0.699 \\
\bottomrule
\end{tabular*}
\caption{
Per-mode warmup ablation on internal FLEX-EditBench.
Without molecular warmup, SFT strongly favors source retention in \flex{} and \noscaf{} modes, as reflected by high Copy, Scaf., and Sim. but very low Hit and Comp.
Adding warmup before supervised edit tuning substantially improves strict property success and complete-edit success while reducing copy behavior.
All values are percentages except Sim.
}
\label{tab:app_warmup_per_mode_ablation}
\end{table*}

\subsection{OOD No-Scaffold Generalization}

Table~\ref{tab:ood_unseen_scaffold_source} reports no-scaffold OOD evaluation
on the final-train-clean held-out source/scaffold splits. This setting combines
two slices: \texttt{unseen\_scaffold}, where both source molecules and scaffolds
are unseen relative to training, and \texttt{seen\_scaffold\_unseen\_source},
where source molecules are unseen but scaffolds have appeared in training. Each
method is evaluated on \(N=2400\) no-scaffold prompts.

\method{} generalizes substantially better than the specialized
no-scaffold baselines. The GRPO top-1 model achieves Hit/Comp.\
of 77.04/76.50, compared with 46.29/31.83 for ChatDrug and
22.29/23.25 for MolSTM-S. Reward-based rerank@4 further improves
Hit/Comp.\ to 92.04/88.63, while keeping Copy at 0.04 and reducing
Wrong from 5.33 to 1.96. Although MolSTM-S achieves the highest
validity (98.96), its low Hit and Comp.\ scores indicate that
chemical validity alone is insufficient for successful OOD
molecular editing. Overall, these results demonstrate that
\method{} retains strong source-conditioned property-editing
ability across held-out molecules and scaffold regimes.

\begin{table*}[t]
\centering
\footnotesize
\setlength{\tabcolsep}{2.4pt}
\renewcommand{\arraystretch}{0.98}
\begin{tabular*}{\textwidth}{@{\extracolsep{\fill}}L{3.2cm}*{8}{C{1.6cm}}@{}}
\toprule
\textbf{Method} &
\textbf{Hit $\uparrow$} &
\textbf{Comp. $\uparrow$} &
\textbf{Valid $\uparrow$} &
\textbf{Scaf.} &
\textbf{Copy $\downarrow$} &
\textbf{Wrong $\downarrow$} &
\textbf{Hack $\downarrow$} &
\textbf{Sim.} \\
\midrule
MolSTM-S
& 22.29 & 23.25 & \best{98.96} & 40.25 & 8.83 & 24.75 & 16.17 & 0.589 \\
ChatDrug
& 46.29 & 31.83 & 74.38 & 28.58 & 2.62 & 7.62 & 31.13 & 0.438 \\
\method{} GRPO
& 77.04 & 76.50 & 89.58 & 29.00 & \best{0.04} & 5.33 & \best{4.38} & 0.575 \\
\method{} rerank@4
& \best{92.04} & \best{88.63} & 98.17 & 37.00 & \best{0.04} & \best{1.96} & 5.58 & 0.577 \\
\bottomrule
\end{tabular*}
\caption{
OOD no-scaffold evaluation on final-train-clean held-out source/scaffold
splits.
Each method is evaluated on \(N=2400\) prompts, consisting of 1200
\texttt{unseen\_scaffold} prompts and 1200
\texttt{seen\_scaffold\_unseen\_source} prompts.
All values are percentages except Sim.
}
\label{tab:ood_unseen_scaffold_source}
\end{table*}

\subsection{OOD Tri-Objective Generalization}

Table~\ref{tab:ood_triobjective_direct3} evaluates no-scaffold generalization on
unseen tri-objective tasks. Unlike the single- and two-objective settings, each
prompt requires simultaneous satisfaction of three property objectives, making
the task substantially more difficult. \method{} achieves 53.83 Hit and 58.71
Comp. with direct top-1 generation, and rerank@4 further improves the results to
67.96 Hit and 70.42 Comp. Both settings outperform ChatDrug and MolSTM-S, which achieve
Hit/Comp.\ of 22.92/26.71 and 1.54/4.83, respectively.

The diagnostic metrics help explain the behavior of the baselines. MolSTM-S
achieves perfect validity and high similarity, but its Hit is only 1.54 and its
Copy rate is 58.25, indicating conservative or source-copying behavior that
rarely satisfies all three objectives. ChatDrug obtains higher Hit than MolSTM-S but has lower
validity (69.17 vs.\ 100.00) and a substantially higher Hack
rate (32.08 vs.\ 1.12). In contrast,
\method{} maintains zero Copy and low Hack while achieving much higher
tri-objective success. At top-1, \method{} has a lower Copy rate than MolSTM-S
(0.00 vs.\ 58.25) and a higher Wrong rate (29.21 vs.\ 1.42).
Reranking reduces Wrong to 21.75 and raises Hit from
53.83 to 67.96. Overall, these results show that \method{} retains useful
source-conditioned editing ability even when the objective set is expanded to
three simultaneous property constraints.

\begin{table*}[t]
\centering
\footnotesize
\setlength{\tabcolsep}{2.4pt}
\renewcommand{\arraystretch}{0.98}
\begin{tabular*}{\textwidth}{@{\extracolsep{\fill}}L{3.1cm}*{8}{C{1.6cm}}@{}}
\toprule
\textbf{Method} &
\textbf{Hit $\uparrow$} &
\textbf{Comp. $\uparrow$} &
\textbf{Valid $\uparrow$} &
\textbf{Scaf.} &
\textbf{Copy $\downarrow$} &
\textbf{Wrong $\downarrow$} &
\textbf{Hack $\downarrow$} &
\textbf{Sim.} \\
\midrule
MolSTM-S
& 1.54 & 4.83 & \best{100.00} & 80.83 & 58.25 & \best{1.42} & \best{1.12} & 0.918 \\
ChatDrug
& 22.92 & 26.71 & 69.17 & 21.62 & 0.58 & 20.29 & 32.08 & 0.398 \\
\method{} top-1
& 53.83 & 58.71 & 96.21 & 15.50 & \best{0.00} & 29.21 & 2.71 & 0.537 \\
\method{} rerank@4
& \best{67.96} & \best{70.42} & 99.17 & 24.71 & \best{0.00} & 21.75 & 2.21 & 0.559 \\
\bottomrule
\end{tabular*}
\caption{
OOD tri-objective no-scaffold evaluation.
Each method is evaluated on \(N=2400\) prompts from unseen direct
tri-objective tasks.
All values are percentages except Sim.
\method{} denotes direct top-1 generation, and \method{} rerank@4 denotes
reward-based selection from four sampled candidates.
}
\label{tab:ood_triobjective_direct3}
\end{table*}

\subsection{Constraint-Mode Behavior}

Table~\ref{tab:triplet_mode_ablation} evaluates the same external
source-objective pairs under the three constraint modes. Each source-objective
pair is instantiated as a complete triplet of \hard{}, \flex{}, and \noscaf{}
prompts, so differences across rows reflect the effect of the requested
structural regime rather than changes in the underlying source molecule or
property objective. We generated the \noscaf{} outputs in a separate greedy
run using the same prompts as in Sections~7.9 and~7.10. Hit is computed
using the fixed strict thresholds across all three modes.

Moving from \hard{} to \flex{} and \noscaf{} increases Hit from
75.25 to 83.27 and 86.93, and increases Comp.\ from 59.57 to
85.77 and 88.14. The lower Comp. in Hard-Scaffold is expected because Hard-Scaffold
additionally requires attachment-aware scaffold preservation. In
contrast, \flex{} and \noscaf{} remove the hard scaffold gate, allowing the model
to satisfy difficult objectives with more structural freedom.

Copy decreases from 1.48 in \hard{} to 0.20 in \flex{} and 0.05 in \noscaf{}, while
Wrong and Hack also remain low. In \hard{}, the attachment-aware
scaffold match rate reaches 73.66. Under the common Murcko
criterion, \flex{} retains the source scaffold more frequently
than \noscaf{} (31.16 vs.\ 11.61), with only a modest difference
in Comp.\ (85.77 vs.\ 88.14). This pattern supports the intended
soft scaffold preference in \flex{}.

\paragraph{Conditional scaffold behavior.}
Table~\ref{tab:matched_triplet_scaffold_behavior} stratifies matched
source--objective triplets by the top-1 \hard{} outcome. Among
Comp.-successful \flex{} outputs, Murcko retention is highest
in the complete-success group (36.92) and decreases to 14.83
and 18.57 in the objective-failure and scaffold-failure groups,
respectively. Flexible retention also exceeds \noscaf{} retention
in every group. These results are consistent with greater scaffold
preservation when the corresponding \hard{} edit succeeds and
greater relaxation when it fails. However, failure of a single
\hard{} output does not establish chemical infeasibility.

\begin{table*}[t]
\centering
\small
\setlength{\tabcolsep}{4.0pt}
\begin{tabular*}{\textwidth}{@{\extracolsep{\fill}}lcccccccc@{}}
\toprule
\textbf{Mode} &
\textbf{Hit $\uparrow$} &
\textbf{Comp. $\uparrow$} &
\textbf{Valid $\uparrow$} &
\textbf{Scaf.} &
\textbf{Copy $\downarrow$} &
\textbf{Wrong $\downarrow$} &
\textbf{Hack $\downarrow$} &
\textbf{Sim.} \\
\midrule
\hard{}   & 75.25 & 59.57 & 96.88 & 73.66 & 1.48 & 8.54 & 4.12 & 0.584 \\
\flex{}   & 83.27 & 85.77 & 96.27 & 31.16 & 0.20 & 4.36 & 1.64 & 0.590 \\
\noscaf{} & 86.93 & 88.14 & 97.07 & 11.61 & 0.05 & 4.07 & 1.88 & 0.581 \\
\bottomrule
\end{tabular*}
\caption{
Triplet-mode evaluation on the external triplet-mode evaluation set.
Each source-objective pair is evaluated under \hard{}, \flex{}, and \noscaf{}
prompts, with \(N=5600\) prompts per mode.
Results are computed from greedy top-1 generations of the final GRPO model.
``Scaf.'' follows the same mode-dependent definition as in FLEX-EditBench:
attachment-aware scaffold matching in \hard{} mode and Bemis--Murcko scaffold
retention in \flex{} and \noscaf{} modes.
All values are percentages except Sim.
}
\label{tab:triplet_mode_ablation}
\end{table*}

\begin{table}[t]
\centering
\footnotesize
\setlength{\tabcolsep}{1.6pt}
\renewcommand{\arraystretch}{1.02}
\begin{tabular*}{\columnwidth}{@{\extracolsep{\fill}}lcccccc@{}}
\toprule
\textbf{\shortstack[l]{Hard top-1\\outcome}} &
\textbf{\(N\)} &
\textbf{\shortstack{Flex\\Comp.}} &
\textbf{\shortstack{No\\Comp.}} &
\textbf{\shortstack{Flex \\ Murcko \(\mid\) Comp.}} &
\textbf{\shortstack{No \\ Murcko \(\mid\) Comp.}} &
\textbf{\shortstack{Flex--No\\Gap}} \\
\midrule
All triplets
& 5600 & 85.77 & 88.14 & 31.04 & 11.91 & 19.13 \\
Complete success
& 3336 & 93.05 & 94.36 & 36.92 & 14.55 & 22.37 \\
Objective failure
& 532 & 59.59 & 66.73 & 14.83 & 3.94 & 10.88 \\
Scaffold failure
& 974 & 90.66 & 91.99 & 18.57 & 5.36 & 13.22 \\
Other failures
& 758 & 65.83 & 70.84 & 26.85 & 12.66 & 14.19 \\
\bottomrule
\end{tabular*}
\caption{
Matched triplet analysis grouped by the top-1 \hard{} outcome.
Each triplet shares the same source molecule and property objectives
across all three constraint modes.
Complete success requires all \hard{} complete-edit checks to pass.
Objective failure and scaffold failure indicate that only the
prompt-level property check or the attachment-aware scaffold check
fails, respectively. Other failures cover the remaining cases.
Comp.\ is computed over all \(N\) requests in each group.
The Murcko columns report source--output Bemis--Murcko scaffold
retention among Comp.-successful outputs in the corresponding mode.
Failure of a single \hard{} output does not establish chemical
infeasibility under the scaffold constraint.
Comp.\ and Murcko retention are percentages.
The Flex--No gap is computed from unrounded retention rates
and reported in percentage points.
}
\label{tab:matched_triplet_scaffold_behavior}
\end{table}

\subsection{Efficiency Analysis}

On the 40 timed tasks (Table~\ref{tab:efficiency_comparison}),
\method{} averaged 2.68 seconds per task at top-1 and 3.04 at
rerank@4. The four baselines averaged 6.53--238.09 seconds per
task under their respective inference protocols.

\begin{table}[t]
\centering
\footnotesize
\setlength{\tabcolsep}{3.5pt}
\renewcommand{\arraystretch}{0.98}
\begin{tabular}{@{}lccc@{}}
\toprule
\textbf{Method} &
\textbf{Budget} &
\textbf{Sec./task $\downarrow$} &
\textbf{Tasks/h $\uparrow$} \\
\midrule
MolLM
& 2 & 238.09 & 15.12 \\
LDMol
& 1 & 27.56 & 130.62 \\
MolSTM-S
& 5 & 13.88 & 259.40 \\
ChatDrug-Turbo
& 3 & 6.53 & 551.33 \\
\midrule
\method{} r@4
& 4 & 3.04 & 1185.76 \\
\method{} top-1
& 1 & \best{2.68} & \best{1343.00} \\
\bottomrule
\end{tabular}
\caption{
End-to-end editing efficiency on \(N=40\) tasks.
Budget denotes candidates for \method{} and MoleculeSTM, feedback rounds
for ChatDrug, attempts for MolLM, and one final output for LDMol.
}
\label{tab:efficiency_comparison}
\end{table}

\subsection{Paired Statistical Tests}
\label{app:paired_tests}

We used two-sided exact McNemar tests for comparisons within each
mode (3,000 matched requests) and two-sided exact permutation tests
for ablations, swapping model labels jointly across modes for each
source. We applied Holm's correction across all 20 post hoc tests.
We computed pointwise 95\% percentile bootstrap intervals using
50,000 resamples of paired requests in panel A and 10,000 resamples
of source triplets in panel B, holding model outputs fixed.

\begin{table}[!htbp]
\centering
\footnotesize
\setlength{\tabcolsep}{3pt}
\renewcommand{\arraystretch}{1.02}
\begin{tabular*}{\linewidth}{@{\extracolsep{\fill}}llrr@{}}
\toprule
\multicolumn{4}{@{}l}{\textit{A. \method{} minus baseline
(Holm-adjusted \(p<0.001\) for all 14 tests)}} \\
\midrule
\textbf{Baseline} & \textbf{Mode} &
\textbf{Hit difference [95\% CI]} &
\textbf{Comp. difference [95\% CI]} \\
\midrule
Gemini-3.5-Flash, top-1 & Hard
 & \(+25.93\ [24.00,27.87]\) & \(+13.40\ [11.37,15.43]\) \\
 & Flexible
 & \(+32.47\ [30.37,34.57]\) & \(+19.17\ [17.13,21.17]\) \\
 & No-Scaffold
 & \(+36.50\ [34.37,38.63]\) & \(+20.00\ [17.90,22.07]\) \\
\addlinespace[3pt]
Gemini-3.5-Flash, rerank@4 & Hard
 & \(+18.27\ [16.63,19.93]\) & \(+3.57\ [1.83,5.33]\) \\
 & Flexible
 & \(+26.90\ [25.07,28.70]\) & \(+12.43\ [10.80,14.03]\) \\
 & No-Scaffold
 & \(+29.60\ [27.73,31.47]\) & \(+14.43\ [12.70,16.17]\) \\
\addlinespace[3pt]
ChatDrug & Hard
 & --- & \(+22.10\ [20.00,24.20]\) \\
 & Flexible
 & --- & \(+6.20\ [4.20,8.20]\) \\
\midrule
\multicolumn{4}{@{}l}{\textit{B. Ablated model minus full model
at top-1}} \\
\midrule
\textbf{Ablation} & \textbf{Metric} &
\textbf{Difference [95\% CI]} &
\textbf{Holm-adjusted \(p\)} \\
\midrule
w/o mode instruction & Hit
 & \(+2.18\ [1.20,3.19]\) & \(<0.001\) \\
 & Comp.
 & \(+1.26\ [0.22,2.31]\) & \(0.035\) \\
 & H--F Gap
 & \(-45.40\ [-47.47,-43.33]\) & \(<0.001\) \\
 & Hack
 & \(-0.42\ [-0.97,0.13]\) & \(0.149\) \\
\addlinespace[3pt]
w/o source anti-hack & Comp.
 & \(-17.33\ [-18.46,-16.18]\) & \(<0.001\) \\
 & Hack
 & \(+17.80\ [16.82,18.78]\) & \(<0.001\) \\
\bottomrule
\end{tabular*}
\caption{Paired differences on FLEX-EditBench in percentage points,
computed from unrounded rates. Both models use the indicated setting
in each Gemini comparison. For ChatDrug, we test only
Comp.\ against \method{} top-1. Panel B uses the original prompts
for all 9,000 requests. H--F Gap measures Hard minus Flexible
attachment-aware scaffold retention on 3,000 matched sources.}
\label{tab:paired_tests}
\end{table}

At rerank@4, the smallest gain over Gemini was 3.57 percentage
points in Hard-Scaffold Comp.\ (Table~\ref{tab:paired_tests}).
Training without mode instructions increased overall Comp.\ by
1.26 points but narrowed the H--F Gap by 45.40 points.

\FloatBarrier

\FloatBarrier
\clearpage
\bibliographystyle{aaai2027}
\bibliography{aaai2027}